\documentclass[10pt,twocolumn,letterpaper]{article}  % as main.tex, whose own \documentclass line is then skipped
\renewcommand{\documentclass}[2][]{}
\def\arxivversion{}
\documentclass[10pt,twocolumn,letterpaper]{article}
\usepackage[pagenumbers]{cvpr}
\usepackage{cuted} %< for strip environment

\usepackage{currfile} %< for \currfilebase macro

\usepackage{caption} %< for "\captionof" commands (teaser)
\usepackage{colortbl}
\definecolor{bestbg}{RGB}{255,191,191}                 % red    = best
\definecolor{secondbg}{RGB}{255,223,191}               % orange = second
\definecolor{thirdbg}{RGB}{255,255,191}                % yellow = third
\providecommand{\best}[1]{\cellcolor{bestbg}#1}
\providecommand{\snd}[1]{\cellcolor{secondbg}#1}
\providecommand{\thd}[1]{\cellcolor{thirdbg}#1}
\usepackage{wrapfig}  % 11/10 professor: Fig.4 wrapped by its paragraph
\makeatletter
\renewcommand\paragraph{\@startsection{paragraph}{4}{\z@}{5pt \@plus 1pt \@minus 1pt}{-1em}{\normalfont\normalsize\bfseries}}
\makeatother

\makeatletter
\g@addto@macro\normalsize{%
  \setlength\abovedisplayskip{5pt plus 2pt minus 2pt}%
  \setlength\belowdisplayskip{5pt plus 2pt minus 2pt}%
  \setlength\abovedisplayshortskip{2pt plus 1pt}%
  \setlength\belowdisplayshortskip{3pt plus 1pt minus 1pt}}
\g@addto@macro\small{%  11/10 professor: all equations in \small, same skips
  \setlength\abovedisplayskip{5pt plus 2pt minus 2pt}%
  \setlength\belowdisplayskip{5pt plus 2pt minus 2pt}%
  \setlength\abovedisplayshortskip{2pt plus 1pt}%
  \setlength\belowdisplayshortskip{3pt plus 1pt minus 1pt}}
\makeatother

\usepackage{microtype}  % 11/09: on, as the template suggests near the page limit

\ifdefined\arxivversion  % arxiv.tex: the supplement follows the references
\usepackage{array}
\usepackage{multirow}  % Table S1 groups
\newcolumntype{L}[1]{>{\raggedright\arraybackslash}p{#1}}  % ragged-right table cells
\usepackage{etoolbox}  % 11/16 user: contents fit the left column, 2pt before each section entry instead of 1em
\makeatletter\patchcmd{\l@section}{\addvspace{1.0em \@plus\p@}}{\addvspace{2pt}}{}{\PackageWarning{supp}{toc patch failed}}
\let\supplsection\l@section\renewcommand{\l@section}[2]{{\def\numberline##1{##1\hskip1em}\supplsection{#1}{#2}}}% the heading's \hskip -1em. hid the dot after wide letters
\makeatother
\usepackage{listings}  % 11/16: Sec. K prints the agent prompt verbatim
\providecommand{\linenumbers}{}\providecommand{\nolinenumbers}{}  % lineno is loaded only in the review mode; the arXiv version has none

  \newcommand{\mainref}[1]{\ref{#1}}
  \AtBeginDocument{\addtocontents{toc}{\protect\setcounter{tocdepth}{-1}}}% contents list only A, B, ...
\fi
\definecolor{cvprblue}{rgb}{0.21,0.49,0.74}
\usepackage[pagebackref,breaklinks,colorlinks,allcolors=cvprblue]{hyperref}
\newif\ifcomments \commentsfalse

\def\confName{CVPR}
\def\confYear{2027}

\title{VITRO:\\Extracting Objects Sealed in Refractive Containers with Gaussian Ray Tracing}
\author{
    Li-Zhong Szu-Tu$^{1}$
    \quad
    Ting-Lin Wu$^{1}$
    \quad
    Chia-Jui Chang$^{1}$
    \quad
    He Syu$^{1}$
    \\
    Yi-Ruei Liu$^{1}$
    \quad
    Wei-Lun Chao$^{2}$
    \quad
     Yu-Lun Liu$^{1}$\vspace{0.5em}
    \normalsize\\
    \normalsize\centerline{$^1$Department of Computer Science, National Yang Ming Chiao Tung University \quad $^2$Boston University}
}

\begin{document}
\maketitle
\begin{strip}
\centering
\vspace{-9mm}
\includegraphics[width=\linewidth]{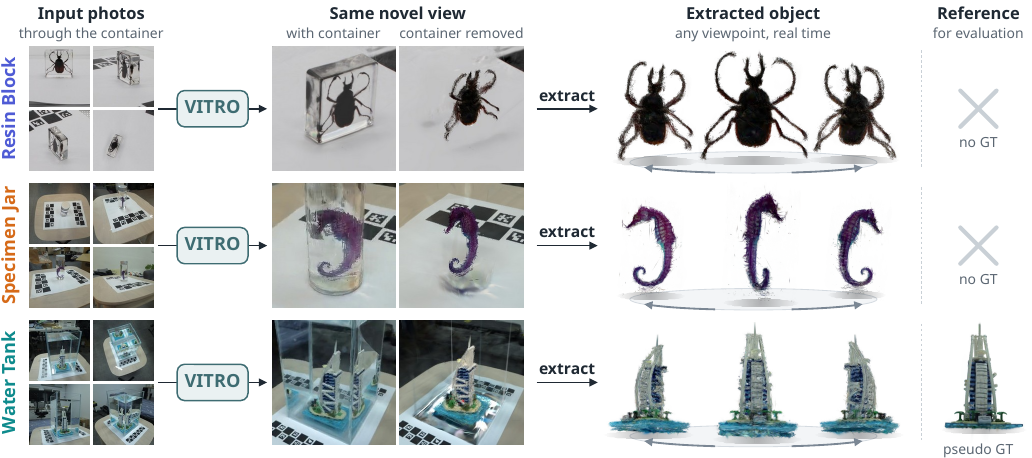}
\captionsetup{hypcap=false}
\captionof{figure}{
\textbf{VITRO extracts an object sealed in a refractive container from photos taken through it.}
From the input photos (left), VITRO models the container, the liquid, and the object separately.
From the same novel view, it reconstructs the scene with the container, where refraction distorts the object, or with the container removed (middle).
It renders the extracted object alone from any viewpoint in real time (right).
Top to bottom: a beetle in a resin block, a seahorse specimen in a fluid-filled jar, and a model in a water tank.
Sealed specimens have no ground truth (GT). For the water tank, we take the object out and reconstruct it outside the tank as pseudo GT.
% \textbf{VITRO extracts objects sealed in refractive containers.} 
% From photographs taken through a closed container (left), VITRO renders a view with the container and, from the same camera, with the container removed (middle), and extracts the object alone, rendered in real time from any viewpoint (right). The rows show a beetle in a resin block from ReNeuS~\cite{ReNeuS}, a seahorse in an ethanol specimen jar, and an object we placed in a water tank, whose capture without the tank gives a pseudo ground truth (far right).
}
\captionsetup{hypcap=true}
\label{fig:1}
\end{strip}

\begin{abstract}
Museum specimens sealed in jars of preserving fluid or embedded in resin can only be photographed through their containers, where straight-ray methods bake the refraction into the object. Implicit methods trace refracted rays through a closed container but render at less than one frame per second, while fast Gaussian methods handle only one open water surface or thin glass that does not bend light. We present VITRO, a Gaussian ray tracing method that refracts each ray through a closed container and confines a medium to its interior. With the container, medium, and object kept separate, the object renders alone at 394\,FPS, over 4,000$\times$ faster than implicit methods. In real captures, however, occluders and reflections leave some directions poorly observed, wrapping the extracted object in a semi-transparent haze that the medium hides until the container is removed. We suppress this haze by adapting two priors to refracted rays: a Refracted Visual Hull (RVH) that marks empty space during training, and a Referenced Iterative Dataset Update (Ref-IDU) that repairs object-only renders with a diffusion model guided by the distorted photographs. On seven objects captured in water-filled containers with pseudo ground truth, VITRO halves the Chamfer distance of the best implicit, Gaussian, or coding-agent baseline (1.96 vs.\ 3.86\,mm). On real specimens, including three jars we imaged, adding RVH and Ref-IDU reduces haze magnitude by about two-thirds, particularly in novel views.
Project page: \url{https://sytwu.github.io/VITRO/}
%On real specimens, including three jars we captured, RVH and Ref-IDU make the object about two-thirds less semi-transparent in novel views than VITRO without them.
%On seven objects captured in water-filled containers with pseudo ground truth, VITRO halves the Chamfer distance of the best implicit, Gaussian, or coding-agent baseline (1.96 vs.\ 3.86\,mm), and on real specimens, including three jars we captured, the priors cut this haze by about two thirds.
\end{abstract}

\begin{figure*}[t]
\centering
\includegraphics[width=0.9\linewidth]{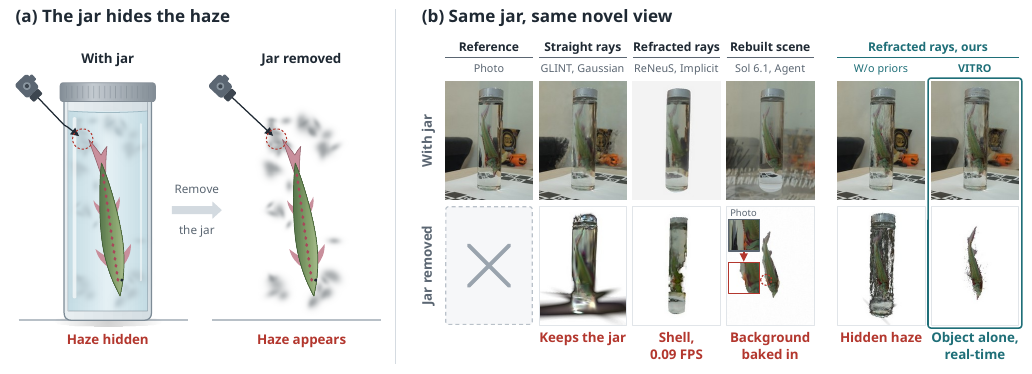}
\caption{\textbf{Reconstructing an object that cannot be taken out of its jar is challenging.} 
(a) Haze in the liquid fits the photographs and hides until the jar is removed.
(b) One novel view with and without the jar: baselines keep the jar, form a shell, or bake in the background.
% (a) A sealed specimen jar and its challenges, labeled with the sections that address them. (b) All methods reproduce the novel view through the jar (top), but only ours extracts the object alone (bottom): GLINT keeps the jar, ReNeuS renders at 0.09 FPS, and the coding agent (Sol 6.1) rebuilds its own scene in Blender.
}
\label{fig:2}
\end{figure*}

\vspace{-8pt}% 11/17 pull the intro up so the longer abstract keeps two intro lines on page 1
\section{Introduction}
\label{sec:1}

The jar that preserves a specimen also distorts every photograph of it. Natural history museums hold large collections of fluid-preserved specimens, such as fish and cephalopods in jars of ethanol or formalin, and insects embedded in amber or resin. Digital copies let these specimens be viewed from any angle in online collections, teaching, and exhibitions (\cref{fig:1}), yet the specimens usually cannot be taken out: removing a specimen from its fluid risks drying it out~\cite{Braker2022}, and resin cannot be opened at all. CT sees through the container but records no color~\cite{Ijiri2018}, and soft tissue needs iodine staining that can degrade the specimen~\cite{diceCT,Early2020}. The practical option is to photograph the specimen through its container.

Such photographs break the straight-ray assumption of multi-view reconstruction, since refraction distorts the object differently in every view, and existing methods fail in one of three ways (\cref{fig:2}b). (i)~Photogrammetry, which already scans specimens that can be taken out~\cite{scAnt}, fails on the reflections and refraction of the glass and liquid~\cite{Osnes2016,ICEDIG2019}, and straight-ray methods~\cite{NeRF,3DGS,3DGRT} bake the distortion into the object or keep the container with it (\cref{fig:9}). (ii)~Implicit methods that trace refracted rays through a container~\cite{ReNeuS,NUNeRF,OptiNeuS} are slow: ReNeuS and NU-NeRF render the extracted object at only 0.09 and 0.01\,FPS on our synthetic data. (iii)~Fast Gaussian methods treat glass as a thin surface that does not bend light~\cite{GLINT,RTGS,GlassGS} or handle a single open water surface~\cite{RefracGS}. No Gaussian method follows rays through a closed, liquid-filled container.

To bridge this gap, we present VITRO, named after the Latin \emph{in vitro} (``in glass''), a Gaussian ray tracing method for objects sealed in refractive containers. Building on 3D Gaussian ray tracing~\cite{3DGRT}, which can continue tracing a ray after it bends, VITRO splits each camera ray at the container surface into straight segments following Snell's law, the Fresnel equations, and total internal reflection, and models the liquid as a medium confined to the container. Because the container, the medium, and the object stay separate, turning off refraction and the medium leaves the object alone, which renders with straight rays at \textbf{394\,FPS, over 4,000$\times$ faster than ReNeuS}. The container and background are recovered from the photographs, and the index of refraction is nominal or learned.

With full coverage, this system already extracts the object more accurately than all baselines, but \emph{real specimens rarely allow full coverage}. The cap, the label, and the table block some directions, and strong refraction and reflections near the container edge obscure others. Through a vertical wall, refraction keeps every line of sight within the critical angle of the horizontal ($48.6^\circ$ in water), so more photographs cannot recover the steeper directions. Left nearly unconstrained, these directions wrap the extracted object in a semi-transparent haze that loses thin parts. \emph{Our key insight is that the container conceals this remaining failure: the haze blends into the medium and appears only after extraction (\cref{fig:2}a)}. Yet with exact refraction, the same photographs bound the object by their refracted silhouettes and show its appearance despite the distortion.

Building on this insight, we adapt two priors for incomplete coverage that otherwise assume straight rays and undistorted photographs. First, the \emph{Refracted Visual Hull} (RVH) votes along refracted rays with SAM3~\cite{SAM3} masks and, unlike hulls carved through water tanks~\cite{yano20133d,masuda20193d}, constrains Gaussians during training instead of serving as the output shape. Second, the \emph{Referenced Iterative Dataset Update} (Ref-IDU) extends IDU~\cite{IN2N} to the haze inside the hull: it repairs container-free renders with a diffusion model guided by the nearest photographs and keeps only repairs within the render's silhouette.

% {\color{blue}Harry: the following paragraph reads a bit weak; it doesn't outline our strengths, but instead seems to suggest that agents are good enough. Numbers are listed, but what they really imply remains unclear.}

% {\color{red}We compare VITRO with implicit~\cite{xx}, Gaussian~\cite{xx}, and coding-agent baselines~\cite{xx}.} The strongest baseline is also the simplest: asked to reconstruct each scene, coding agents mostly carve a hull along refracted rays and paint it with the photographs. On the controlled scenes, both agents' hulls (3.86 and 4.52\,mm Chamfer distance) beat our system alone (4.96\,mm). Used to constrain training instead of as the output, a refracted hull lowers our error to 2.24\,mm, and the full method reaches 1.96\,mm. Our contributions are:
% ---- 11/17 rewrite for Harry's comment; the previous version is kept above as comments ----
We compare VITRO with implicit~\cite{ReNeuS,NUNeRF}, Gaussian~\cite{3DGS,3DGRT,GLINT}, and coding-agent baselines~\cite{ClaudeCode,Codex}. On seven controlled scenes with pseudo ground truth, VITRO halves the Chamfer distance of the best baseline (1.96 vs.\ 3.86\,mm) while rendering the extracted object in real time. The strongest baseline, a coding agent that carves a hull along refracted rays and paints it with the photographs, shows why both priors are needed. Its hull cannot grow haze, so it beats our system without priors (4.96\,mm), but it cannot carve concavities either. Using the RVH to constrain training instead of as the output keeps the strengths of both and lowers the error to 2.24\,mm, and Ref-IDU repairs the haze left inside the hull, reaching 1.96\,mm. Our contributions are:

\begin{enumerate}[leftmargin=*,topsep=2pt,itemsep=1pt]
\item We introduce VITRO, which traces Gaussians along refracted paths through a closed container with a confined medium, so the sealed object is extracted and rendered alone in real time.
\item We adapt the visual hull and generative repair to refracted rays as RVH and Ref-IDU, which remove the haze left by poorly observed directions.
\item We capture seven controlled scenes with pseudo ground truth and three specimen jars, and show that coding agents form a strong baseline.
\end{enumerate}

\section{Related Work}
\label{sec:2}

\paragraph{Reconstruction through refraction.} Refraction breaks the straight-ray assumption of multi-view reconstruction. One line of work recovers the refractive object itself, from light-path triangulation and environment matting~\cite{IhrkeSurvey,KutulakosSteger,zongker2023environment,morris2011dynamic,Wu2018} to differentiable and neural estimates of its shape~\cite{Lyu2020,Li2020,NeTO,chen2023nerrf,gao2023transparent,gao2025rctrans,DiffTrans}, light transport~\cite{NEMTO,deng2024ray}, and index~\cite{EikonalFields,SampleNeRFRO,wei2025index}, now with a benchmark~\cite{yin2025refref}. Another sees through the interface, modeling a flat or dome housing~\cite{treibitz2011flat,jordt2013refractive,jordt2016refractive,chadebecq2017refractive,she2024refractive,seegraber2025calibration,lim2026image}, an open water surface~\cite{li2018learning,NeRFrac,ThroughTheWater,RefracGS,uno2026refraction}, or reflections on glass~\cite{liu2020learning,guo2022nerfren,qiu2023looking}. Closest to us, the interface encloses the object: stereo~\cite{bruneau2024multi,seibold2026noninvasive} and single-image networks~\cite{eppel2022predicting} recover objects in closed containers or aquariums, and implicit fields add appearance. ReNeuS~\cite{ReNeuS}, whose resin specimens we use, assumes a known container and index, and later methods offset ray samples in a glass case~\cite{kim2024ref}, reconstruct nested shells with~\cite{NUNeRF,cai2026ahc} or without~\cite{zhang2024alphaneus} refraction, or reconstruct the shell first~\cite{OptiNeuS}. These fields render slowly and model no medium, whereas fast Gaussian methods treat glass as a thin surface that does not bend rays~\cite{GLINT,RTGS,TRGaussians,GlassGS,shi2026rt,lee2026clearform} or reconstruct transparent surfaces~\cite{li2025tsgs,kim2025tran} and solids~\cite{TransparentGS}. VITRO refracts rays through a \emph{closed} container like the former and renders in real time like the latter.

\paragraph{Gaussian ray tracing and media.} 3DGRT~\cite{3DGRT} and other Gaussian ray tracers~\cite{blanc2025raygauss,byrski2025raysplats,poirier2026gray,sun2025stochastic} free 3DGS~\cite{3DGS} from the straight pinhole rays of rasterization, and 3DGUT~\cite{3DGUT} and EVER~\cite{EVER} relax its approximations. Secondary rays insert refractive objects at render time~\cite{3DGRT,3DGUT}, trace inter-reflections~\cite{gu2025irgs,poirierginter2025editable} and scattering media~\cite{condor2025don}, and refract through a single water surface during training~\cite{RefracGS}. In parallel, underwater image formation~\cite{akkaynak2018revised,Seathru} carries over to radiance fields~\cite{SeaThruNeRF} and Gaussians~\cite{WaterSplatting,yang2025seasplat,mualem2024gaussian,wang2025uw}, whose medium fills the scene along straight rays. VITRO builds on 3DGRT and WaterSplatting but \emph{confines} the medium to the container along refracted segments (\cref{tab:1}).

\paragraph{Silhouette and opacity priors.} Poorly observed regions tend to fill with semi-transparent density. Silhouettes have long bounded shape: visual hulls~\cite{VisualHull,IBVH} intersect silhouette cones, space carving~\cite{SpaceCarving} adds photo-consistency, and probabilistic fusion~\cite{franco2005fusion} tolerates noisy silhouettes. Novel-view synthesis uses hulls for initialization~\cite{GaussianObject} and as training constraints~\cite{VisDom}, alongside sparse-view~\cite{niemeyer2022regnerf,yang2023freenerf,li2024dngaussian,zhu2024fsgs,FrugalNeRF}, distortion, and surface regularizers~\cite{barron2022mip,huang20242d,yu2024gaussian}, floater removal~\cite{Nerfbusters,philip2023floaters,wang2025stablegs}, and binary opacity~\cite{BOG}. These hulls follow straight rays, and refracted carving has recovered objects in water tanks~\cite{yano20133d,masuda20193d} as the final shape. Our RVH carves along \emph{refracted} rays, votes to tolerate noisy SAM3~\cite{SAM3} masks, and constrains Gaussians during training instead of serving as the output.

\paragraph{Generative priors.} Generative models supply views that no photograph covers: diffusion priors synthesize or enhance novel views~\cite{ZeroPto3,ReconFusion,CAT3D,ViewCrafter,3DGSEnhancer,GaMO}, 3D inpainting fills missing regions~\cite{mirzaei2023spin,weber2024nerfiller,wang2024gscream,liu2024infusion}, and the Iterative Dataset Update (IDU) of Instruct-NeRF2NeRF~\cite{IN2N} trains on edited renders. Later editors carry it to Gaussians~\cite{vachha2024instruct,chen2024gaussianeditor} or make edits view-consistent~\cite{dong2023vica,chen2024dge}, and Skyfall-GS~\cite{SkyfallGS} applies it outward from observed views. Because generated details can be hallucinated~\cite{bhadra2021hallucinations}, recent methods filter unreliable outputs~\cite{GAPS} or ground generation in nearby photographs~\cite{Difix3D,yin2025gsfixer}, reference views~\cite{mirzaei2023reference,mirzaei2024reffusion,cao2024mvinpainter,AuraFusion360}, or reference images~\cite{RealFill,yang2023paint,chen2024anydoor,chen2024mimicbrush,CorrFill,labs2025flux,wu2025qwen}. Their references and renders share one unrefracted space. Ref-IDU instead repairs container-free renders from photographs \emph{distorted} by the container, and rejects repairs that outgrow the render.

% \paragraph{Coding agents.} LLM agents synthesize or edit 3D scenes by writing Blender programs~\cite{hu2024scenecraft,huang2024blenderalchemy}; our coding-agent baselines write such programs for \emph{reconstruction}, and most of them carve a hull along refracted rays.~\yulunliu{Merge this paragraph into the baselines paragraph in the experiments section.}

\begin{table}[t]
\centering
\caption{\textbf{Only VITRO combines all six capabilities.} Extract: render the scene without the container or medium. Photos only: the container is recovered from photographs. $\triangle$: partial. --: not applicable. $^a$One open surface.}
\label{tab:1}
\resizebox{\linewidth}{!}{%
\begin{tabular}{@{}lcccccc@{}}
\toprule
Method & Refr. & Closed & Medium & Extract & Photos only & Real-time \\
\midrule
ReNeuS~\cite{ReNeuS} & \textcolor{ForestGreen}{\checkmark} & \textcolor{ForestGreen}{\checkmark} & \textcolor{red}{$\times$} & \textcolor{ForestGreen}{\checkmark} & \textcolor{red}{$\times$} & \textcolor{red}{$\times$} \\
NU-NeRF~\cite{NUNeRF} & \textcolor{ForestGreen}{\checkmark} & \textcolor{ForestGreen}{\checkmark} & \textcolor{red}{$\times$} & \textcolor{ForestGreen}{\checkmark} & \textcolor{ForestGreen}{\checkmark} & \textcolor{red}{$\times$} \\
Opti-NeuS~\cite{OptiNeuS} & \textcolor{ForestGreen}{\checkmark} & \textcolor{ForestGreen}{\checkmark} & \textcolor{red}{$\times$} & \textcolor{ForestGreen}{\checkmark} & \textcolor{ForestGreen}{\checkmark} & \textcolor{red}{$\times$} \\
3DGS~\cite{3DGS} / 3DGRT~\cite{3DGRT} & \textcolor{red}{$\times$} & \textcolor{red}{$\times$} & \textcolor{red}{$\times$} & \textcolor{red}{$\times$} & -- & \textcolor{ForestGreen}{\checkmark} \\
WaterSplatting~\cite{WaterSplatting} & \textcolor{red}{$\times$} & \textcolor{red}{$\times$} & \textcolor{ForestGreen}{\checkmark} & \textcolor{ForestGreen}{\checkmark} & -- & \textcolor{ForestGreen}{\checkmark} \\
RefracGS~\cite{RefracGS} & $\triangle$$^a$ & \textcolor{red}{$\times$} & \textcolor{red}{$\times$} & \textcolor{ForestGreen}{\checkmark} & \textcolor{ForestGreen}{\checkmark} & \textcolor{ForestGreen}{\checkmark} \\
GLINT~\cite{GLINT} / RT-GS~\cite{RTGS} & \textcolor{red}{$\times$} & \textcolor{red}{$\times$} & \textcolor{red}{$\times$} & $\triangle$ & -- & \textcolor{ForestGreen}{\checkmark} \\
VITRO (Ours) & \textcolor{ForestGreen}{\checkmark} & \textcolor{ForestGreen}{\checkmark} & \textcolor{ForestGreen}{\checkmark} & \textcolor{ForestGreen}{\checkmark} & \textcolor{ForestGreen}{\checkmark} & \textcolor{ForestGreen}{\checkmark} \\
\bottomrule
\end{tabular}}
\end{table}

\section{Method}
\label{sec:3}

\begin{figure*}[t]
\centering
\includegraphics[width=\linewidth]{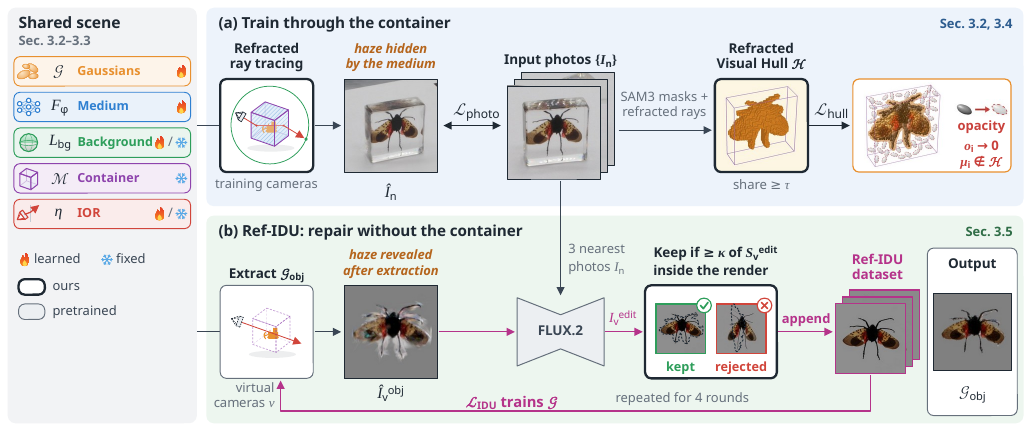}
\caption{\textbf{Overview of VITRO.} The shared scene holds the Gaussians $\mathcal{G}$, the medium $F_\phi$, the background $L_{\text{bg}}$, the container $\mathcal{M}$, and its IOR $\eta$. Flames mark learned inputs and snowflakes fixed ones, and bold boxes mark our components. (a) Training traces rays refracted by $\mathcal{M}$ and compares the renders with the photographs through $\mathcal{L}_{\text{photo}}$, but the medium hides haze around the object. The Refracted Visual Hull is carved from SAM3 masks along the same refracted rays, and $\mathcal{L}_{\text{hull}}$ drives the opacity of the Gaussians outside it toward zero. (b) Extracting the object from the container reveals the haze. Ref-IDU renders the extracted object with straight rays from virtual cameras, repairs each render with FLUX.2 guided by the 3 nearest photographs, and adds a repair to the Ref-IDU dataset only if at least a share $\kappa$ of its silhouette lies inside the render. This dataset supervises $\mathcal{G}$ through $\mathcal{L}_{\text{IDU}}$ for 4 rounds and yields the object $\mathcal{G}_{\text{obj}}$.%
% \yulunliu{Enlarge some texts, such as ``training cameras'' and ``pseudo cameras''}
}
\label{fig:3}
\end{figure*}

Given $N$ photographs $\{I_n\}$ taken through the container and their cameras, VITRO recovers the Gaussians $\mathcal{G}_{\text{obj}}$ of the object, renderable with straight rays once the container is removed. As \cref{fig:3} shows, the scene consists of four parts, namely Gaussians $\mathcal{G}$, which model the object and haze inside the container and the nearby background outside it, the container, which is a closed mesh $\mathcal{M}$ with index of refraction (IOR) $\eta$, a medium $F_\phi$ inside it, and the background.

\subsection{Preliminaries}
\label{sec:3.1}

\paragraph{3D Gaussian ray tracing.} 3DGRT~\cite{3DGRT} renders Gaussians with center $\boldsymbol{\mu}_i$, covariance $\Sigma_i$, opacity $o_i$, and color $\mathbf{c}_i$ by ray tracing. Along a ray $\mathbf{r}(t)=\mathbf{p}+t\,\mathbf{d}$, it takes the peak response of each hit Gaussian, scaled by $o_i$, as $\alpha_i$ and composites in depth order:
{\small
\begin{equation}
C(\mathbf{r})=\sum_i T_i\,\alpha_i\,\mathbf{c}_i,\qquad T_i=\prod_{j<i}(1-\alpha_j).
\label{eq:1}
\end{equation}}%
% A ray bent at the container can thus be traced on.  % removed: the intro already states it
% The origin and direction of a ray are free, so a ray that bends at the container can be traced on from the bend.

\begin{wrapfigure}{r}{0.44\linewidth}  % anchored here so the whole figure stays in one column
\centering
\vspace{-12pt}
\includegraphics[width=\linewidth]{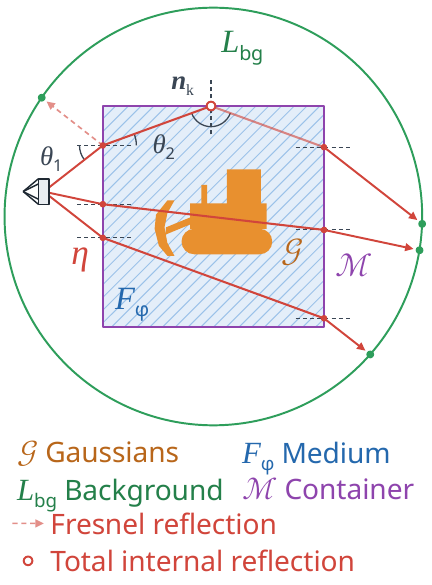}
\vspace{-14pt}
\caption{\textbf{Refracted ray paths.} A ray bends on entry and exit (Eq.~\eqref{eq:2}).%
% \yulunliu{Enlarge the texts.}
}
\label{fig:4}
\vspace{-16pt}
\end{wrapfigure}
\paragraph{Participating media.} In WaterSplatting~\cite{WaterSplatting}, light from medium depth $s$ is attenuated by $A(s)=e^{-\boldsymbol{\sigma}^{\text{attn}}s}$, and the medium between depths $s_0$ and $s_1$ adds $\mathbf{c}^{\text{med}}\big(B(s_0)-B(s_1)\big)$ with $B(s)=e^{-\boldsymbol{\sigma}^{\text{bs}}s}$. An MLP predicts the RGB coefficients and $\mathbf{c}^{\text{med}}$ from the ray direction. It assumes straight rays and a medium filling the scene.

\subsection{Refraction System}
\label{sec:3.2}

\paragraph{Tracing along refracted paths.} The container surface $\mathcal{M}$ splits each camera ray into straight segments $\mathbf{r}_k(t)=\mathbf{p}_k+t\,\mathbf{d}_k$, each accumulating Gaussians as in Eq.~\eqref{eq:1}. At a hit, the ray bends by Snell's law:
{\small
\begin{equation}
\sin\theta_2=\eta_r\sin\theta_1.
\label{eq:2}
\end{equation}}

The angles $\theta_1,\theta_2$ are measured from the normal $\mathbf{n}_k$, as drawn in \cref{fig:4}, and $\eta_r$ is $1/\eta$ on entry and $\eta$ on exit, with the vector form in~\cite{PBRT}. If $\eta_r\sin\theta_1>1$, the ray is totally reflected. At the first hit, a Fresnel fraction $R$ is reflected and takes the environment light in the mirror direction. Later reflections are ignored, and their loss is absorbed by the medium and Gaussian colors. A convex container needs three segments, and a fourth handles one total internal reflection.

We take the wall to have zero thickness, so the glass and the liquid form one refractive body with a single $\eta$. A thin wall only shifts the ray slightly~\cite{Agrawal2012}, which the supplement confirms for walls up to 4\% of the width.

\paragraph{A medium confined to the container.} We change the medium of WaterSplatting in three ways. Here $F_\phi$ takes the segment direction $\mathbf{d}_k$, the coefficients are zero outside the container, and the depth $s$ accumulates along the bent path. The color of segment $k$ is
{\small
\begin{equation}
C_k=\underbrace{\sum_i T_i\,\alpha_i\,\mathbf{c}_i\,A(s_i)}_{\text{object}}+\underbrace{\sum_{i=1}^{m_k+1}T_i\,\mathbf{c}^{\text{med}}_k\big(B(s_{i-1})-B(s_i)\big)}_{\text{medium}},
\label{eq:3}
\end{equation}}%
\noindent where $s_i$ is the medium depth of the $i$-th of the $m_k$ Gaussians hit, $s_0$ and $s_{m_k+1}$ bound the segment, and $T_i$ restarts on each segment. Outside the container, Eq.~\eqref{eq:3} reduces to Eq.~\eqref{eq:1}. Segments composite in order:
{\small
\begin{equation}
\begin{gathered}
C_{\text{refr}}=\sum_{k<K} T_{<k}\,C_k+T_{<K}\,L_{\text{bg}}(\mathbf{p}_K,\mathbf{d}_K),\\
C=(1-R)\,C_{\text{refr}}+R\,L_{\text{env}}(\mathbf{d}_0^{\text{refl}}),
\end{gathered}
\label{eq:4}
\end{equation}}%
\noindent where segment $K$ leaves the container, $T_{<k}$ is the transmittance of earlier segments, $L_{\text{bg}}$ is the background described below, and $\mathbf{d}_0^{\text{refl}}$ is the reflected camera ray. For simplicity, $(1-R)$ also scales segment $0$ before the container, which holds few Gaussians.%
% \yulunliu{Claude says that this equation is questionable: (1-R) should not scale camera-side Gaussians in segment 0; check the code, then fix Eq. 4 or the code.}

\paragraph{Training and extraction.} Gaussian methods usually start from SfM points, but SfM assumes straight rays and misplaces the points seen through the container, so VITRO starts from $10^5$ random Gaussians inside it, and those outside it, such as the table's, grow out of them during training. We supervise the render $\hat I_n$ of Eq.~\eqref{eq:4} against $I_n$ with $\mathcal{L}_{\text{photo}}=0.8\,\mathcal{L}_1+0.2\,\mathcal{L}_{\text{D-SSIM}}$. To extract the object, VITRO turns off refraction and the medium, keeps the Gaussians inside the container, and removes floaters and wall-hugging Gaussians by DBSCAN~\cite{DBSCAN} clustering, giving $\mathcal{G}_{\text{obj}}$. The supplement lists the settings.

\subsection{Relaxed Inputs}
\label{sec:3.3}

Real specimens come without the container mesh, $\eta$, or background that Eq.~\eqref{eq:4} needs.

\paragraph{Container.} VITRO carves voxels with SAM3~\cite{SAM3} container silhouettes along straight rays, unaffected by refraction, keeping voxels inside at least 90\% of them. It fits a box, a sphere, or else the convex hull%
% \yulunliu{Analytical cylinder?}
, refined in pose and scale on the silhouettes, so it handles only convex containers.

\paragraph{Background.} Past the container, the background is
{\small
\begin{equation}
{L}_{\text{bg}}(\mathbf{p},\mathbf{d})=\underbrace{\sum_i T_i\,\alpha_i\,\mathbf{c}_i}_{\text{near}}+\underbrace{T_{\text{end}}\,A(s_{\text{end}})\,L_{\text{env}}(\mathbf{d})}_{\text{far}}.
\label{eq:5}
\end{equation}}%
The near term traces Gaussians outside the container, such as the table and walls, trained with the object, and the far term is the environment light $L_{\text{env}}$ behind them, attenuated over the medium depth $s_{\text{end}}$ of the path, with transmittance $T_{\text{end}}$ after the near term. For simplicity, the near term is not attenuated, since the Gaussian colors absorb it. $L_{\text{env}}$ is a known map for synthetic data, can be averaged from the photographs as described in the supplement, and is a constant, the mean background color, for real scenes.

\paragraph{Index of refraction.} $\eta$ acts mainly through ray directions, but unlike differentiable renderers~\cite{nimier2019mitsuba}, 3DGRT has no gradient with respect to rays, so autograd misses the effect of bent rays hitting other Gaussians and points to a wrong $\eta$. As $\eta$ is a scalar, VITRO estimates its derivative by central differences, rendering the same rays at $\eta\pm0.01$, which need no new backward pass and cost two extra forward passes per step, and updates $\eta$ with Adam~\cite{kingma2014adam}. Real scenes use nominal values, and Sec.~\ref{sec:4.5} tests all three inputs.

\vspace{-1mm}
\subsection{Refracted Visual Hull}
\label{sec:3.4}
\vspace{-1mm}

Where only a few photographs see clearly, the photometric loss cannot tell empty space from semi-transparent Gaussians that blend into the medium, so haze grows. Lowering all opacities would also erase thin parts, so the model needs to know where the container is empty.

The Refracted Visual Hull (RVH) supplies this: a visual hull carved along refracted rays (\cref{fig:6}). SAM3 segments the object in each photograph from a text prompt, giving masks $S_n$. Each photograph votes on every voxel inside the container that its refracted rays pass, voting ``object'' if any such ray falls in $S_n$ and ``empty'' otherwise. The largest component of the voxels with an object share of at least $\tau$, dilated and hole-filled, forms the hull $\mathcal{H}$. Gaussians in the container but outside $\mathcal{H}$ should be empty:
\begin{figure}[t]
\centering
\includegraphics[width=\linewidth]{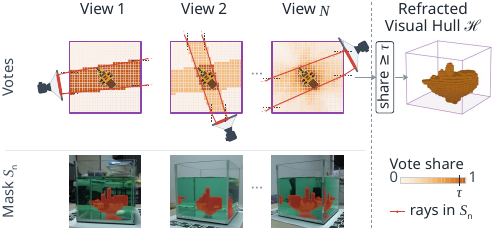}
\caption{\textbf{Refracted Visual Hull: voting along refracted rays tolerates mask errors.} Each photograph votes along its refracted rays (red). Rays inside the SAM3 mask $S_n$ (bottom) vote ``object'', including views through the side of the container (View~2, $N$). Voxels with object share $\geq\tau$ form the hull $\mathcal{H}$.}
\label{fig:6}
\end{figure}
{\small
\begin{equation}
\mathcal{L}_{\text{hull}}=\frac{1}{|\mathcal{E}|}\sum_{i\in\mathcal{E}}o_i,\qquad \mathcal{E}=\{\,i\mid\boldsymbol{\mu}_i\in\mathcal{M}\setminus\mathcal{H}\,\}.
\label{eq:6}
\end{equation}}%
Its weight ramps up from 0 so the object takes shape first.

Carving must follow refracted rays, since straight rays misalign the masks and carve away the object. Voting tolerates errors in the masks, the container, and $\eta$, which leave a nearly empty hull if all views must agree. $\mathcal{L}_{\text{hull}}$ acts on the 3D Gaussians, so rarely observed regions
% , where haze grows, 
are constrained too. The hull still contains concavities and unobserved space, which Ref-IDU handles.

\vspace{-1mm}
\subsection{Referenced Iterative Dataset Update}
\label{sec:3.5}
\vspace{-1mm}

\begin{figure}[t]
\centering
\includegraphics[width=\linewidth]{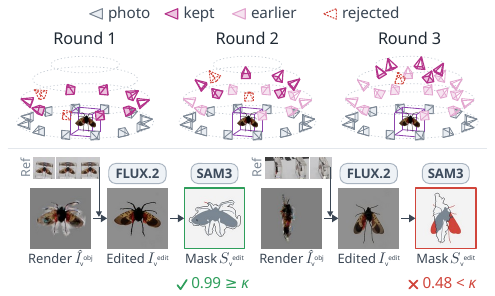}
\caption{\textbf{Ref-IDU repairs outward from the photographs and rejects repairs that outgrow the render.} Top: repairs expand round by round from the photographs (gray). Magenta marks this round, pink earlier ones, and dashed outlines rejected views (3 of 4 rounds shown). Bottom: FLUX.2 repairs a render from the 3 nearest photographs, and SAM3 segments the repair. In the mask, gray is the SAM3 silhouette, the black line the render silhouette, and red the part outside it. The score is the share of the SAM3 silhouette inside the render silhouette, so the left repair is kept ($0.99\geq\kappa$) and the right one rejected ($0.48<\kappa$).}
\label{fig:7}
\end{figure}

Poorly observed directions need observations. IDU~\cite{IN2N} edits renders with a generative model and adds them to training, but from a render and text alone the model can only guess the appearance of the object. The photographs, though distorted by the container, record its colors and details, so Ref-IDU uses them as references (\cref{fig:7}).

\begin{figure*}[t]
\centering
\vspace{-3mm}
\includegraphics[width=1.0\linewidth]{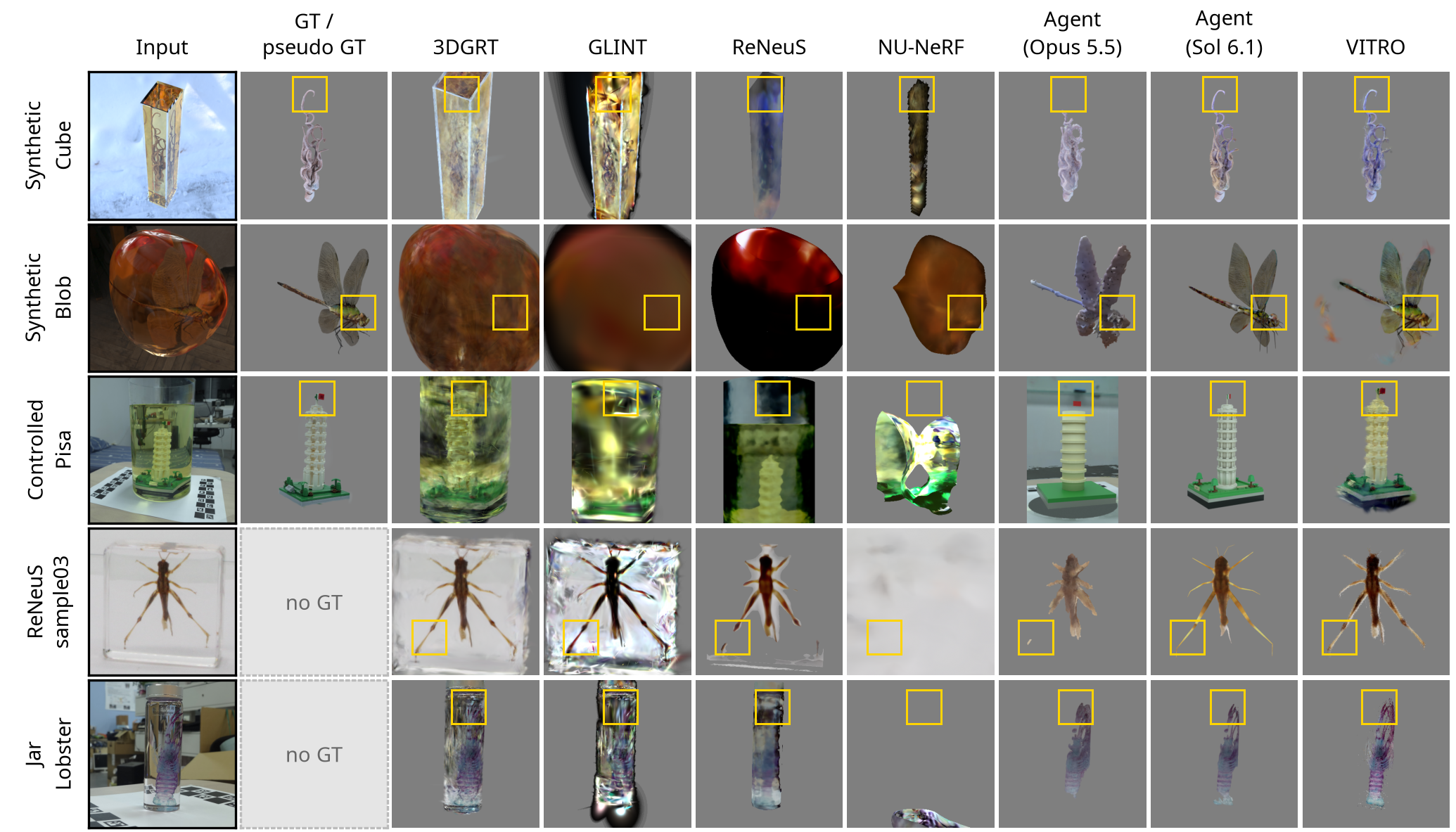}
\caption{\textbf{Gaussian and implicit baselines often extract the container, a shell, or haze.} All objects are rendered with straight rays, and VITRO runs without priors on Synthetic and with them on real data. Yellow boxes mark where the agents and VITRO differ.%
% \yulunliu{Add some boxes (similar to Fig. 8) to highlight the differences between agents and ours.}
}
\label{fig:9}
\end{figure*}

\vspace{-1mm}
\paragraph{Choosing the views.} Ref-IDU runs four rounds during training. Virtual cameras $v$ around the hull, at the mean distance of the real ones, cover elevations 0$^\circ$ to 60$^\circ$ in 15$^\circ$ steps and azimuths every 12$^\circ$. Each round picks the 24 haziest candidates within 30$^\circ$ of a photograph or a repaired view, so the repaired region grows outward from where references are reliable. The haze of a render is $h=\operatorname{mean}\big[4\hat\alpha_v^{\text{obj}}(1-\hat\alpha_v^{\text{obj}})\big]$ over pixels with rendered opacity $\hat\alpha_v^{\text{obj}}>0.05$, large only for semi-transparent pixels.

\vspace{-1mm}
\paragraph{Repairing renders.} Each round re-extracts $\mathcal{G}_{\text{obj}}$ and renders it from $v$ with straight rays, giving the render $\hat I_v^{\text{obj}}$ on gray and its opacity $\hat\alpha_v^{\text{obj}}$. FLUX.2~\cite{FLUX2} redraws $\hat I_v^{\text{obj}}$ as a clean image $I_v^{\text{edit}}$ that keeps the position, pose, and silhouette of the object, referring to the 3 photographs closest in direction, cropped by their SAM3 masks. SAM3 then gives the silhouette $S_v^{\text{edit}}$ of $I_v^{\text{edit}}$.

\vspace{-1mm}
\paragraph{Rejecting bad repairs.} A correct repair removes haze and shrinks the silhouette, while a wrong one, such as a side view redrawn frontally, grows beyond the render. Ref-IDU keeps a repair only if at least $\kappa=95\%$ of $S_v^{\text{edit}}$ lies in the render silhouette, the region $\hat\alpha_v^{\text{obj}}>0.5$ dilated by 8 pixels.

\begin{table*}[t]
\centering
\caption{\textbf{Synthetic results (32 scenes): VITRO leads every geometry and extracted-object metric.} CD-L1 in scene units (object size about 1). Refracted view: renders with the container vs.\ the test images; extracted object: the object alone vs.\ ground truth after a per-channel gain, both inside the container silhouette. Superscripts: scenes averaged when some failed. $^\dagger$3DGS, 3DGRT, and GLINT cannot turn off refraction, so their extracted object only prunes the Gaussians outside the container. Red/orange/yellow: best/second/third, except Cost.%
% \yulunliu{Numbers without color correction.}
}
\label{tab:3}
\vspace{-1mm}
\small
\setlength{\tabcolsep}{3pt}  % 11/09: 14.6 pt past the text width at the default 6 pt; 3 pt + resizebox since the refr/obj subscripts
\resizebox{\textwidth}{!}{%
\begin{tabular}{@{}l rr rrr rrr rrr@{}}
\toprule
& \multicolumn{2}{c}{Geometry} & \multicolumn{3}{c}{Refracted view} & \multicolumn{3}{c}{Extracted object} & \multicolumn{3}{c}{Cost} \\
\cmidrule(lr){2-3}\cmidrule(lr){4-6}\cmidrule(lr){7-9}\cmidrule(l){10-12}
Method & CD-L1$\downarrow$ & F1$\uparrow$ & PSNR$_\text{refr}\uparrow$ & SSIM$_\text{refr}\uparrow$ & LPIPS$_\text{refr}\downarrow$ & PSNR$_\text{obj}\uparrow$ & SSIM$_\text{obj}\uparrow$ & LPIPS$_\text{obj}\downarrow$ & min$\downarrow$ & FPS$_\text{refr}\uparrow$ & FPS$_\text{obj}\uparrow$ \\
\midrule
3DGS~\cite{3DGS} & 0.1308$^\dagger$ & 0.080$^\dagger$ & 17.70 & 0.9136 & 0.1025 & 8.37$^\dagger$ & 0.8006$^\dagger$ & 0.1683$^\dagger$ & 10 & 734 & 1010$^\dagger$ \\
3DGRT~\cite{3DGRT} & 0.1121$^\dagger$ & 0.085$^\dagger$ & 17.62 & 0.9114 & 0.1020 & 8.28$^\dagger$ & 0.7964$^\dagger$ & 0.1721$^\dagger$ & 13 & 149 & 294$^\dagger$ \\
GLINT~\cite{GLINT} & 0.1256$^\dagger$ & 0.090$^\dagger$ & 15.89 & 0.9105 & 0.1198 & 10.14$^\dagger$ & 0.8091$^\dagger$ & 0.1633$^\dagger$ & 360 & 21.8 & 599$^\dagger$ \\
\midrule
ReNeuS~\cite{ReNeuS} & 0.1962 & 0.157 & 16.16 & 0.9051 & 0.1330 & 11.54 & 0.8800 & 0.1248 & 378 & 0.05 & 0.09 \\
NU-NeRF~\cite{NUNeRF} & 0.2592$^{29}$ & 0.243$^{29}$ & 15.86 & 0.9170 & 0.1113 & 15.58 & 0.9113 & 0.0881 & 995 & 0.02 & 0.01 \\
\midrule
Opus 5.5~\cite{ClaudeCode} & \thd{0.0204} & \thd{0.706} & \thd{22.56} & \thd{0.9612} & \thd{0.0531} & \thd{23.31} & \thd{0.9698} & \thd{0.0332} & 53 & 4.7 & 12.2 \\
Sol 6.1~\cite{Codex} & \snd{0.0134} & \snd{0.782} & \best{23.50} & \snd{0.9634} & \best{0.0459} & \snd{24.52} & \snd{0.9748} & \snd{0.0248} & 56 & 4.6 & 11.9 \\
\midrule
RVH + color & 0.0472 & 0.172 & 18.14 & 0.9264 & 0.0938 & 19.71 & 0.9553 & 0.0453 & 0.4 & 50.7 & 575 \\
\midrule
VITRO (Ours) w/o priors & \best{0.0058} & \best{0.958} & \snd{23.12} & \best{0.9655} & \snd{0.0504} & \best{28.98} & \best{0.9798} & \best{0.0235} & 29 & 47.3 & 394 \\
\bottomrule
\end{tabular}}
\end{table*}

\vspace{-1mm}
\paragraph{Supervision.} Ref-IDU renders all Gaussians in the container, not only $\mathcal{G}_{\text{obj}}$, from an accepted view $v$ as $\hat I_v$ and $\hat\alpha_v$, so floaters are constrained too, and applies
{\small
\begin{equation}
\mathcal{L}_{\text{IDU}}=\lambda_{\text{mask}}\!\underbrace{\big(1-\operatorname{IoU}(\hat\alpha_v,S_v^{\text{edit}})\big)}_{\mathcal{L}_{\text{mask}}}\!+\lambda_{\text{color}}\!\underbrace{\frac{\sum S_v^{\text{edit}}\lvert \hat I_v-I_v^{\text{edit}}\rvert}{\sum S_v^{\text{edit}}}}_{\mathcal{L}_{\text{color}}},
\label{eq:7}
\end{equation}}%
\noindent with sums over the pixels of $v$ and the soft $\operatorname{IoU}(a,b)=\sum ab/\sum(a+b-ab)$. $\mathcal{L}_{\text{mask}}$ removes haze outside the silhouette, and $\mathcal{L}_{\text{color}}$ restores thin parts inside it. The loss is $\mathcal{L}=\mathcal{L}_{\text{photo}}+\lambda_{\text{hull}} \mathcal{L}_{\text{hull}}+\mathcal{L}_{\text{IDU}}$, with $\mathcal{L}_{\text{IDU}}$ after round 1.

\vspace{-1mm}
\section{Experiments}
\label{sec:4}
\vspace{-1mm}

\subsection{Experimental Setup}
\label{sec:4.1}
\vspace{-1mm}

\paragraph{Datasets.} \emph{Synthetic} has 32 scenes, eight per container: boxes and cylinders stand for jars ($\eta=1.335$), blobs for amber (1.55), and spheres for snow globes (1.47), each with 160 training and 20 test views over the full sphere and the object without the container as ground truth. All scenes are rendered in Blender Cycles at 800$\times$800 with refractive caustics under one of eight CC0 environment maps. Boxes, cylinders, and spheres hold the medium inside a 12\,mm glass wall of $\eta=1.5$ that VITRO does not model, and blobs are solid amber.
% 11/17 trim, kept for reference: The IOR is fixed per medium, while each scene draws its tint concentration within $\pm$30\% ($\pm$18\% for amber) and the scattering of glycerin within $\pm$12\%.
\emph{Controlled} has seven scenes with objects in four water-filled boxes and three cylinders, each with about 60 photographs and metric cameras from a ChArUco board~\cite{garrido2014automatic}. Its pseudo ground truth is a 3DGRT reconstruction of the object on the same board outside the container (see supplement), and pseudo ground truths from two disjoint halves of the photographs differ by a Chamfer distance (CD) of only 0.65\,mm. Food coloring tints the water in four Controlled scenes to test robustness to the color of the medium. \emph{In the wild} has the eight resin specimens of ReNeuS~\cite{ReNeuS} (ReNeuS-Real), photographed from above, and three ethanol jars we captured, holding a seahorse, a lobster, and a sturgeon, all with about 60 photographs.

\vspace{-1mm}
\paragraph{Baselines.} 3DGS~\cite{3DGS} and 3DGRT~\cite{3DGRT} ignore refraction, and 3DGRT equals our system with refraction, the medium, and reflection turned off. ReNeuS and NU-NeRF~\cite{NUNeRF} model refraction through a closed container, and GLINT~\cite{GLINT} models glass as a thin surface.
Opti-NeuS~\cite{OptiNeuS} has no released code.
We run all baselines with their official code and default settings. The simplest solution comes from coding agents, which already write Blender programs that synthesize or edit 3D scenes~\cite{hu2024scenecraft,huang2024blenderalchemy}: Opus~5.5 in Claude Code~\cite{ClaudeCode} and Sol~6.1 in Codex~\cite{Codex} write one per scene that rebuilds the container, medium, and object, rendered from the test views. Most programs carve a hull along refracted rays and project the photographs onto it, so the agents give a simple baseline we neither write nor tune. \emph{RVH + color} does the same with our RVH, which is dilated for use as a constraint. All methods share our cameras, container, $\eta$, and background where used.
% 11/17 trim, kept for reference: The supplement gives the prompts and budgets.
% Two coding agents, Opus 5.5 in Claude Code~\cite{ClaudeCode} and Sol 6.1 in Codex~\cite{Codex}, write a reconstruction program per scene that builds the container, medium, and object in Blender, which we render from unseen test views. The supplement gives the details. Most carve a hull along refracted rays and project colors onto it. All methods get the same cameras, container, $\eta$, and background.

\vspace{-1mm}
\paragraph{Metrics.} On Synthetic, CD-L1 and F1~\cite{knapitsch2017tanks} at 1\% of the bounding-box diagonal compare surface points back-projected from the depth of the extracted object with the ground-truth mesh. \emph{Refracted-view} metrics (PSNR$_\text{refr}$) compare renders with refraction against the test images, and \emph{extracted-object} metrics (PSNR$_\text{obj}$) compare the object rendered with straight rays against ground-truth object images, both with PSNR, SSIM~\cite{wang2004image}, and LPIPS~\cite{zhang2018unreasonable} inside the container silhouette, so that floaters and haze count as errors. A per-channel gain fitted on ground-truth object pixels absorbs the tint of the medium before the extracted-object metrics. The supplement reports the metrics without correction and under other corrections. On Controlled, we align each extracted object to the pseudo ground truth by ICP~\cite{besl1992method} about the vertical axis of the board, starting from no rotation, and report CD in mm, F1 at 5\,mm, and the extracted-object metrics on the union of both object regions, where the same gain also absorbs exposure and white-balance differences between the captures.
% 11/17 trim, kept for reference: In the wild, we report PSNR$_\text{refr}$ against the photographs in the supplement.
We also report \emph{haze}, the mean $h$ over 120 held-out directions between the Ref-IDU candidates, which Ref-IDU never repairs, and rank it only among VITRO versions, as a kept container also scores low.

\vspace{-1mm}
\paragraph{Implementation details.} All methods train on one RTX 4090, and VITRO runs 30k steps with 3DGRT settings. $\lambda_{\text{hull}}=0.03$, $\lambda_{\text{mask}}=0.02$, and $\lambda_{\text{color}}=0.05$ ramp up between steps 5k and 15k, and Ref-IDU runs at steps 10k, 15k, 20k, and 25k, for 6 to 8 hours per scene. Real scenes use nominal $\eta$ of 1.333 for water, 1.36 for ethanol, and 1.45 for resin for every method that takes an index, and $\tau$ is 0.9 for Synthetic, 0.8 in the wild, and set per scene for Controlled.
% 11/17 trim, was: and $\tau$ follows mask quality, 0.9 for Synthetic, chosen per scene for Controlled, and 0.8 in the wild.

\vspace{-1mm}
\subsection{Results on Synthetic Scenes}
\label{sec:4.2}
\vspace{-1mm}

With full coverage, VITRO without priors already ranks first in all geometry and extracted-object metrics (\cref{tab:3}), with a CD-L1 of 0.0058 and a PSNR$_\text{obj}$ of 28.98\,dB against 0.0134 and 24.52\,dB for Sol. 3DGS, 3DGRT, and GLINT bake the distortion in and extract the container (\cref{fig:9}), while ReNeuS and NU-NeRF grow shells along the wall or fail to separate from it. The agents' refracted hulls give the best baseline geometry but trail ours by over 4.4\,dB in PSNR$_\text{obj}$, although Sol is slightly better than VITRO in PSNR$_\text{refr}$ and LPIPS$_\text{refr}$.
% 11/17 trim, kept for reference: \cref{sec:4.5} tests the priors.

\begin{table}[t]
\centering
\caption{\textbf{Controlled results (7 scenes): VITRO halves the CD of the best baseline.} Extracted object against pseudo ground truth after ICP and the gain of \cref{tab:3}. Haze ranks only VITRO versions (\cref{sec:4.1}). --: not evaluated. Other notation as in \cref{tab:3}.%
% \yulunliu{Report ``per scene'' table in the suppl to show whether we consistently outperform other methods in all scenes or we only win in several scenes.}
}
\label{tab:4}
\vspace{-1mm}
\resizebox{\linewidth}{!}{%
\begin{tabular}{@{}l rr rrr r}
\toprule
& \multicolumn{2}{c}{Geometry} & \multicolumn{3}{c}{Extracted object} & \\
\cmidrule(lr){2-3}\cmidrule(lr){4-6}
Method & CD (mm)$\downarrow$ & F1@5mm$\uparrow$ & PSNR$_\text{obj}\uparrow$ & SSIM$_\text{obj}\uparrow$ & LPIPS$_\text{obj}\downarrow$ & haze$\downarrow$ \\
\midrule
3DGS~\cite{3DGS} & 14.22$^\dagger$ & 0.151$^\dagger$ & 10.76$^\dagger$ & 0.585$^\dagger$ & 0.347$^\dagger$ & 0.199$^\dagger$ \\
3DGRT~\cite{3DGRT} & 7.85$^\dagger$ & 0.429$^\dagger$ & 9.90$^\dagger$ & 0.514$^\dagger$ & 0.413$^\dagger$ & 0.183$^\dagger$ \\
GLINT~\cite{GLINT} & 12.26$^\dagger$ & 0.254$^\dagger$ & 11.96$^\dagger$ & 0.643$^\dagger$ & 0.274$^\dagger$ & 0.216$^\dagger$ \\
\midrule
ReNeuS~\cite{ReNeuS} & 26.11$^5$ & 0.250$^5$ & 10.82 & 0.642 & 0.380 & 0.259 \\
NU-NeRF~\cite{NUNeRF} & 25.76$^3$ & 0.156$^3$ & 9.50$^3$ & 0.696$^3$ & 0.317$^3$ & -- \\
\midrule
Opus 5.5~\cite{ClaudeCode} & 4.52 & 0.670 & 11.50 & 0.576 & 0.373 & -- \\
Sol 6.1~\cite{Codex} & \thd{3.86} & \thd{0.723} & \thd{13.65} & \snd{0.732} & \snd{0.238} & -- \\
\midrule
RVH + color & 11.15 & 0.281 & 11.37 & 0.651 & 0.356 & -- \\
\midrule
VITRO (Ours) w/o priors & 4.96 & 0.677 & 11.23 & 0.544 & 0.387 & \thd{0.440} \\
+RVH & \snd{2.24} & \snd{0.899} & \snd{15.10} & \thd{0.719} & \thd{0.252} & \snd{0.409} \\
VITRO (Ours) & \best{1.96} & \best{0.915} & \best{15.60} & \best{0.780} & \best{0.230} & \best{0.144} \\
\bottomrule
\end{tabular}}
\end{table}

\begin{figure}[t]
\centering
\includegraphics[width=1.0\linewidth]{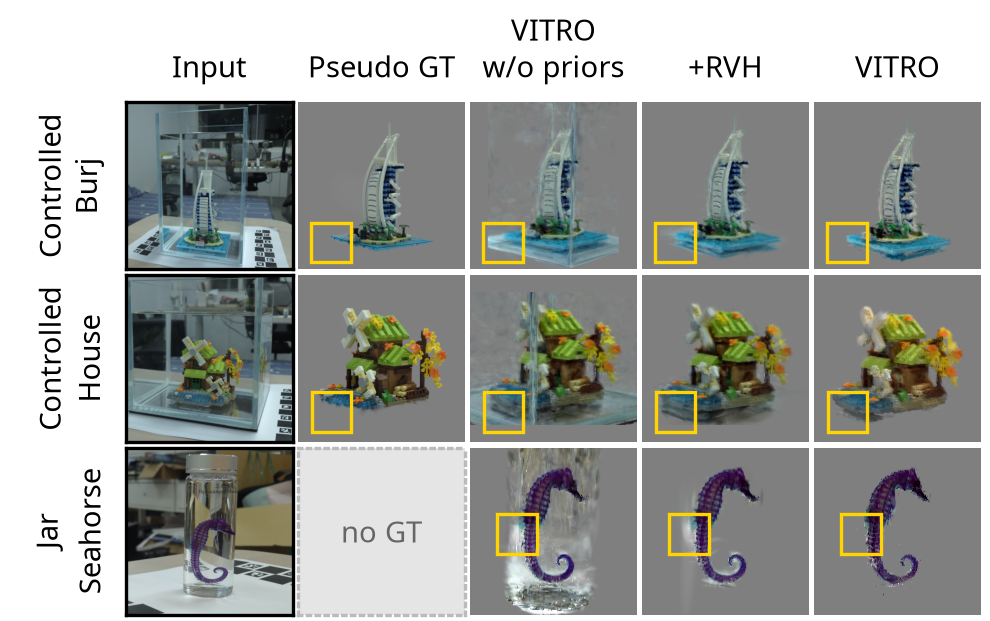}  % 11/14 user: 0.9 to fit 8 pages
% \vspace{-1mm}
\caption{\textbf{Effect of the priors: RVH removes the haze outside the hull, and Ref-IDU the haze inside.} Yellow boxes mark the haze without priors. The seahorse jar has no pseudo ground truth.}
\label{fig:10}
\end{figure}

\vspace{-1mm}
\subsection{Results on Real Data}
\label{sec:4.3}
\vspace{-1mm}

\paragraph{Controlled.} VITRO is best in every column of \cref{tab:4}, with half the CD of the best baseline. Here the table and container edges leave directions poorly observed, and the system alone (4.96\,mm) trails both agents: their hulls cannot grow haze, while the system wraps the object in it (\cref{fig:10}). Hulls, however, cannot carve concavities, so legs merge and gaps fill (supplement). Using the RVH to constrain training keeps both strengths and lowers the CD to 2.24\,mm, over 40\% below the agents, and Ref-IDU lowers the haze inside the hull from 0.409 to 0.144, improving SSIM and LPIPS.%
% 11/17 trim, kept for reference: and Ref-IDU then lowers the haze inside the hull from 0.409 to 0.144 and improves SSIM and LPIPS.
% 11/17 trim, kept for reference: ReNeuS and NU-NeRF fail on 2 and 4 scenes and reach about 26\,mm elsewhere.

% 11/14 user: Sec. 4.4 (in the wild) merged here as a paragraph to fit 8 pages
\vspace{-1mm}
\paragraph{In the wild.} On ReNeuS-Real and the jars, the priors lower VITRO's haze from 0.446 to 0.155 and from 0.467 to 0.156 (supplement), and VITRO keeps thin legs and antennae that Gaussian and implicit baselines lose (\cref{fig:9}).%
% \yulunliu{I think we could move this table to the suppl as there is no object GT.}

% 11/14 professor: Table 4 (in the wild) moved to the supplement
% \input{table/table4_in_the_wild}

\begin{table}[t]
\centering
\caption{\textbf{Ablation: refraction fixes the geometry, and the priors cut the haze.} Four synthetic scenes trained on upper-hemisphere views only. $^\dagger$As in \cref{tab:3}. Red: best. More in the supplement.%
% \yulunliu{Three ablations are missing here: (1) RVH using straight rays directly (i.e., ignoring refraction); (2) taking the RVH result directly as the output shape and coloring it with the refracted rays to produce the output; (3) removing the reference from IDU; and (4) removing growth rejection from IDU.}
}
\label{tab:6}
\vspace{-1mm}
\small
\setlength{\tabcolsep}{5.5pt}  % keeps the colored last column inside the rules without exceeding the column width
\begin{tabular}{@{}lrrrr}
\toprule
Setting & CD-L1$\downarrow$ & F1$\uparrow$ & PSNR$_\text{obj}\uparrow$ & haze$\downarrow$ \\
\midrule
3DGRT~\cite{3DGRT} & 0.1053$^\dagger$ & 0.120$^\dagger$ & 9.73$^\dagger$ & 0.240$^\dagger$ \\
+ refraction system & 0.0069 & 0.943 & 22.11 & 0.296 \\
+ RVH & 0.0063 & 0.958 & \best{27.55} & 0.193 \\
+ Ref-IDU & \best{0.0056} & \best{0.964} & 27.18 & \best{0.106} \\
\bottomrule
\end{tabular}
\end{table}

\vspace{-1mm}
\subsection{Ablation}
\label{sec:4.5}
\vspace{-1mm}

\paragraph{Components.} For incomplete coverage with ground truth, we train four synthetic scenes, one per container, on 60 upper-hemisphere views and test on views including the lower hemisphere, where only the RVH acts. In \cref{tab:6}, refraction cuts the CD from 0.1053 to 0.0069 but grows haze. RVH and Ref-IDU lower the haze from 0.296 to 0.193 and 0.106 and improve CD and F1. PSNR$_\text{obj}$ rises by 5.4\,dB with RVH and dips by 0.37\,dB with Ref-IDU, whose details are generated, and the trend holds without color correction.%
% 11/17 trim, was: To create incomplete coverage ... whose generated details differ from the ground truth, and the trend holds

\vspace{-1mm}
\paragraph{Relaxed inputs.} On 8 synthetic scenes, an averaged background barely changes the CD, and central differences learn $\eta$ within 0.012 in all but one scene. Fitted boxes and spheres match the ground truth, but the convex hulls of blobs and cylinders have normals 4 to 5$^\circ$ off and raise the CD to 0.025--0.074. With $\eta$ initialized up to $\pm$0.45 off on a box scene, central differences converge in all 15 runs, while autograd fails in 5 and errs by up to 0.519 (see supplement).

\vspace{-1mm}
\section{Conclusion}
\label{sec:5}
\vspace{-1mm}

We introduced VITRO, a Gaussian ray tracing method that refracts rays through closed containers with a confined medium, so sealed objects render alone in real time. Exact refraction turns the distorted photographs into priors against the haze the container hides: the RVH constrains training and keeps concavities, and Ref-IDU repairs renders from the photographs. VITRO halves the Chamfer distance of the strongest baseline, and the priors cut its haze on real specimens by about two-thirds. We hope it brings fluid-preserved collections into 3D. Data and code have been released.

% Code: https://github.com/Sytwu/VITRO
% Data: https://huggingface.co/datasets/Sytwu/VITRO

% 11/14 user: failure cases moved to the supplement (J) to fit 8 pages
\iffalse
\begin{figure}[t]
\centering
\includegraphics[width=\linewidth]{figure/fig9_limits.pdf}
\caption{\textbf{Failure cases.} (a) Seen from above, far from every photograph, the object is blurry and its details are generated by Ref-IDU. (b) The heavily dyed water of the Eiffel scene (inset) leaves the extracted object orange.}
\label{fig:11}
\end{figure}
\fi

\vspace{-1mm}
\paragraph{Limitations and future work.} The farthest views stay blurry, and the details Ref-IDU fills in there are generated, not measured, so morphometrics or identification should use the RVH-only version. A heavily tinted medium tints the extracted object, and floaters remain. Containers must be convex, cylinder hull fits and thick glass walls add error, and labels, shadows, and objects on the wall go unmodeled. Non-convex and layered containers come next.
% 11/17 trim, was: The farthest views stay blurry, and the details Ref-IDU fills in there are generated, not measured (supplement), so morphometrics or identification should use the RVH-only version. A heavily tinted medium leaves its tint on the extracted object, and floaters remain. Containers must be convex, convex-hull fits of cylinders and thick glass walls add error, and labels, shadows, and objects touching the wall go unmodeled. Non-convex containers and separate glass and liquid layers come next.

% \section*{LLM Usage Statement}
% We used an LLM-based assistant (Claude) in the research and in the writing.
% In the research it helped write and debug code for training, evaluation and data processing, run and monitor experiments, and script the figures.
% In the writing it helped draft and edit text, translate drafts into English and check grammar.
% The authors reviewed and verified all code, results and claims.
{
    \small
    \bibliographystyle{ieeenat_fullname}
    \bibliography{main}
}

\ifdefined\arxivversion
\appendix
\clearpage
\addtocontents{toc}{\protect\setcounter{tocdepth}{2}}
% The supplement itself: contents, overview, sections A, B, ... Shared by supp.tex and the arXiv version.
% \mainref{x} points into the main paper: \ref{M-x} through xr in supp.tex, \ref{x} in the arXiv version.
% 11/23: float-only pages start at the top instead of being centred, and columns are not stretched to the bottom
\makeatletter
\setlength{\@fptop}{0pt}\setlength{\@fpsep}{10pt}\setlength{\@fpbot}{0pt plus 1fil}
\setlength{\@dblfptop}{0pt}\setlength{\@dblfpsep}{10pt}\setlength{\@dblfpbot}{0pt plus 1fil}
\makeatother
\raggedbottom

%% Supplementary numbering: sections A, B, ...; Figure S1, Table S1, Eq. (S1)
\renewcommand{\thesection}{\Alph{section}}
\renewcommand{\thefigure}{S\arabic{figure}}
\renewcommand{\thetable}{S\arabic{table}}
\renewcommand{\theequation}{S\arabic{equation}}

% hyperref anchors follow the S numbers, so they do not clash with the main paper in the arXiv version
\renewcommand{\theHfigure}{S\arabic{figure}}
\renewcommand{\theHtable}{S\arabic{table}}
\renewcommand{\theHequation}{S\arabic{equation}}
\setcounter{figure}{0}\setcounter{table}{0}\setcounter{equation}{0}

\maketitlesupplementary  % title and "Supplementary Material" on top of the first page, in both versions
% 11/23 user: the contents fill the left column of page 1, and the text starts at the top of the right column
{\small\setcounter{tocdepth}{2}\tableofcontents}
\vfill\null\newpage

This supplement follows the order of the main paper. \Cref{sec:supp-a} gives the settings and derivations behind Sec.~\mainref{sec:3}, and \cref{sec:supp-b,sec:supp-c,sec:supp-d} the data, baselines, and metrics of Sec.~\mainref{sec:4.1}. \Cref{sec:supp-e,sec:supp-f,sec:supp-g} extend the ablations of Sec.~\mainref{sec:4.5} to the refraction model, the relaxed inputs, and the priors. \Cref{sec:supp-h,sec:supp-i} show every scene behind the main tables and Fig.~\mainref{fig:9}, with the in-the-wild means in \cref{tab:supp-h1}, and \cref{sec:supp-j} the failure cases. To keep the sections readable, \cref{sec:supp-l} gathers their detailed and per-scene tables and the per-scene figures, and \cref{sec:supp-k} gives the prompt of the coding agents. Where a table uses bold, it marks the best value in a column unless its caption or section says otherwise.

\renewcommand{\textfraction}{0.1}\renewcommand{\floatpagefraction}{0.8}
% Supp A (11/16, from docs/paper/Supp-EN.md A, user OK). Sections not yet converted are referenced as plain text (\cref{sec:supp-f3}).
\section{Implementation Details}
\label{sec:supp-a}

\subsection{Settings and extraction}
\label{sec:supp-a1}

VITRO builds on 3DGRT~\cite{3DGRT} and keeps its optimizer and densification settings. \cref{tab:supp-a1} lists the settings VITRO adds. Training starts from $10^5$ random Gaussians inside the container and runs for 30k steps on one RTX 4090 in a shared machine. To extract the object, we keep the Gaussians whose centers lie inside the container, cluster them with DBSCAN~\cite{DBSCAN}, and keep the clusters of which at least half lies inside the container shrunk to 90\% about its centroid, which drops the shell of Gaussians on the wall. If this keeps almost nothing, the largest cluster is kept instead. The DBSCAN radius is 3 times the median distance from a Gaussian to its 10th nearest neighbor.

\begin{table}[h]
\centering
\small
\caption{\textbf{Settings VITRO adds to 3DGRT.} SH stands for spherical harmonics.}
\label{tab:supp-a1}
\setlength{\tabcolsep}{4pt}
\begin{tabular}{@{}l l l@{}}
\toprule
Group & Setting & Value \\
\midrule
Rays & Segments per ray & at most 4 \\
\midrule
\multirow{4}{*}{Medium $F_\phi$} & Network & MLP, 2 layers of 128 \\
 & Input & degree-3 SH of $\mathbf{d}_k$ \\
 & Learning rate & $10^{-3}$ decaying to $10^{-5}$ \\
 & Gradient clipping & 1 \\
\midrule
\multirow{6}{*}{Priors} & $\lambda_{\text{hull}}$ & 0.03 \\
 & $\lambda_{\text{mask}}$ & 0.02 \\
 & $\lambda_{\text{color}}$ & 0.05 \\
 & Weight ramp & 0 to full, linear, steps 5k--15k \\
 & Hull margin & 0.02 on Synthetic \\
 & & per real scene, \cref{sec:supp-a2} \\
\midrule
\multirow{2}{*}{Ref-IDU} & Steps of the rounds & 10k, 15k, 20k, 25k \\
 & Views per round & 24 \\
\midrule
Extraction & DBSCAN radius & $3\times$ median 10-NN distance \\
\bottomrule
\end{tabular}
\end{table}

\subsection{Refracted Visual Hull}
\label{sec:supp-a2}

Each training mask votes on every voxel its refracted rays cross, for the object if one of those rays falls in the mask and against it otherwise, and a voxel stays in the hull if a share $\tau$ of its votes is for the object. We use $\tau=0.9$ on Synthetic and $\tau=0.8$ with masks widened by 3 pixels in the wild. On Controlled, the flat walls of the tanks mirror the object into some masks and all poses carry small errors, so the hull of every scene is refined automatically. A first hull is carved leniently with masks widened by 1 pixel and $\tau=0.95$. Each of 5 rounds then shifts every mask by up to 4 pixels at a quarter of the resolution to where it best matches the projection of the hull, drops masks that match far worse than the others, and carves again without widening, choosing $\tau$ among 1.0, 0.95, 0.9, 0.85, and 0.8 as the one whose hull best reproduces the masks. The margin of the hull prior is the 95th percentile of how far the masks reach beyond the projection of the hull. \cref{fig:supp-a2} shows the three cases the refinement handles. \cref{tab:supp-a2} lists the SAM3~\cite{SAM3} prompts.

\begin{figure}[t]
\centering
\includegraphics[width=\linewidth]{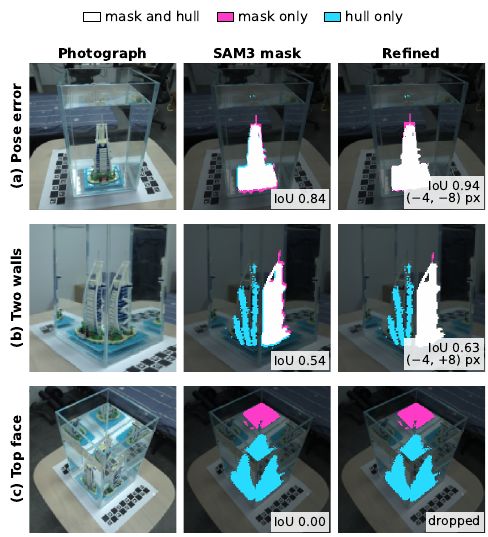}
\caption{\textbf{Mask refinement on Burj-Al-Arab.} Masks are drawn over the projection of the hull, with their IoU and shift in full-resolution pixels. (a) A small pose error, fixed by the shift. (b) Seen through two walls, the object appears twice and SAM3 marks one copy. (c) SAM3 marks the reflection on the top face, so the mask is dropped.}
\label{fig:supp-a2}
\end{figure}

\subsection{Ref-IDU}
\label{sec:supp-a3}

We repair renders with the 4-bit FLUX.2 [dev] model~\cite{FLUX2} at $1024\times1024$ pixels, with 28 steps, a guidance scale of 4, and a fixed seed. The 150 virtual cameras look at the center of the hull from the mean distance of the photographs, at elevations 0$^\circ$, 15$^\circ$, 30$^\circ$, 45$^\circ$, and 60$^\circ$ and every 12$^\circ$ in azimuth. Directions below 0$^\circ$ are not repaired, as the table blocks them on real data, and rely on the RVH alone. A direction becomes eligible once it lies within 30$^\circ$ of a photograph or of a direction repaired in an earlier round, and each round repairs the 24 haziest eligible directions. \cref{fig:supp-a3} shows the directions of one scene. FLUX.2 sees the render first and then the 3 photographs closest in direction, each cropped by its SAM3 mask, with the prompt below. The object and the container are the names of \cref{tab:supp-a2}, and ReNeuS-Real uses ``clear resin block'' for the container.

\begin{quote}
\small\itshape
Image 1 is a rough 3D rendering, on a plain grey background, of the \{object\} that images 2, 3 and 4 show embedded in the \{container\}, seen from nearly the same direction as image 2. Redraw image 1 as a clean, sharp photograph of that \{object\} alone on the same plain grey background. Keep its position, size, pose and outline exactly as in image 1. Replace the blurry streaks, haze and floating specks with the thin, sharp parts the reference images show. No \{container\}, no reflections, no shadow.
\end{quote}

The variant without references in \cref{sec:supp-g4} gives FLUX.2 only the render and asks for thin, sharp parts without pointing to reference images. SAM3 segments each repair with the object prompt, and the repair is kept if at least $\kappa=95\%$ of its silhouette lies inside the render silhouette dilated by 8 pixels. \cref{sec:supp-g5} reports how many repairs this rejects.

\begin{figure}[t]
\centering
\includegraphics[width=\linewidth]{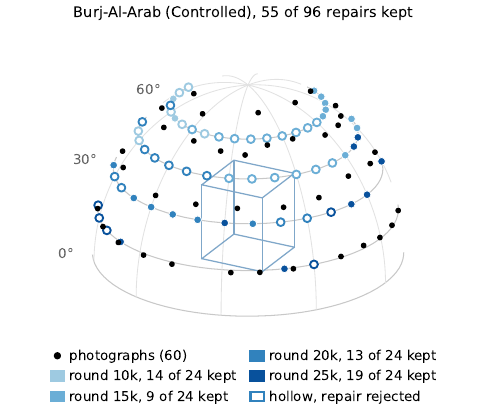}
\caption{\textbf{Ref-IDU directions on Burj-Al-Arab.} The hemisphere of directions around the container is seen from one side, and directions behind it are hidden. Gray rings are the 5 elevations of the 150 candidate directions. A colored circle is a repaired direction, darker for later rounds, and a hollow circle a repair dropped by the rejection of \cref{sec:supp-g5}. Black dots are photographs. The counts in the legend cover all directions, and 55 of the 96 repairs are kept.}
\label{fig:supp-a3}
\end{figure}

\subsection{Training time}
\label{sec:supp-a4}

VITRO trains in 29 minutes without priors and in 5.6 to 8.2 hours with them, against about 6 hours for ReNeuS and GLINT and 17 hours for NU-NeRF. Ref-IDU takes about 5 of these hours, 66\% of the total on ReNeuS-Real and 83 to 89\% on the other datasets. Each round renders, repairs, and segments 24 views in 75 to 80 minutes, about 3 minutes per view, most of it in FLUX.2. \cref{tab:supp-a4} splits the times per dataset.

\begin{table}[t]
\centering
\small
\caption{\textbf{Training time of VITRO per component.} 30k steps with 4 Ref-IDU rounds on one RTX 4090 in a shared machine, so other jobs add to the times. Ref-IDU is the time from the first to the last output file of each round, summed over the rounds. \# is the number of scenes. Optim.\ is the optimization time, the total minus Ref-IDU for each scene, and covers the steps of the Gaussians and the medium with the priors. Each cell gives the mean and the sample standard deviation over the scenes.}
\label{tab:supp-a4}
\setlength{\tabcolsep}{3pt}
\begin{tabular}{@{}l c c c c@{}}
\toprule
Data & \# & Optim.\,(h) & Ref-IDU\,(h) & Total\,(h) \\
\midrule
Synthetic, 60 views & 4 & $0.6\pm0.1$ & $5.1\pm0.1$ & $5.7\pm0.1$ \\
Controlled & 7 & $1.1\pm0.2$ & $5.3\pm0.3$ & $6.4\pm0.4$ \\
ReNeuS-Real & 8 & $2.6\pm0.2$ & $5.1\pm0.1$ & $7.6\pm0.3$ \\
Specimen jars & 3 & $1.0\pm0.0$ & $5.2\pm0.1$ & $6.2\pm0.1$ \\
\bottomrule
\end{tabular}
\end{table}

\subsection{Forward and backward pass of the medium}
\label{sec:supp-a5}

The medium is integrated inside the OptiX kernel along every segment, not applied as a tint afterwards. This section derives the gradients the kernel computes.

\paragraph{Forward.} On segment $k$ with direction $\mathbf{d}_k$, $F_\phi(\mathbf{d}_k)$ gives $\mathbf{c}^{\text{med}}$, $\boldsymbol{\sigma}^{\text{attn}}$, and $\boldsymbol{\sigma}^{\text{bs}}$, constant along the segment and separate per channel. The segment hits Gaussians $i=1,\dots,m$ at distances $t_i$, with medium depths $s_i=s_0+t_i$, where $s_0$ is the length already travelled inside the container and $s_{m+1}$ is the depth at the end of the segment. With $A_i=A(s_i)$, $B_i=B(s_i)$, $T_1=1$, and $T_{i+1}=T_i(1-\alpha_i)$, the color of the segment is Eq.~(\mainref{eq:3}) of the main paper,
{\small
\begin{equation}
C=\sum_{i=1}^{m}T_i\alpha_i\mathbf{c}_iA_i+\sum_{i=1}^{m+1}T_i\,\mathbf{c}^{\text{med}}(B_{i-1}-B_i).
\label{eq:supp-fwd}
\end{equation}}%
The kernel accumulates it front to back. Each accepted hit adds its color times $A_i$ and the medium in front of it, and the medium behind the last hit is added at the end.

\paragraph{Gradients of the medium.} With $\mathbf{g}=\partial\mathcal{L}/\partial C$ per channel,
{\small
\begin{equation}
\begin{aligned}
\frac{\partial C}{\partial\mathbf{c}^{\text{med}}}&=\sum_{i=1}^{m+1}T_i(B_{i-1}-B_i),\\
\frac{\partial C}{\partial\boldsymbol{\sigma}^{\text{bs}}}&=\sum_{i=1}^{m+1}T_i\,\mathbf{c}^{\text{med}}\big(s_iB_i-s_{i-1}B_{i-1}\big),\\
\frac{\partial C}{\partial\boldsymbol{\sigma}^{\text{attn}}}&=-\sum_{i=1}^{m}T_i\alpha_i\mathbf{c}_i\,s_iA_i.
\end{aligned}
\label{eq:supp-med}
\end{equation}}%
The backward kernel replays the same hits, accumulates the three sums, and writes $\mathbf{g}\odot\partial C/\partial(\cdot)$ for every segment of every ray.

\paragraph{Gradients of the Gaussians.} Let $\bar R_i$ be all light behind hit $i$, from Gaussians and medium, divided by $T_{i+1}$. Then
{\small
\begin{equation}
\frac{\partial C}{\partial\mathbf{c}_i}=T_i\alpha_iA_i,\qquad \frac{\partial C}{\partial\alpha_i}=T_i\big(\mathbf{c}_iA_i-\bar R_i\big).
\label{eq:supp-gs}
\end{equation}}%
Without a medium $A_i=1$ and these are the gradients of 3DGRT. We therefore reuse its per-hit backward unchanged. Before each call we divide the radiance it accumulates by $A_i$ and multiply the incoming gradient by $A_i$, so it sees a ray without medium and returns exactly \cref{eq:supp-gs}. From $\alpha_i$ the gradient flows to position, rotation, scale, and opacity as in 3DGRT.

\paragraph{Segments and the network.} Eqs.~(\mainref{eq:4}) and (\mainref{eq:5}) of the main paper composite the segments in PyTorch. Autograd carries the coefficient gradients from the kernel through the sigmoid of the color and the softplus of the two coefficients to the weights $\phi$, and also differentiates the attenuation $A(s_{\text{end}})$ of the far background.

\paragraph{What has no gradient.} The directions $\mathbf{d}_k$ and the segment bounds are inputs of the kernel. They depend on $\eta$ and the container, which is why $\eta$ is learned by central differences (\cref{sec:supp-f3}). $A_i$ and $B_i$ also depend on the hit distance $t_i$ and thus on the position of the Gaussian. We do not propagate this term, so positions receive gradients only through $\alpha_i$. The error is of the order of $\boldsymbol{\sigma}^{\text{attn}}\delta t$, where $\delta t$ is the shift of the hit distance, and small in a faint medium.

\paragraph{Check.} A unit test compares the analytic gradients of the medium color, $\boldsymbol{\sigma}^{\text{attn}}$, $\boldsymbol{\sigma}^{\text{bs}}$, and the opacities and colors of the Gaussians with central differences at $\epsilon=10^{-2}$ along random directions. All agree within 2\%. Positions are not tested because of the term above.

% Supp B (11/16, from docs/paper/Supp-EN.md B, user OK). Numbers recounted 11/16 on gpu1 (3dgrut-R2-runs/tmp/bdata_1114.py).
\section{Dataset Curation}
\label{sec:supp-b}

\subsection{Synthetic}
\label{sec:supp-b1}

Synthetic has 32 scenes, eight objects in each of four containers (\cref{tab:supp-b1}). Boxes and cylinders hold aquatic animals, blobs hold insects, and spheres hold flowers and plants. The objects are 32 CC0 models by ffish.asia and floraZia.com on Sketchfab, and the backgrounds are eight CC0 environment maps from Poly Haven, indoor and outdoor, ranging from a plain photo studio to the fine panes of a greenhouse. Each map appears in one scene of every container. The Blender pipeline that builds the scenes will be released.

Boxes, cylinders, and spheres hold the medium inside a 12\,mm glass wall of $\eta=1.5$, about 1 to 7\% of the container width, which VITRO does not model, and \cref{sec:supp-e2} measures its effect. Blobs are solid amber without a wall. Boxes and cylinders are scaled so that the object fills 90\% of them, while spheres have a fixed radius. No medium is clear. Boxes hold pale yellow formalin and cylinders a pale green preserving fluid, both tinted at the surface only. Amber absorbs light throughout its volume and has a surface roughness of 0.08, which slightly blurs the refraction compared with our perfectly smooth tracer. Spheres hold glycerin with slight scattering and no tint. Each scene draws its tint concentration within $\pm$30\%, $\pm$18\% for amber, and the scattering of glycerin within $\pm$12\%. The ground-truth object images carry none of this color, which is why the extracted-object metrics fit a per-channel gain (\cref{sec:supp-d1}).

We render with Blender Cycles at 800$\times$800 pixels with 512 samples per pixel and denoising, up to 64 bounces in total and through transparent surfaces, up to 24 diffuse, glossy, and volume bounces, and refractive caustics. The camera has a focal length of 1111 pixels and thus a field of view of about 40$^\circ$. Its 200 views are spread evenly over the full sphere at a distance fixed for each container and split 8:1:1 into 160 training, 20 validation, and 20 test views with a fixed seed. The scenes have no ground, so views from below look up at the environment map. The ground truth is the object rendered without the container from the 20 test views, together with its mesh. For the ablations of the main paper, we keep only the training views above the center of the container and pick 60 of them by the farthest-point selection of \cref{sec:supp-b2}. The test views stay the 20 of the full scene, including those from below. \cref{sec:supp-i} shows every scene with its ground truth.

\subsection{Controlled capture and pseudo GT}
\label{sec:supp-b2}

We capture every object twice on the same ChArUco board~\cite{garrido2014automatic}, first on its own and then inside the container, so both reconstructions share the metric frame of the board. Both times we place the object upright at about the same spot on the board and facing the same way, as far as we can by hand. The two reconstructions then differ only by a small turn about the vertical axis and a small shift, which gives the alignment below a good start. The objects are built from plastic bricks, which float, so double-sided foam tape holds them to the floor of the container. Filling the container leaves air bubbles on the object and the walls, which we brush off with a soft watercolor brush before capturing. Where the water is tinted, we use food coloring, which dissolves evenly, unlike the watercolor paint we tried first. All real captures, Controlled and in the wild, use a Samsung Galaxy S25+ with fixed settings, ISO 64, 1/15\,s, a white balance of 5000\,K, and manual focus, and a clip-on polarizing filter reduces reflections off the container. Four scenes use one of two box-shaped tanks, and three use a cylindrical jar, and four have tinted water (\cref{tab:supp-b2}). The short tank is filled to about 12\,cm. \cref{tab:supp-b3} lists the materials, and \cref{fig:supp-b3} shows how the containers distort the view.

COLMAP~\cite{schoenberger2016sfm} registers all photographs of a capture, and the board then gives the metric scale and the upward direction, with one unit being 1\,dm. Images are downsampled 4 times to 1000$\times$750. Every tenth photograph in capture order is held out for testing, and up to 20 others for validation, shared by all versions of a scene. Of the rest, we drop blurred photographs, whose variance of the Laplacian is below half the median of the scene, and pick 60 training views one at a time, each the farthest in direction from those already picked. The specimen jars (\cref{sec:supp-b3}) and the Synthetic subset (\cref{sec:supp-b1}) use the same selection. The container is fitted to SAM3~\cite{SAM3} silhouettes as in Sec.~\mainref{sec:3.3} of the main paper.

Pixel-aligned ground truth would be photographs of the object without the container from the very cameras of the test views, and these cannot be taken. The object is taped to the floor of the container, so the container cannot be lifted away without moving the object, and a handheld phone cannot return to the same poses. We therefore compare in 3D and render from the cameras of the clean capture. The pseudo ground truth is a reconstruction of the clean capture by our code at $\eta=1$, which is 3DGRT~\cite{3DGRT} without a container, run for 30k steps from COLMAP points and kept inside a box around the object above the board. Both reconstructions are metric, so a rigid motion without scale aligns them, and we estimate it with ICP~\cite{besl1992method}, the iterative closest point method. ICP alternates two steps, pairing every point of the extracted object with the nearest point of the pseudo ground truth and solving in closed form for the motion that brings the pairs closest. We sample 100k points on each surface, fit only the closest 80\% of the pairs in each of 60 iterations so that haze and parts seen in one capture only do not pull the fit, and start from matched centroids and no rotation. Since the object stands upright in both captures, the rotation is restricted to the vertical axis, which leaves 4 degrees of freedom (DoF), one turn and a 3D translation, instead of the 6 of free ICP. We report CD and F1 at 5\,mm on the aligned points inside the bounding box of the pseudo ground truth. For images, the method itself is not moved. The inverse of this motion, $T$ in \cref{fig:supp-b2}, carries each clean test camera into the frame of the method, the method renders its extracted object from there, and the render is compared with the clean photograph on the union of both object regions (\cref{fig:supp-b2}).

\cref{tab:supp-b4} compares this alignment with two others. Free 6-DoF ICP from the best of 24 starting rotations tilts hazy reconstructions by 13 to 29$^\circ$ on average and up to 56$^\circ$ in one scene to fit their haze, while it tilts VITRO by 1$^\circ$, and among the methods it aligns in at least 6 scenes the ranking is the same. Starting the 4-DoF ICP from the best of 24 rotations shows why the start matters. A hazy reconstruction looks much the same from every side, so CD hardly tells its headings apart, and this ICP turns most reconstructions by 39 to 109$^\circ$ on average, often by about 180$^\circ$, and even VITRO by 91$^\circ$ on the square Elizabeth-Tower at the same CD. The matching placement of the two captures fixes the heading instead, so we start from no rotation, and the alignment then turns VITRO by 2$^\circ$ on average. The two starts differ in CD by at most 2.2\,mm, for NU-NeRF, and keep the ranking except between NU-NeRF and ReNeuS, which average over 3 and 5 different scenes. Reconstructing the clean capture from two disjoint halves of its photographs gives pseudo ground truths 0.65\,mm apart in CD, 0.58 to 0.74\,mm per scene, with an F1 at 5\,mm of 0.999, far below the 1.96\,mm of VITRO.

\begin{figure*}[t]
\centering
\includegraphics[width=\textwidth]{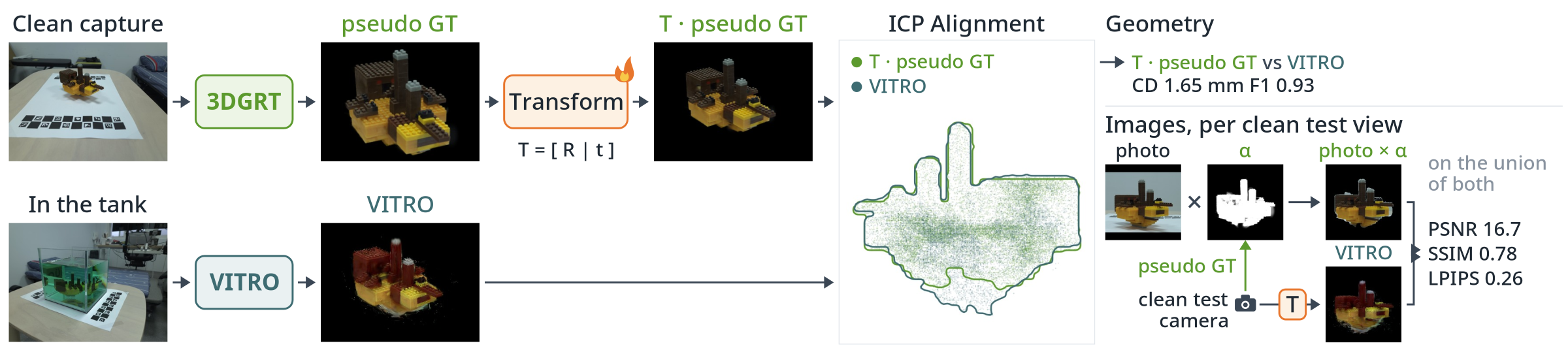}
\caption{\textbf{Pseudo ground truth and scoring on Controlled, shown on Pirate-Ship.} The clean capture on the same board is reconstructed as the pseudo ground truth. ICP gives the rigid motion $T$, a turn about the vertical axis and a translation, that carries the pseudo ground truth into the frame of the extracted object, where CD and F1 compare the two. For the images, $T$ moves each clean test camera instead, so its pose is multiplied by $T$ and its view matrix by $T^{-1}$, and the extracted object, left in place, is rendered from it. The unmoved camera renders the pseudo ground truth for its opacity $\alpha$, and the render is compared with the clean photograph masked by $\alpha$ on the union of both object regions. The flame marks $T$, the only estimated quantity, and the metrics are means over the test views.}
\label{fig:supp-b2}
\end{figure*}

\begin{figure*}[t]
\centering
\includegraphics[width=\textwidth]{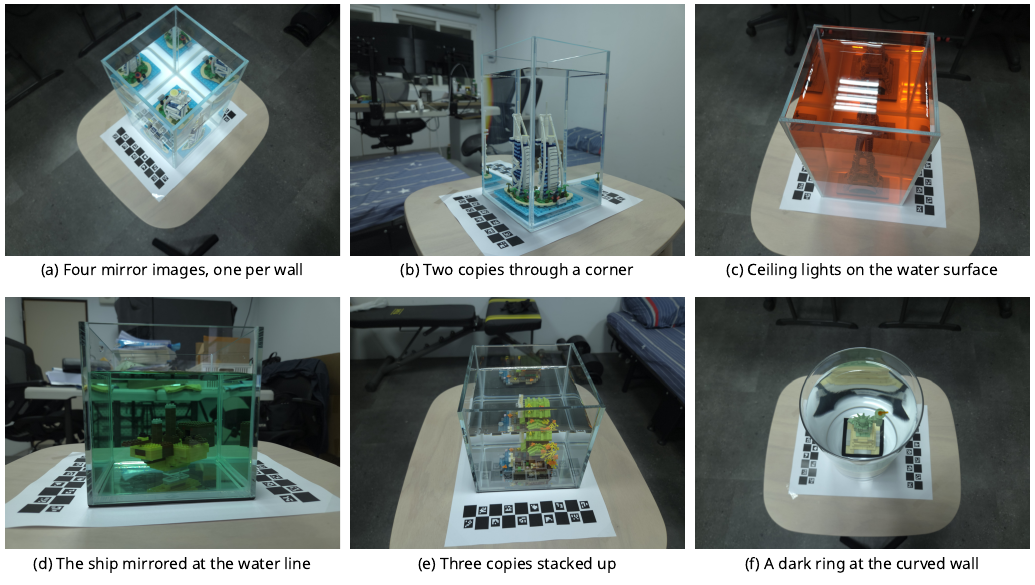}
\caption{\textbf{What the containers do to the view, in raw Controlled photographs.} The flat walls and the water surface of the tanks mirror the object (a, d) or show it several times (b, e), the water surface reflects the ceiling lights (c), and the curved wall of the jar adds a dark ring (f). The left wall in (b) also splits the light into colors. \cref{fig:supp-a2} shows how the mask refinement handles such views.}
\label{fig:supp-b3}
\end{figure*}

\subsection{In the wild}
\label{sec:supp-b3}

ReNeuS~\cite{ReNeuS} released sample01 to sample09 of its resin specimens, but sample02 lacks the camera intrinsics and COLMAP poses, so ReNeuS-Real has the other eight. Each has 60 training photographs taken from above at about 1750$\times$1500 pixels, and we keep the test split of the dataset. We use the container mesh of the dataset, the default index of 1.45 of the official ReNeuS release, and a constant environment light, the mean background color.

We bought three specimen jars holding a seahorse, a lobster, and a sturgeon in a preserving fluid (\cref{tab:supp-b5}). They are captured with the same phone and settings as Controlled, with the focus adjusted for each jar, and stand on the same board, so they also have metric scale. COLMAP registers 390, 401, and 317 photographs, split as in \cref{sec:supp-b2}. The containers, about 4.6\,cm across and 13 to 19\,cm tall with their metal lids, are fitted from SAM3 silhouettes. We do not know the fluid, so we assume a common ethanol-based preservative and use the index of ethanol, 1.36. The specimens cannot be taken out, so the jars have no pseudo ground truth and are judged by haze (\cref{sec:supp-h0}) and visually (\cref{sec:supp-i}).

% Supp C (11/16, from docs/paper/Supp-EN.md C, user OK). ReNeuS-Real eta 1.45, the default of the official ReNeuS code (11/23 user: no 1.5 rerun numbers here, rebuttal only).
\section{Baseline Setup}
\label{sec:supp-c}

\subsection{Common setup}
\label{sec:supp-c1}

All methods see the same training photographs and cameras and are scored on the same test views by one script. Methods that take a container, an index, or a background get ours. These are ReNeuS~\cite{ReNeuS}, GLINT~\cite{GLINT} for its initialization, the coding agents, and VITRO, while NU-NeRF~\cite{NUNeRF} reconstructs its own outer surface and predicts its own index. Each method renders the extracted object, the object without the container, from the test views with its own renderer on black, and \cref{tab:supp-c1} lists how each one removes its container. Geometry is measured the same way for all methods. On each test view, we back-project by the expected depth the pixels inside the ground-truth object mask whose rendered opacity reaches 0.9, 10k points per view, and for the meshes of the agents we take the first hit of each such ray. On Controlled, the points come from 64 views spread around the object and are aligned to the pseudo ground truth as in \cref{sec:supp-b2}. Training times come from the logs of each method. Each baseline otherwise runs its official code with default settings, and \cref{tab:supp-c1} and this section give every change we made. RVH + color of the main paper, the RVH of VITRO colored with the photographs, is studied in \cref{sec:supp-g3}.

\subsection{3DGS, 3DGRT, and GLINT}
\label{sec:supp-c2}

3DGS~\cite{3DGS}, 3DGRT~\cite{3DGRT}, and GLINT~\cite{GLINT} model no closed refractive container, so they cannot turn refraction off. Their extracted object keeps the Gaussians inside the container, cleans them with the same DBSCAN as VITRO, and renders them with straight rays. It keeps the distortion and, for 3DGS and 3DGRT, often parts of the container, which is why their extracted-object metrics carry a dagger in the main tables. 3DGRT is our system with refraction, the medium, and reflection turned off, so it shares our initialization, training settings, and cameras. 3DGS composites its render over the known background on Synthetic and ReNeuS-Real and learns the room on our own captures. GLINT models thin glass that does not bend light and separates the glass from the rest by a transparency threshold, which we choose per scene by sweeping it against the container mask. We initialize GLINT from points on the container mesh and an environment sphere. On Synthetic, our conversion also sampled the ground-truth object mesh, so that in Blob-JewelBug 16\% of the initial points lie on the object. This favors GLINT, and we keep its results as they are.

\subsection{ReNeuS and NU-NeRF}
\label{sec:supp-c3}

ReNeuS~\cite{ReNeuS} receives our container mesh and $\eta$. On ReNeuS-Real, $\eta$ is 1.45 for ReNeuS, VITRO, and the agents, the default of the official ReNeuS code. NU-NeRF~\cite{NUNeRF} reconstructs the outer surface itself and predicts the index with its network, so it does not use ours. Its sampling range is fixed in the code, so we scale each scene once, cameras and meshes by the same factor, which leaves every pixel unchanged, and convert CD back to the original units. Neither method renders the object alone, so we add the same rule to both, taken from the inner-only rendering of NU-NeRF. A straight ray is volume-rendered through the field of the object and kept only if the SDF of the object drops below zero along it, and the rest is background. This runs at 0.09\,FPS for ReNeuS and 0.01\,FPS for NU-NeRF on Synthetic. On Controlled, the geometry of NU-NeRF comes from ray casting its inner mesh after removing the faces on the wall.

On Controlled, ReNeuS fails on the two cylinders Elizabeth-Tower and Leaning-Tower-of-Pisa. It fills the container with a solid whose surface lies on the wall, so none of its points falls inside the container and CD is undefined. NU-NeRF fails on the four tanks Burj-Al-Arab, Eiffel-Tower, House, and Pirate-Ship. Its training finishes, but the whole inner surface lies on the container wall, and removing the faces on the wall leaves nothing. On ReNeuS-Real, NU-NeRF finds no inner surface in sample04 to sample07, and on Synthetic it finds no point in Cube-LongArmOctopus, Cube-YellowGoosefish, and Cube-YellowfinTuna. In all these cases the method does not separate the object, and the tables average each missing metric over the other scenes, marked by a superscript.

\subsection{Coding agents}
\label{sec:supp-c4}

Opus 5.5 runs in Claude Code~\cite{ClaudeCode} with the model \texttt{claude-opus-5-5}, and Sol 6.1 in Codex~\cite{Codex} with \texttt{gpt-6.1-sol}. Each agent gets the same prompt once per scene, given in full in \cref{sec:supp-k}, and works alone in a sandbox with one GPU for 60 minutes of working time. The sandbox lets it read only the inputs, Blender, and its own CLI, and write only its work folder. The inputs are the training and validation images with their cameras, the container mesh, $\eta$, the environment map or background color, and the script that later renders its scene for scoring. Web search and fetching are turned off. The prompt asks for a Blender scene with the container, the medium, and the object in separate collections, explains how it will be scored, forbids fitting anything to the validation images, and asks the agent to estimate every coefficient of the medium from the training images and log its decisions. No one answers questions or intervenes during a run. If an agent ends its turn with more than 5 minutes left, it is told the time left and resumed in the same conversation, at most 3 times. Opus was resumed 142 times over its 50 runs, and Sol twice. Pauses for subscription limits, API errors, or another user taking the GPU do not count as working time. Both agents delivered a scene that renders and is scored in all 50 runs, using on average 53 minutes for Opus and 57 for Sol (\cref{tab:supp-c2}). One 60-minute run used about 38\% of the 5-hour quota and 3\% of the weekly quota of a Claude subscription for Opus, and 47\% and 7\% of a ChatGPT Plus subscription for Sol, which is why we did not run more agents.

The agents choose the number of Cycles samples in their own Blender scenes, from 8 to 128. Rendering all scenes again at 64 samples changes PSNR by at most 0.01\,dB and SSIM and LPIPS by at most 0.0003, so the main tables keep their own settings (\cref{tab:supp-c3}). We do not compare FPS between the two. The renders at their own samples ran on a free GPU right after each run, while those at 64 samples ran later as one batch on GPUs shared with other jobs. There, even the synthetic scenes whose own setting was already 64 samples render at only 54\% of their earlier speed for Opus and 57\% for Sol.

\begin{table*}[t]
\centering
\small
\caption{\textbf{Coding agents at their own Cycles samples and at 64.} For each agent, the first row uses its own samples, whose mean over the scenes is given, the second row 64 samples, and the shaded $\Delta$ row is the second minus the first. FPS is given at their own samples only, since the renders at 64 samples ran on GPUs shared with other jobs (\cref{sec:supp-c4}). Controlled renders all use 64 samples. --: no object ground truth.}
\label{tab:supp-c3}
\definecolor{deltabg}{gray}{0.92}
\setlength{\tabcolsep}{4pt}
\begin{tabular}{@{}l l l rrr rrr rr@{}}
\toprule
& & & \multicolumn{3}{c}{Refracted view} & \multicolumn{3}{c}{Extracted object} & \multicolumn{2}{c}{Speed} \\
\cmidrule(lr){4-6} \cmidrule(lr){7-9} \cmidrule(l){10-11}
Data & Agent & Samples & PSNR$_\text{refr}\uparrow$ & SSIM$_\text{refr}\uparrow$ & LPIPS$_\text{refr}\downarrow$ & PSNR$_\text{obj}\uparrow$ & SSIM$_\text{obj}\uparrow$ & LPIPS$_\text{obj}\downarrow$ & FPS$_\text{refr}\uparrow$ & FPS$_\text{obj}\uparrow$ \\
\midrule
Synthetic & Opus 5.5 & Own, 76 & 22.56 & 0.9612 & 0.0531 & 23.31 & 0.9698 & 0.0332 & 4.7 & 12.2 \\
 & & 64 & 22.56 & 0.9610 & 0.0534 & 23.31 & 0.9698 & 0.0332 &  &  \\
\rowcolor{deltabg} & & $\Delta$ & 0.00 & $-$0.0002 & $+$0.0003 & 0.00 & 0.0000 & 0.0000 &  &  \\
\cmidrule(l){2-11}
 & Sol 6.1 & Own, 68 & 23.50 & 0.9634 & 0.0459 & 24.52 & 0.9748 & 0.0248 & 4.6 & 11.9 \\
 & & 64 & 23.50 & 0.9634 & 0.0459 & 24.52 & 0.9749 & 0.0248 &  &  \\
\rowcolor{deltabg} & & $\Delta$ & 0.00 & 0.0000 & 0.0000 & 0.00 & $+$0.0001 & 0.0000 &  &  \\
\midrule
ReNeuS-Real & Opus 5.5 & Own, 35 & 18.87 & 0.9788 & 0.0398 & -- & -- & -- & 3.3 & 4.9 \\
 & & 64 & 18.86 & 0.9787 & 0.0398 & -- & -- & -- &  &  \\
\rowcolor{deltabg} & & $\Delta$ & $-$0.01 & $-$0.0001 & 0.0000 & -- & -- & -- &  &  \\
\cmidrule(l){2-11}
 & Sol 6.1 & Own, 43 & 19.19 & 0.9790 & 0.0375 & -- & -- & -- & 2.3 & 4.1 \\
 & & 64 & 19.19 & 0.9790 & 0.0375 & -- & -- & -- &  &  \\
\rowcolor{deltabg} & & $\Delta$ & 0.00 & 0.0000 & 0.0000 & -- & -- & -- &  &  \\
\midrule
Specimen jars & Opus 5.5 & Own, 43 & 18.14 & 0.9827 & 0.0187 & -- & -- & -- & 11.5 & 21.3 \\
 & & 64 & 18.14 & 0.9827 & 0.0187 & -- & -- & -- &  &  \\
\rowcolor{deltabg} & & $\Delta$ & 0.00 & 0.0000 & 0.0000 & -- & -- & -- &  &  \\
\cmidrule(l){2-11}
 & Sol 6.1 & Own, 48 & 18.00 & 0.9836 & 0.0167 & -- & -- & -- & 5.0 & 13.5 \\
 & & 64 & 18.00 & 0.9836 & 0.0166 & -- & -- & -- &  &  \\
\rowcolor{deltabg} & & $\Delta$ & 0.00 & 0.0000 & $-$0.0001 & -- & -- & -- &  &  \\
\bottomrule
\end{tabular}
\end{table*}

% Supp D (11/16, from docs/paper/Supp-EN.md D, user OK). Numbers from Supp-Draft D, checked 11/16 against main Tables 2, 3, 5; RVH + color rows from Supp-Plan D decision 2.
\section{Evaluation Metrics}
\label{sec:supp-d}

\subsection{Color correction}
\label{sec:supp-d1}

The medium tints the extracted object, so before the extracted-object metrics each image gets a per-channel gain, fitted by least squares on the pixels of the ground-truth object inside the container silhouette. We leave out an offset, which would let haze pass as background. \Cref{tab:supp-d1} compares this gain with three other choices on Synthetic. Scoring the whole image after a per-channel affine fit lets the background dominate, and every method reaches an SSIM of about 0.98. Scoring inside the container without correction penalizes the tint as much as the haze. An affine fit over the whole container lets the offset turn haze into background color, and 3DGS, 3DGRT, and GLINT gain about 10\,dB from it. VITRO stays first and Sol second under all of them.

\begin{table*}[t]
\centering
\small
\caption{\textbf{Extracted-object metrics on Synthetic under other color corrections.} (a) Whole image, per-channel affine per image. (b) Inside the container silhouette, no correction. (c) Inside the container silhouette, per-channel affine fitted over the container. As in the main paper, VITRO runs without priors on Synthetic. Red, orange, and yellow mark the best, second, and third of each column.}
\label{tab:supp-d1}
\setlength{\tabcolsep}{3.5pt}
\begin{tabular}{@{}l rrr rrr rrr@{}}
\toprule
& \multicolumn{3}{c}{(a) Whole image, affine} & \multicolumn{3}{c}{(b) Container, none} & \multicolumn{3}{c}{(c) Container, affine} \\
\cmidrule(lr){2-4} \cmidrule(lr){5-7} \cmidrule(l){8-10}
Method & PSNR$_\text{obj}\uparrow$ & SSIM$_\text{obj}\uparrow$ & LPIPS$_\text{obj}\downarrow$ & PSNR$_\text{obj}\uparrow$ & SSIM$_\text{obj}\uparrow$ & LPIPS$_\text{obj}\downarrow$ & PSNR$_\text{obj}\uparrow$ & SSIM$_\text{obj}\uparrow$ & LPIPS$_\text{obj}\downarrow$ \\
\midrule
3DGS~\cite{3DGS} & 18.08 & 0.9817 & 0.0262 & 7.52 & 0.7998 & 0.1727 & 17.68 & 0.8213 & 0.1307 \\
3DGRT~\cite{3DGRT} & 18.15 & 0.9816 & 0.0252 & 7.45 & 0.7957 & 0.1771 & 17.67 & 0.8212 & 0.1334 \\
GLINT~\cite{GLINT} & 18.00 & 0.9819 & 0.0279 & 7.59 & 0.8062 & 0.1716 & 17.61 & 0.8190 & 0.1176 \\
\midrule
ReNeuS~\cite{ReNeuS} & 18.10 & 0.9824 & 0.0283 & 10.83 & 0.8795 & 0.1266 & 17.93 & 0.8227 & 0.1129 \\
NU-NeRF~\cite{NUNeRF} & 19.08 & \thd{0.9838} & 0.0251 & 15.54 & 0.9116 & 0.0884 & 19.90 & 0.8655 & 0.0917 \\
\midrule
Opus 5.5~\cite{ClaudeCode} & \thd{19.36} & 0.9831 & \thd{0.0213} & \thd{22.62} & \thd{0.9693} & \thd{0.0335} & \thd{23.63} & \thd{0.9319} & \thd{0.0517} \\
Sol 6.1~\cite{Codex} & \snd{20.57} & \snd{0.9853} & \snd{0.0165} & \snd{23.91} & \snd{0.9744} & \snd{0.0250} & \snd{24.78} & \snd{0.9371} & \snd{0.0428} \\
\midrule
RVH + color & 18.51 & 0.9805 & 0.0251 & 18.57 & 0.9544 & 0.0469 & 20.80 & 0.9197 & 0.0599 \\
\midrule
VITRO (Ours) w/o priors & \best{26.23} & \best{0.9949} & \best{0.0074} & \best{27.76} & \best{0.9795} & \best{0.0228} & \best{29.20} & \best{0.9631} & \best{0.0325} \\
\bottomrule
\end{tabular}
\end{table*}

\Cref{tab:supp-d2} puts the metrics without correction next to the per-channel gain of the main paper, on Synthetic and Controlled. The gain mostly changes PSNR, while SSIM and LPIPS move by at most 0.014. VITRO stays first on Synthetic either way. On Controlled, without the gain, +RVH has a higher PSNR than the full method, 14.90 against 14.35\,dB, while the full method keeps the best SSIM and LPIPS. The gain absorbs exposure and white-balance differences between the two captures, which would otherwise count as error for every method. In the ablation of the main paper, PSNR$_\text{obj}$ without correction is 6.46, 22.71, 26.98, and 26.33\,dB for 3DGRT, the system, +RVH, and +Ref-IDU, against 9.73, 22.11, 27.55, and 27.18\,dB with the gain. Only the system alone scores slightly higher without it. Its gain is fitted on the object pixels, and applying it to the surrounding haze, which is also scored, adds error there. With the affine fit over the container, RVH still raises the system from 25.16 to 27.71\,dB. The Synthetic CD and F1 of NU-NeRF cover the 29 scenes where it finds points (\cref{sec:supp-c3}), and on these 29 scenes alone the ranking in CD-L1 stays the same, 0.0057 for VITRO, 0.0138 for Sol, and 0.0206 for Opus.

\begin{table*}[t]
\centering
\small
\caption{\textbf{Extracted-object metrics without correction and with the per-channel gain of the main paper.} \emph{Gain} is the per-channel gain of the main paper. Synthetic has 32 scenes and Controlled 7, of which NU-NeRF covers 3. $^\dagger$The extracted object keeps the refraction. Red, orange, and yellow mark the best, second, and third of each column.}
\label{tab:supp-d2}
\setlength{\tabcolsep}{3pt}
\resizebox{\textwidth}{!}{%
\begin{tabular}{@{}l rrr rrr rrr rrr@{}}
\toprule
& \multicolumn{6}{c}{Synthetic} & \multicolumn{6}{c}{Controlled} \\
\cmidrule(lr){2-7} \cmidrule(l){8-13}
& \multicolumn{3}{c}{No correction} & \multicolumn{3}{c}{Gain} & \multicolumn{3}{c}{No correction} & \multicolumn{3}{c}{Gain} \\
\cmidrule(lr){2-4} \cmidrule(lr){5-7} \cmidrule(lr){8-10} \cmidrule(l){11-13}
Method & PSNR$_\text{obj}\uparrow$ & SSIM$_\text{obj}\uparrow$ & LPIPS$_\text{obj}\downarrow$ & PSNR$_\text{obj}\uparrow$ & SSIM$_\text{obj}\uparrow$ & LPIPS$_\text{obj}\downarrow$ & PSNR$_\text{obj}\uparrow$ & SSIM$_\text{obj}\uparrow$ & LPIPS$_\text{obj}\downarrow$ & PSNR$_\text{obj}\uparrow$ & SSIM$_\text{obj}\uparrow$ & LPIPS$_\text{obj}\downarrow$ \\
\midrule
3DGS~\cite{3DGS}$^\dagger$ & 7.52 & 0.7998 & 0.1727 & 8.37 & 0.8006 & 0.1683 & 10.10 & 0.586 & 0.351 & 10.76 & 0.585 & 0.347 \\
3DGRT~\cite{3DGRT}$^\dagger$ & 7.45 & 0.7957 & 0.1771 & 8.28 & 0.7964 & 0.1721 & 9.16 & 0.513 & 0.418 & 9.90 & 0.514 & 0.413 \\
GLINT~\cite{GLINT}$^\dagger$ & 7.59 & 0.8062 & 0.1716 & 10.14 & 0.8091 & 0.1633 & 10.85 & 0.640 & 0.270 & 11.96 & 0.643 & 0.274 \\
\midrule
ReNeuS~\cite{ReNeuS} & 10.83 & 0.8795 & 0.1266 & 11.54 & 0.8800 & 0.1248 & 10.35 & 0.642 & 0.381 & 10.82 & 0.642 & 0.380 \\
NU-NeRF~\cite{NUNeRF} & 15.54 & 0.9116 & 0.0884 & 15.58 & 0.9113 & 0.0881 & 5.40 & 0.696 & 0.320 & 9.50 & 0.696 & 0.317 \\
\midrule
Opus 5.5~\cite{ClaudeCode} & \thd{22.62} & \thd{0.9693} & \thd{0.0335} & \thd{23.31} & \thd{0.9698} & \thd{0.0332} & 10.28 & 0.573 & 0.383 & 11.50 & 0.576 & 0.373 \\
Sol 6.1~\cite{Codex} & \snd{23.91} & \snd{0.9744} & \snd{0.0250} & \snd{24.52} & \snd{0.9748} & \snd{0.0248} & \thd{11.86} & \snd{0.725} & \snd{0.242} & \thd{13.65} & \snd{0.732} & \snd{0.238} \\
\midrule
RVH + color & 18.57 & 0.9544 & 0.0469 & 19.71 & 0.9553 & 0.0453 & 10.63 & 0.649 & 0.370 & 11.37 & 0.651 & 0.356 \\
\midrule
VITRO (Ours) w/o priors & \best{27.76} & \best{0.9795} & \best{0.0228} & \best{28.98} & \best{0.9798} & \best{0.0235} & 10.63 & 0.543 & 0.393 & 11.23 & 0.544 & 0.387 \\
+RVH & -- & -- & -- & -- & -- & -- & \best{14.90} & \thd{0.721} & \thd{0.255} & \snd{15.10} & \thd{0.719} & \thd{0.252} \\
VITRO (Ours) & -- & -- & -- & -- & -- & -- & \snd{14.35} & \best{0.776} & \best{0.234} & \best{15.60} & \best{0.780} & \best{0.230} \\
\bottomrule
\end{tabular}}
\end{table*}

\subsection{Haze}
\label{sec:supp-d2}

The haze of the main tables is measured from 120 \emph{unseen} directions that lie halfway between the 150 \emph{candidate} directions Ref-IDU picks from, so Ref-IDU never repairs or chooses them. Measuring it from the candidate directions instead changes it by at most 0.016 and keeps every ranking (\cref{tab:supp-d3}), so Ref-IDU does not lower haze only where it repaired. Haze ignores shape, so an opaque block such as a kept container also scores low. ReNeuS, for example, fills the specimen jars with solid cylinders, whose haze is close to zero. The main paper therefore ranks haze only among versions of VITRO. \Cref{sec:supp-d3} ranks it across all methods on Controlled, next to opacity metrics that do penalize an opaque block. For 3DGS, and for GLINT and ReNeuS on Controlled, we measured haze only from the unseen directions.

\begin{table*}[t]
\centering
\small
\caption{\textbf{Haze from the candidate directions of Ref-IDU and from the unseen directions between them.} \emph{Unseen} is the haze of the main paper. Synthetic (4 scenes) is the ablation of the main paper, where VITRO w/o priors is the system alone. $^\ddagger$Solid cylinders. --: not measured or not run.}
\label{tab:supp-d3}
\setlength{\tabcolsep}{5pt}
\begin{tabular}{@{}l rr rr rr rr@{}}
\toprule
& \multicolumn{2}{c}{Controlled} & \multicolumn{2}{c}{ReNeuS-Real} & \multicolumn{2}{c}{Specimen jars} & \multicolumn{2}{c}{Synthetic (4 scenes)} \\
\cmidrule(lr){2-3} \cmidrule(lr){4-5} \cmidrule(lr){6-7} \cmidrule(l){8-9}
Method & Candidate & Unseen & Candidate & Unseen & Candidate & Unseen & Candidate & Unseen \\
\midrule
3DGRT~\cite{3DGRT} & 0.181 & 0.183 & 0.188 & 0.192 & 0.204 & 0.208 & 0.240 & 0.240 \\
ReNeuS~\cite{ReNeuS} & -- & 0.259 & 0.480 & 0.480 & 0.060$^\ddagger$ & 0.060$^\ddagger$ & -- & -- \\
GLINT~\cite{GLINT} & -- & 0.216 & 0.254 & 0.256 & 0.221 & 0.221 & -- & -- \\
\midrule
VITRO (Ours) w/o priors & 0.438 & 0.440 & 0.443 & 0.446 & 0.451 & 0.467 & 0.298 & 0.296 \\
+RVH & 0.407 & 0.409 & -- & -- & -- & -- & 0.194 & 0.193 \\
VITRO (Ours) & 0.144 & 0.144 & 0.154 & 0.155 & 0.155 & 0.156 & 0.105 & 0.106 \\
\bottomrule
\end{tabular}
\end{table*}

\subsection{Opacity against the pseudo GT}
\label{sec:supp-d3}

On Controlled, we render the opacity $a$ of each extracted object at the clean-capture cameras, moved by the alignment, and compare it with the opacity $g$ of the pseudo ground truth. Summing over the pixels of all test views of a scene,
\begin{equation}
\begin{gathered}
\text{IoU} = \frac{\sum ag}{\sum (a+g-ag)}, \\
\text{excess} = \frac{\sum a(1-g)}{\sum g}, \quad
\text{hollow} = \frac{\sum (1-a)g}{\sum g}.
\end{gathered}
\label{eq:supp-d-opacity}
\end{equation}
The soft IoU rewards a matching silhouette, excess counts opacity outside the object, such as haze or a kept container, and hollow counts missing or semi-transparent parts of the object. Unlike haze, these metrics apply to every method and penalize an opaque block. VITRO has the highest IoU, slightly above Sol, whose Blender meshes are opaque by construction, while the system alone and the Gaussian baselines spread several times the area of the object in opacity around it (\cref{tab:supp-d4}). The priors lower the excess of VITRO from 3.46 to 0.22, and its hollow share stays low. The excess of Opus comes almost entirely from Leaning-Tower-of-Pisa and Eiffel-Tower, 23.5 and 10.1, where it put a backdrop textured with the photographs and the tabletop into the object collection, while the other five scenes stay below 0.46. Hollow has to be read together with IoU, since an opaque block leaves no hole, which is why 3DGRT, 3DGS, and ReNeuS have the lowest hollow. 3DGRT and 3DGS have the next lowest haze only because the opacity they keep around the object, about 5 times its area, is mostly opaque. These metrics thus set VITRO apart from the reconstruction baselines but not from Sol, which VITRO beats in geometry with half its CD in Table~\mainref{tab:4} of the main paper.

\begin{table}[t]
\centering
\footnotesize
\caption{\textbf{Opacity of the extracted object against the pseudo ground truth on Controlled.} Haze is that of the main paper, here ranked across all methods. Hollow must be read with IoU, as an opaque block leaves no hole. NU-NeRF on 3 scenes. --: not measured. $^\dagger$The extracted object keeps the refraction. Red, orange, and yellow mark the best, second, and third of each column.}
\label{tab:supp-d4}
\setlength{\tabcolsep}{4pt}
\begin{tabular}{@{}l r r r r@{}}
\toprule
Method & Haze$\downarrow$ & IoU$\uparrow$ & Excess$\downarrow$ & Hollow$\downarrow$ \\
\midrule
3DGS~\cite{3DGS}$^\dagger$ & \thd{0.199} & 0.172 & 4.81 & \snd{0.009} \\
3DGRT~\cite{3DGRT}$^\dagger$ & \snd{0.183} & 0.166 & 5.04 & \best{0.005} \\
GLINT~\cite{GLINT}$^\dagger$ & 0.216 & 0.170 & 4.78 & 0.028 \\
\midrule
ReNeuS~\cite{ReNeuS} & 0.259 & 0.183 & 4.41 & \thd{0.024} \\
NU-NeRF~\cite{NUNeRF} & -- & 0.254 & \thd{0.91} & 0.512 \\
\midrule
Opus 5.5~\cite{ClaudeCode} & -- & 0.521 & 4.98 & 0.093 \\
Sol 6.1~\cite{Codex} & -- & \snd{0.789} & \best{0.21} & 0.050 \\
\midrule
VITRO (Ours) w/o priors & 0.440 & 0.222 & 3.46 & 0.048 \\
+RVH & 0.409 & \thd{0.560} & 1.04 & 0.027 \\
VITRO (Ours) & \best{0.144} & \best{0.798} & \snd{0.22} & 0.035 \\
\bottomrule
\end{tabular}
\end{table}

% Supp E (11/16, from docs/paper/Supp-EN.md E, user OK).
\section{Refraction System}
\label{sec:supp-e}

\subsection{Removing parts of the refraction model}
\label{sec:supp-e1}

On the 8 synthetic scenes of \cref{sec:supp-f1}, two per container shape, we remove one part of the refraction model at a time and train again with everything else unchanged. Without the medium, it is neither rendered nor trained. Without Fresnel reflection, the front of the container reflects no environment light. Without total internal reflection, a ray ends where it would be reflected. As on Synthetic in the main paper, VITRO runs without priors. Total internal reflection matters most (\cref{tab:supp-e1}). Without it the CD doubles from 0.0055 to 0.0111, on one box scene from 0.0078 to 0.0469, and the extracted object loses 6.1\,dB. Without Fresnel reflection, the Gaussians paint the reflections of the container, which costs 1.5\,dB in the refracted view and 4.4\,dB on the extracted object and raises the CD by a quarter. The medium leaves the geometry unchanged. Without it the tint stays in the Gaussians, where the per-channel gain of the main paper removes it, so the extracted object even scores 0.7\,dB higher with the gain. Without correction, the medium is 0.8\,dB better on the extracted object, and it is 0.4\,dB better in the refracted view.

\begin{table}[t]
\centering
\footnotesize
\caption{\textbf{Removing one part of the refraction model.} Means over the 8 synthetic scenes of \cref{sec:supp-f1}. PSNR$_\text{obj}$ is given with the per-channel gain of the main paper and without correction.}
\label{tab:supp-e1}
\setlength{\tabcolsep}{3pt}
\begin{tabular}{@{}l c c c c c@{}}
\toprule
 & & & & \multicolumn{2}{c}{PSNR$_\text{obj}\uparrow$} \\
\cmidrule(l){5-6}
Removed part & CD-L1$\downarrow$ & F1$\uparrow$ & PSNR$_\text{refr}\uparrow$ & Gain & None \\
\midrule
Nothing & \textbf{0.0055} & \textbf{0.972} & \textbf{23.68} & 29.14 & \textbf{27.55} \\
Medium & \textbf{0.0055} & \textbf{0.972} & 23.26 & \textbf{29.85} & 26.75 \\
Fresnel reflection & 0.0069 & 0.940 & 22.17 & 24.76 & 24.25 \\
Total int.\ reflection & 0.0111 & 0.892 & 21.82 & 22.99 & 22.71 \\
\bottomrule
\end{tabular}
\end{table}

\subsection{Wall thickness}
\label{sec:supp-e2}

The main paper takes the wall to have zero thickness. To test this, we place a plastic brick model in water and surround the water with a glass wall of index 1.5, whose thickness is 0 to 25\% of the outer diameter, for a box, a cylinder, and a sphere, keeping the water and the object fixed. VITRO runs without priors with $\eta$ fixed at 1.333 (\cref{tab:supp-e2}). The geometry of the box stays the same up to 8\%, that of the cylinder up to 4\%, and that of the sphere starts to degrade at 4\% (\cref{fig:supp-e2-plot}). The extracted object shows the same order. With the gain, its PSNR$_\text{obj}$ declines slowly for the box, from 32.0 to 26.1\,dB at 10\%, holds above 30\,dB for the cylinder up to 4\% and drops to 21.6\,dB at 6\%, and for the sphere loses 4.4\,dB at the first 1\%. A curved wall magnifies the shift of the second interface, while a flat wall only translates the ray. The 12\,mm glass of our synthetic containers is 1 to 7\% of the outer diameter, which this range covers for boxes but only partly for curved walls. The refracted view loses 2.6\,dB at the first 1\% and then declines slowly, since the model has a single interface and the Gaussians absorb the shift of the second one. At 25\%, each wall covers a quarter of the view and reconstruction fails, and the cylinder and the sphere use about twice as many Gaussians, 50k to 60k against 20k to 30k. Each cell is a single training run, and we attribute the sphere scoring worse at 0 than at 1\%, 0.0162 against 0.0109, to variation between runs, as the same scene with $\eta$ learned reaches 0.0111 at 0 (\cref{tab:supp-f5}).

A thick wall turns into a shell of Gaussians along it, which the DBSCAN of the object extraction removes (\cref{fig:supp-e2}). In the cylinder, DBSCAN keeps 26,805 of 27,149 Gaussians at 0\%. At 4\%, it keeps 26,216 of 41,287 and removes the whole shell. At 10\%, it keeps 27,415 of 43,387, and some haze along the wall remains. At 25\%, the shell touches the object, and 50,037 of 50,543 remain.

\begin{table}[t]
\centering
\footnotesize
\caption{\textbf{Wall thickness.} CD-L1 and F1 for each container, and the means over the three of PSNR$_\text{refr}$ and of PSNR$_\text{obj}$ with the per-channel gain of the main paper. The thickness is in percent of the outer diameter. One training run per cell.}
\label{tab:supp-e2}
\setlength{\tabcolsep}{2pt}
\begin{tabular}{@{}r c c c c c c r r@{}}
\toprule
 & \multicolumn{2}{c}{Box} & \multicolumn{2}{c}{Cylinder} & \multicolumn{2}{c}{Sphere} & \multicolumn{2}{c}{PSNR$\uparrow$} \\
\cmidrule(lr){2-3}\cmidrule(lr){4-5}\cmidrule(lr){6-7}\cmidrule(l){8-9}
Wall (\%) & CD-L1$\downarrow$ & F1$\uparrow$ & CD-L1$\downarrow$ & F1$\uparrow$ & CD-L1$\downarrow$ & F1$\uparrow$ & Refr. & Obj. \\
\midrule
0 & 0.0112 & 0.880 & 0.0107 & 0.882 & 0.0162 & 0.771 & 23.81 & 31.51 \\
1 & 0.0111 & 0.874 & 0.0107 & 0.880 & 0.0109 & 0.872 & 21.21 & 29.73 \\
2 & 0.0110 & 0.873 & 0.0108 & 0.876 & 0.0112 & 0.868 & 20.56 & 29.28 \\
3 & 0.0112 & 0.865 & 0.0106 & 0.880 & 0.0114 & 0.862 & 19.74 & 28.35 \\
4 & 0.0110 & 0.867 & 0.0104 & 0.878 & 0.0136 & 0.847 & 19.37 & 26.97 \\
6 & 0.0111 & 0.867 & 0.0116 & 0.846 & 0.0190 & 0.808 & 18.67 & 21.99 \\
8 & 0.0112 & 0.858 & 0.0148 & 0.779 & 0.0203 & 0.788 & 18.15 & 20.73 \\
10 & 0.0124 & 0.846 & 0.0184 & 0.725 & 0.0187 & 0.807 & 17.69 & 19.70 \\
25 & 0.0719 & 0.127 & 0.2537 & 0.041 & 0.3617 & 0.058 & 16.91 & 12.23 \\
\bottomrule
\end{tabular}
\end{table}

\begin{figure}[t]
\centering
\includegraphics[width=\linewidth]{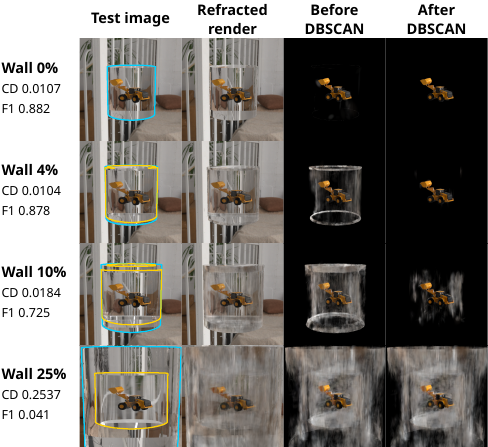}
\caption{\textbf{Wall thickness on the cylinder.} Rows show walls of 0, 4, 10, and 25\% of the outer diameter, with CD-L1 and F1 at the left. Columns show the test image, the refracted render, the extracted object before DBSCAN, and after it, which is the one we score. On the test image, the cyan line traces the outer surface of the wall and the yellow line its inner surface as seen through the glass, both computed from the known geometry and camera. At 0\% the two coincide. VITRO runs without priors with $\eta$ fixed at 1.333.}
\label{fig:supp-e2}
\end{figure}

\begin{figure}[t]
\centering
\includegraphics[width=\linewidth]{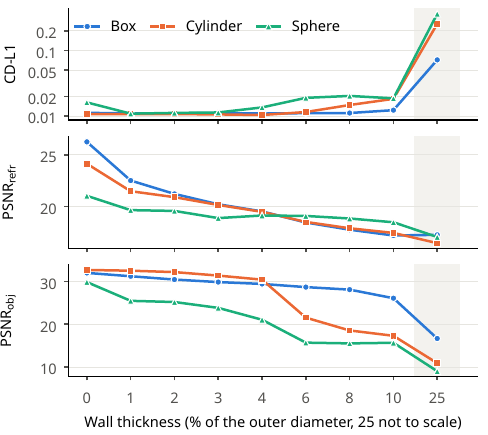}
\caption{\textbf{Wall thickness for each container.} The numbers of \cref{tab:supp-e2} per container, with PSNR$_\text{refr}$ and PSNR$_\text{obj}$ for each container instead of their mean. The shaded 25\% is not to scale. VITRO runs without priors with $\eta$ fixed at 1.333.}
\label{fig:supp-e2-plot}
\end{figure}

% Supp F (11/16, from docs/paper/Supp-EN.md F, user OK). The tinted-medium study (old F.5) was dropped 11/16.
\section{Relaxed Inputs and the Learned Index}
\label{sec:supp-f}

\subsection{Relaxed inputs}
\label{sec:supp-f1}

On 8 synthetic scenes, two per container shape, we replace one known input at a time by its estimate, and finally all three (\cref{tab:supp-f1}). VITRO runs without priors, as on Synthetic in the main paper. A background averaged from the photographs barely changes the CD, from 0.0055 to 0.0059. To recover it, we use the pixels that do not show the container, as each shows the far background along its ray wherever the camera is. We average them into an equirectangular map by direction and fill the directions that no image saw from the nearest seen ones. As the photographs clip at white, the averaged map is darker than the true background where it is bright, and so is the light seen through the container. Central differences learn $\eta$ within 0.014 in 7 of the 8 scenes. The mean CD of 0.0168 comes from the remaining scene, Blob-BlueHeadCentipede, where $\eta$ ends 0.22 off (\cref{sec:supp-h5}). Fitted containers are the main cost. Fitted boxes and spheres match the ground truth, but the convex hulls of blobs and cylinders have normals 4 to 5$^\circ$ off and raise the CD to 0.025 to 0.074.

\begin{table}[t]
\centering
\footnotesize
\caption{\textbf{Relaxing the inputs on 8 synthetic scenes.} Each row replaces one known input by its estimate, and the last replaces all three. PSNR$_\text{obj}$ uses the per-channel gain of the main paper.}
\label{tab:supp-f1}
\setlength{\tabcolsep}{2pt}
\begin{tabular}{@{}l c c c c c@{}}
\toprule
Input & CD-L1$\downarrow$ & F1$\uparrow$ & PSNR$_\text{refr}\uparrow$ & PSNR$_\text{obj}\uparrow$ & $\eta$ error$\downarrow$ \\
\midrule
All ground truth & \textbf{0.0055} & \textbf{0.972} & \textbf{23.68} & 29.14 & -- \\
Background estimated & 0.0059 & 0.960 & 22.65 & \textbf{29.29} & -- \\
Container fitted & 0.0286 & 0.622 & 19.86 & 18.29 & -- \\
$\eta$ learned & 0.0168 & 0.854 & 23.25 & 27.05 & 0.032 \\
All three & 0.0323 & 0.612 & 19.76 & 19.25 & 0.050 \\
\bottomrule
\end{tabular}
\end{table}

\subsection{Fitted containers and analytic cylinders}
\label{sec:supp-f2}

Convex-hull fits of cylinders cost the most on real data too. On Controlled without priors, the three cylinders reach a CD of 8.07\,mm against 2.63\,mm for the four tanks. We therefore also fitted an analytic cylinder to the silhouettes instead of the convex hull (\cref{tab:supp-f2}). It helps only on Elizabeth-Tower and raises the mean CD by 1.3\,mm with $\eta$ fixed and by 2.3\,mm with $\eta$ learned, so we keep the convex hull.

\begin{table}[t]
\centering
\footnotesize
\caption{\textbf{Convex hull and analytic cylinder on the three cylinders of Controlled.} CD in mm, VITRO w/o priors. Bold marks the lowest CD of each row.}
\label{tab:supp-f2}
\setlength{\tabcolsep}{4pt}
\begin{tabular}{@{}l c c c c@{}}
\toprule
 & \multicolumn{2}{c}{$\eta$ fixed} & \multicolumn{2}{c}{$\eta$ learned} \\
\cmidrule(lr){2-3}\cmidrule(l){4-5}
Scene & Hull & Cylinder & Hull & Cylinder \\
\midrule
Elizabeth-Tower & 8.94 & \textbf{7.93} & 9.72 & 8.63 \\
Leaning-Tower-of-Pisa & 5.91 & 9.92 & \textbf{4.79} & 8.68 \\
Statue-of-Liberty & 9.36 & 10.40 & \textbf{7.64} & 11.81 \\
\midrule
Mean & 8.07 & 9.42 & \textbf{7.38} & 9.71 \\
\bottomrule
\end{tabular}
\end{table}

\subsection{Estimating the index of refraction}
\label{sec:supp-f3}

$\eta$ acts mainly through the ray directions, but the backward pass of 3DGRT has no gradient with respect to them. Autograd therefore misses how a bent ray reaches other Gaussians and can point away from the minimum of the loss (\cref{fig:supp-f1}). We estimate $\partial\mathcal{L}/\partial\eta$ by central differences, rendering the same rays at $\eta\pm0.01$ in every step, and update $\eta$ with Adam at a learning rate of $10^{-3}$. On a box scene with true indices $\eta^*$ of 1.33, 1.55, 1.8, and 2.05, we start $\eta$ up to 0.45 off (\cref{tab:supp-f3,fig:supp-f2}, every run in \cref{tab:supp-f3-detail}). Central differences converge in all 15 runs with a worst error of 0.003 and stay within 1\,dB of training with the true $\eta$. Autograd fails in 5 and errs by up to 0.519. With $\eta^*=1.33$, it ends 0.01 to 0.11 below the truth even when it starts there, and loses 3.5 to 9.6\,dB.

On Controlled, starting from 1.5, central differences learn 1.330 on average against the true 1.333, from 1.293 to 1.344, with a mean CD of 4.74\,mm against 4.96\,mm with the true $\eta$ (\cref{tab:supp-f4}). On the specimen jars, whose ethanol has an index of 1.36, they learn 1.42 to 1.44 from 1.5, with the convex hull and the analytic cylinder alike, and the refracted view is 0.5 and 0.8\,dB better than with $\eta$ fixed at 1.36. The learned value is thus an effective index rather than that of the liquid, and \cref{sec:supp-f4} shows how a glass wall shifts it.

\begin{figure}[t]
\centering
\includegraphics[width=\linewidth]{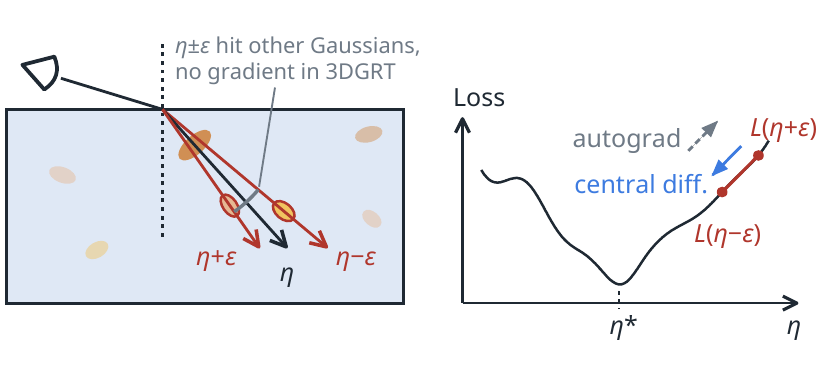}
\caption{\textbf{Autograd can step $\eta$ the wrong way, and central differences do not.} Left, a larger $\eta$ bends the refracted ray more toward the normal, so the rays at $\eta-\varepsilon$, $\eta$, and $\eta+\varepsilon$ pass through different Gaussians. The two ringed in red are hit only at $\eta+\varepsilon$ or only at $\eta-\varepsilon$. The backward pass of 3DGRT has no gradient with respect to the ray direction, so autograd does not see this effect of $\eta$. Right, a sketch of the loss over $\eta$ with its minimum at the true index $\eta^*$. Autograd sees only part of the slope and can point uphill, while central differences render at $\eta+\varepsilon$ and $\eta-\varepsilon$, take the slope between the two losses, and step toward $\eta^*$.}
\label{fig:supp-f1}
\end{figure}

\begin{table*}[t]
\centering
\small
\caption{\textbf{Learning $\eta$ on a box scene from 15 initial values up to 0.45 off.} Converged means an error of at most 0.01. $\Delta$PSNR is over the whole refracted image and $\Delta$PSNR$_\text{obj}$ uses the per-channel gain of the main paper, both against training with $\eta$ fixed at the truth.}
\label{tab:supp-f3}
\begin{tabular}{@{}l c c c c c c c@{}}
\toprule
 & \multicolumn{2}{c}{Error of $\eta\downarrow$} & & \multicolumn{2}{c}{$\Delta$PSNR$\uparrow$} & \multicolumn{2}{c}{$\Delta$PSNR$_\text{obj}\uparrow$} \\
\cmidrule(lr){2-3}\cmidrule(lr){5-6}\cmidrule(l){7-8}
Estimator & Mean & Worst & Converged$\uparrow$ & Mean & Worst & Mean & Worst \\
\midrule
Fixed $\eta$ & 0.290 & 0.450 & 0/15 & $-$6.55 & $-$11.33 & $-$10.06 & $-$22.24 \\
Autograd & 0.069 & 0.519 & 10/15 & $-$2.63 & $-$9.63 & $-$3.23 & $-$15.34 \\
Central differences & \textbf{0.002} & \textbf{0.003} & \textbf{15/15} & \textbf{$-$0.16} & \textbf{$-$0.94} & \textbf{$-$0.06} & \textbf{$-$0.23} \\
\bottomrule
\end{tabular}
\end{table*}

\begin{figure}[t]
\centering
\includegraphics[width=\linewidth]{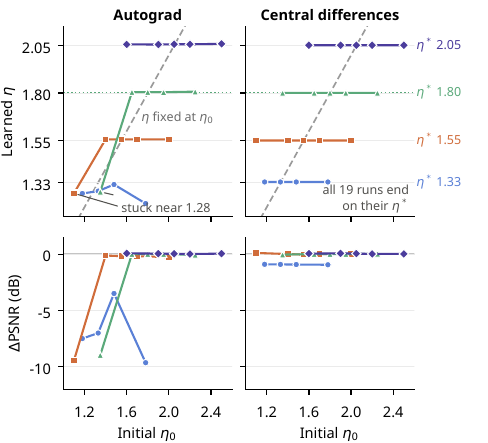}
\caption{\textbf{Learning $\eta$ on a box scene.} Each color is one true index $\eta^*$ and each marker one run, placed at its initial value $\eta_0$. Top, the learned $\eta$. A run that converges lies on the dotted line of its $\eta^*$, and the dashed diagonal is where $\eta$ stays when it is fixed at $\eta_0$. Bottom, the PSNR of the whole refracted image against training with $\eta$ fixed at $\eta^*$. Central differences end on $\eta^*$ from every start. Autograd falls to about 1.28 from the lowest starts for 1.55 and 1.8 and ends below 1.33 for $\eta^*=1.33$. For $\eta^*=1.33$, the start 0.45 below would be under 1 and is left out. \Cref{tab:supp-f3-detail} lists every run.}
\label{fig:supp-f2}
\end{figure}

\subsection{Wall thickness when learning the index}
\label{sec:supp-f4}

With a single interface, the learned $\eta$ must also absorb the glass wall and so departs from the index of the liquid. We learn $\eta$ on the scenes of \cref{sec:supp-e2}, with walls of glass at 1.5 around water at 1.333, starting once from 1.5 and once from 1.33 (\cref{tab:supp-f5,fig:supp-f3}). The two starts end within 0.005 of each other, so the result does not depend on the initial value. Flat walls pull $\eta$ up toward the glass, from 1.332 at 0 to 1.362 at 10\%, and curved walls pull it down, to 1.274 for the sphere at 10\%. Up to 6\%, the CD stays close to that with $\eta$ fixed in \cref{sec:supp-e2}, except for the sphere at 3 and 4\%. From 8\%, the cylinder jumps to 1.49 from both starts. The refraction from air into glass then dominates, the single interface takes the index of the glass, and the object in the water lands in the wrong place. At 25\%, all three stay at 1.5 and reconstruction already fails with $\eta$ fixed. The learned $\eta$ is therefore an effective index that absorbs the wall, and its direction depends on the shape of the container. The specimen jars are cylinders yet learn a value above the liquid, so the wall alone does not explain their 1.43.

\begin{table}[t]
\centering
\footnotesize
\caption{\textbf{$\eta$ learned from 1.5 and CD-L1 for each wall thickness.} The thickness is in percent of the outer diameter. Water 1.333, glass 1.5. Bold marks the cylinders that took the index of the glass below 25\%.}
\label{tab:supp-f5}
\setlength{\tabcolsep}{3.5pt}
\begin{tabular}{@{}r cc cc cc@{}}
\toprule
& \multicolumn{2}{c}{Box} & \multicolumn{2}{c}{Cylinder} & \multicolumn{2}{c}{Sphere} \\
\cmidrule(lr){2-3}\cmidrule(lr){4-5}\cmidrule(lr){6-7}
Wall (\%) & $\eta$ & CD$\downarrow$ & $\eta$ & CD$\downarrow$ & $\eta$ & CD$\downarrow$ \\
\midrule
0 & 1.332 & 0.0112 & 1.331 & 0.0107 & 1.330 & 0.0111 \\
1 & 1.331 & 0.0111 & 1.328 & 0.0106 & 1.326 & 0.0112 \\
2 & 1.334 & 0.0111 & 1.324 & 0.0105 & 1.322 & 0.0124 \\
3 & 1.336 & 0.0112 & 1.320 & 0.0105 & 1.316 & 0.0161 \\
4 & 1.339 & 0.0113 & 1.317 & 0.0100 & 1.312 & 0.0154 \\
6 & 1.341 & 0.0110 & 1.310 & 0.0105 & 1.300 & 0.0104 \\
8 & 1.352 & 0.0111 & \textbf{1.491} & \textbf{0.0682} & 1.286 & 0.0135 \\
10 & 1.362 & 0.0125 & \textbf{1.496} & \textbf{0.0745} & 1.274 & 0.0146 \\
25 & 1.500 & 0.0732 & 1.500 & 0.0932 & 1.500 & 0.0904 \\
\bottomrule
\end{tabular}
\end{table}

\begin{figure}[t]
\centering
\includegraphics[width=0.95\linewidth]{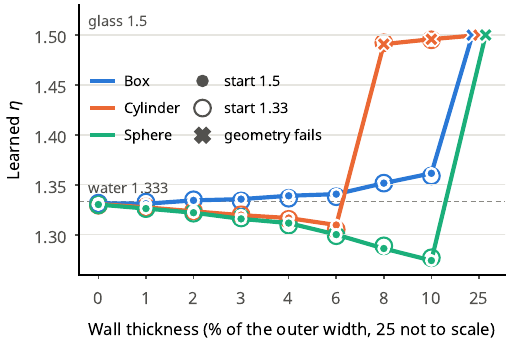}
\caption{\textbf{$\eta$ learned for each wall thickness.} Filled dots start from 1.5 and open circles from 1.33, and a cross marks a failed geometry with a CD above 0.05. The dashed line marks water at 1.333 and the top gridline glass at 1.5. The axis is not to scale at 25\%.}
\label{fig:supp-f3}
\end{figure}

% Supp G (11/16, from docs/paper/Supp-EN.md G, user OK). Rejection counts recomputed 11/16 (3dgrut-R2-runs/tmp/idu_reject_1116.py).
\section{Prior Ablations}
\label{sec:supp-g}
\setcounter{subsection}{-1}  % starts at G.0, as the plan

\subsection{Summary}
\label{sec:supp-g0}

The main paper ablates the priors on 4 synthetic scenes seen from 60 views of the upper hemisphere. \cref{tab:supp-g1} repeats these ablations on the 7 scenes of Controlled, where real captures cover the object less well, and adds the variants of this section. As the scenes differ more from each other than the variants do, the table gives each variant as a change against the row it modifies, with the number of scenes in which it is worse. Taking the RVH as the output and dropping the refinement or the refraction of the RVH make most metrics worse in most scenes. The variants of Ref-IDU differ little on Synthetic, where 60 views leave little to repair, and on Controlled each shows in the metric its part targets. The haze rises in all 7 scenes without rejection and in 6 with the entropy prior. Without references, the metrics barely change, and the references show in the appearance of the repairs instead (\cref{fig:supp-g4}).

\begin{table*}[t]
\centering
\footnotesize
\newcommand{\dl}[3]{\begin{tabular}[c]{@{}c@{}}#1\\[-1pt]{\scriptsize #2\,\textcolor{gray}{#3}}\end{tabular}}
\newcommand{\worse}{\cellcolor{red!13}}
\caption{\textbf{Prior ablations.} Synthetic uses the 4 scenes of the ablation in the main paper, seen from 60 views of the upper hemisphere, and Controlled its 7 scenes, with CD in mm and F1 at 5\,mm. Each variant changes one part of the reference row above it, +RVH or VITRO. Under each mean, the change against that row and, in gray, the number of scenes in which the variant is worse. Light red marks a variant that is worse on average and in more than half of the scenes. We do not use the red, orange, and yellow of the main paper, as these cells mark a loss rather than a rank. PSNR$_\text{obj}$ uses the per-channel gain of the main paper. $^\ddagger$The hull is solid, so its haze is not compared (\cref{sec:supp-g3}). --: not run or not measured.}
\label{tab:supp-g1}
\setlength{\tabcolsep}{3.5pt}
\renewcommand{\arraystretch}{1.15}
\begin{tabular}{@{}l c c c c c c c c@{}}
\toprule
 & \multicolumn{4}{c}{Synthetic} & \multicolumn{4}{c}{Controlled} \\
\cmidrule(lr){2-5}\cmidrule(l){6-9}
Variant & CD-L1$\downarrow$ & F1$\uparrow$ & PSNR$_\text{obj}\uparrow$ & Haze$\downarrow$ & CD$\downarrow$ & F1$\uparrow$ & PSNR$_\text{obj}\uparrow$ & Haze$\downarrow$ \\
\midrule
+RVH & 0.0063 & 0.958 & 27.55 & 0.193 & 2.24 & 0.899 & 15.10 & 0.409 \\
RVH without refinement (\ref{sec:supp-g2}) & -- & -- & -- & -- & \worse\dl{3.29}{+1.05}{5/7} & \worse\dl{0.778}{$-$0.121}{5/7} & \worse\dl{13.81}{$-$1.29}{5/7} & \worse\dl{0.426}{+0.017}{5/7} \\
RVH along straight rays (\ref{sec:supp-g1}) & \dl{0.0061}{$-$0.0002}{2/4} & \dl{0.957}{$-$0.001}{2/4} & \dl{24.62}{$-$2.93}{2/4} & \worse\dl{0.223}{+0.030}{3/4} & \worse\dl{2.56}{+0.32}{5/7} & \worse\dl{0.857}{$-$0.042}{4/7} & \worse\dl{13.96}{$-$1.14}{6/7} & \worse\dl{0.447}{+0.038}{4/7} \\
\midrule
VITRO (Ours) & 0.0056 & 0.964 & 27.18 & 0.106 & 1.96 & 0.915 & 15.60 & 0.144 \\
RVH + color as the output (\ref{sec:supp-g3}) & \worse\dl{0.0144}{+0.0088}{4/4} & \worse\dl{0.776}{$-$0.188}{4/4} & \worse\dl{25.29}{$-$1.89}{4/4} & 0.018$^\ddagger$ & \worse\dl{11.15}{+9.19}{7/7} & \worse\dl{0.281}{$-$0.634}{7/7} & \worse\dl{11.37}{$-$4.23}{7/7} & -- \\
Entropy prior instead of Ref-IDU (\ref{sec:supp-g6}) & \dl{0.0056}{0.0000}{2/4} & \dl{0.966}{+0.002}{2/4} & \dl{27.32}{+0.14}{1/4} & \worse\dl{0.129}{+0.023}{4/4} & \worse\dl{2.10}{+0.14}{5/7} & \worse\dl{0.898}{$-$0.017}{4/7} & \worse\dl{15.35}{$-$0.25}{4/7} & \worse\dl{0.314}{+0.170}{6/7} \\
Ref-IDU without rejection (\ref{sec:supp-g5}) & \dl{0.0056}{0.0000}{2/4} & \dl{0.965}{+0.001}{3/4} & \dl{27.28}{+0.10}{0/4} & \worse\dl{0.108}{+0.002}{3/4} & \dl{2.09}{+0.13}{3/7} & \dl{0.897}{$-$0.018}{3/7} & \worse\dl{15.56}{$-$0.04}{4/7} & \worse\dl{0.251}{+0.107}{7/7} \\
Ref-IDU without references (\ref{sec:supp-g4}) & \dl{0.0056}{0.0000}{2/4} & \dl{0.964}{0.000}{1/4} & \worse\dl{27.08}{$-$0.10}{3/4} & \dl{0.099}{$-$0.007}{0/4} & \dl{1.91}{$-$0.05}{3/7} & \dl{0.919}{+0.004}{4/7} & \worse\dl{15.26}{$-$0.34}{6/7} & \dl{0.112}{$-$0.032}{1/7} \\
\bottomrule
\end{tabular}
\end{table*}

\subsection{Carving along straight rays}
\label{sec:supp-g1}

A hull carved along straight rays ignores refraction, so it must grow to hold the object. To hold 95\% of the object surface, it has 2.3 and 2.6 times the volume of the RVH in the synthetic cylinder and sphere, and 1.1 to 1.6 times in the synthetic box and on Controlled (\cref{fig:supp-g1,fig:supp-g2}). We leave out Eiffel-Tower, where the RVH itself is poor with a mask IoU of 0.59. Trained with the straight hull as the prior, VITRO keeps its geometry on Synthetic, but PSNR$_\text{obj}$ drops by 2.9\,dB, almost all of it in the blob scene from 27.97 to 17.67\,dB, while the box and the cylinder gain 0.5 to 0.7\,dB. The haze rises from 0.193 to 0.223, in 3 of the 4 scenes (\cref{tab:supp-g1}). On Controlled, the CD rises from 2.24 to 2.56\,mm, in 5 of the 7 scenes, PSNR$_\text{obj}$ drops by 1.1\,dB, in 6 of them, and the haze rises from 0.409 to 0.447.

\begin{figure}[t]
\centering
\includegraphics[width=\linewidth]{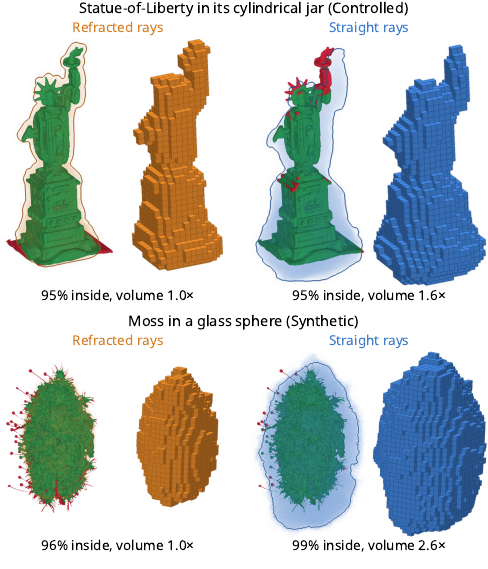}
\caption{\textbf{Hulls carved along refracted and straight rays, holding the same share of the object surface.} In each pair, left, the object surface in green, its parts outside the hull in red, and the outline of the hull grown by its margin, and right, the voxels of the hull. Top, Statue-of-Liberty of Controlled in its cylindrical jar. Bottom, moss in a synthetic glass sphere, where the straight hull holds 99\% even at its smallest margin. Volumes are relative to the refracted hull.}
\label{fig:supp-g1}
\end{figure}

\begin{figure}[t]
\centering
\includegraphics[width=\linewidth]{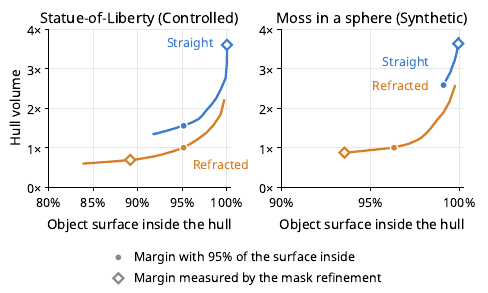}
\caption{\textbf{Hull volume against the share of the object surface inside, as the margin grows.} Dots mark the hulls of \cref{fig:supp-g1}, at the smallest margin with 95\% of the surface inside, and diamonds the margin that the mask refinement measures for each hull (\cref{sec:supp-a2}). These hulls are carved from full-resolution masks, so their shares differ slightly from \cref{tab:supp-g2}.}
\label{fig:supp-g2}
\end{figure}

\subsection{Parameters of the RVH}
\label{sec:supp-g2}

Without refinement, how much of the object the hull holds depends strongly on $\tau$ (\cref{tab:supp-g2}). In House, it drops to 17\% at $\tau=0.95$, as reflections in the walls and small pose errors carve the object away. After refinement, every hull holds at least 94\% of the object. Training with hulls carved at $\tau=0.95$ with a margin of 0.02 and no refinement raises the CD from 2.24 to 3.29\,mm, lowers PSNR$_\text{obj}$ from 15.10 to 13.81\,dB, and raises the haze from 0.409 to 0.426, and refinement helps in 5 of the 7 scenes. These hulls, like those behind the Controlled results of the main paper, were carved from masks at a quarter of their resolution, where $\tau=0.95$ and 1.0 give the same hulls, so the table leaves out 1.0.

\subsection{RVH colors as the output}
\label{sec:supp-g3}

Coloring the RVH with the photographs and taking it as the output, which is RVH + color of the main paper and what most agent programs do with their own hulls, more than doubles the CD in the 4 scenes of the ablation, from 0.0056 to 0.0144, lowers F1 from 0.964 to 0.776, and costs 1.9\,dB of PSNR$_\text{obj}$, in every scene of both datasets (\cref{tab:supp-g1}). The moss suffers most, with a CD of 0.029 and an F1 of 0.41, and on Controlled the CD reaches 11.15\,mm. A carved hull cannot recover concavities, so legs merge and the gaps between leaves fill up (\cref{fig:supp-g3}), while as a constraint it lets the Gaussians recover them. Its haze is the lowest, 0.018, only because the hull is solid, which is why haze serves only to compare versions of VITRO (\cref{sec:supp-d2}).

\begin{figure}[t]
\centering
\includegraphics[width=\linewidth]{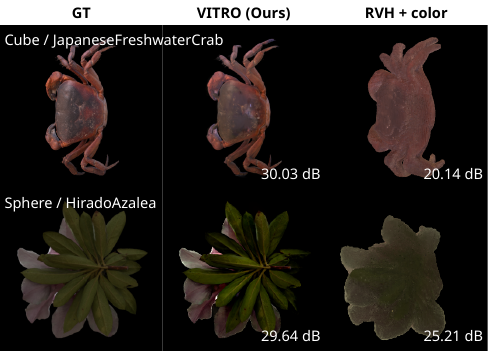}
\caption{\textbf{The RVH colored with the photographs as the output.} Full-sphere Synthetic as in the main paper, with PSNR$_\text{obj}$ per image. The hull merges the legs of the crab and fills the gaps between the leaves of the azalea.}
\label{fig:supp-g3}
\end{figure}

\begin{figure*}[t]
\centering
\begin{minipage}[t]{0.485\textwidth}
\centering
\includegraphics[width=\linewidth]{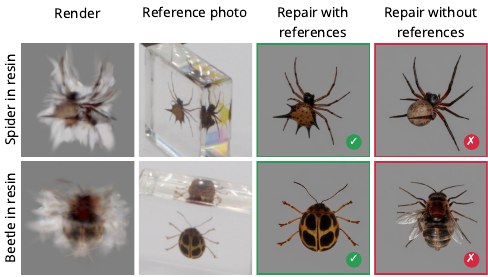}
\caption{\textbf{Ref-IDU with and without reference photographs on two specimens in resin from ReNeuS-Real.} Both repairs of each view pass the rejection, but only those with references keep the specimen, marked by a green check. Without references, marked by a red cross, the spider loses its spines and the beetle becomes a bee.}
\label{fig:supp-g4}
\end{minipage}\hfill
\begin{minipage}[t]{0.485\textwidth}
\centering
\includegraphics[width=\linewidth]{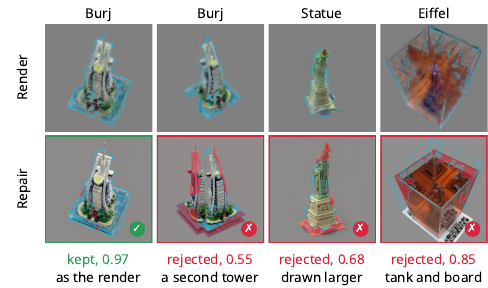}
\caption{\textbf{Repairs that the rejection keeps and drops on Controlled,} in one Ref-IDU round of VITRO on Burj-Al-Arab, Statue-of-Liberty, and Eiffel-Tower. Blue outlines the silhouette of the render grown by 8 pixels, and red tints the parts of the repair outside it. The number gives the share of the repair silhouette inside, and repairs below 0.95 are rejected. FLUX.2 adds a second tower, draws the statue larger, or draws the tank and the calibration board.}
\label{fig:supp-g5}
\end{minipage}
\end{figure*}

\subsection{Ref-IDU without references}
\label{sec:supp-g4}

The references and the rejection guard against different errors of FLUX.2. Rejection removes repairs whose silhouette leaves that of the render (\cref{sec:supp-g5}), and the references keep a repair that stays inside it close to this specimen. Without references, FLUX.2 repairs a render from the prompt alone. On Synthetic, geometry and haze stay the same and PSNR$_\text{obj}$ drops by 0.1\,dB (\cref{tab:supp-g1}). On Controlled, the metrics do not favor the references. The CD is 1.91 against 1.96\,mm and the haze 0.112 against 0.144, lower without them in 6 of the 7 scenes. PSNR$_\text{obj}$ drops by 0.3\,dB, in 6 of the 7 scenes, but by at most 0.5\,dB except 1.8\,dB in Pirate-Ship. The plastic brick models of Controlled are common enough for FLUX.2 to draw from the prompt alone, and without references more repairs pass the rejection, 617 of 672 against 350 (\cref{tab:supp-g3}). The references matter for specimens. For all 11 scenes in the wild, we repaired the same 24 renders with and without references. Without them, a spiny spider loses its spines and a spotted beetle becomes a bee (\cref{fig:supp-g4}). These repairs stay inside the silhouette of the render, so rejection does not catch them, and as these scenes have no ground truth, the metrics do not measure them either. The references thus keep a repair close to this specimen rather than to a generic one of its kind.

\subsection{Ref-IDU without rejection}
\label{sec:supp-g5}

Rejection rarely triggers on Synthetic, where it discards 40 of 384 repairs, so removing it changes PSNR$_\text{obj}$ by 0.1\,dB. On Controlled, it discards 322 of 672, up to 92 of 96 in Statue-of-Liberty (\cref{tab:supp-g3}), and removing it raises the haze from 0.144 to 0.251, in all 7 scenes, and the CD from 1.96 to 2.09\,mm, in 3 of them. We inspected 30 rejected repairs drawn at random (\cref{fig:supp-g5}). In 21, FLUX.2 draws the object larger, as if zoomed in, so its silhouette leaves the render. In 5, it also draws the container or the calibration board. In 2, it adds or changes structure, such as two towers for Burj-Al-Arab. In 1, it completes an object of which the render shows only the upper part, and 1 is only slightly shifted. These errors are more frequent with references, 322 rejected against 55 without them (\cref{tab:supp-g3}). The two parts therefore work together. The references supply the appearance of this specimen, and rejection removes the repairs in which FLUX.2 also moves the silhouette away from the render.

\subsection{An entropy prior instead of Ref-IDU}
\label{sec:supp-g6}

A simpler alternative to Ref-IDU pushes every opacity in the container toward 0 or 1 with a binary entropy loss on top of the RVH, without a generative model. On Synthetic it comes close to Ref-IDU, with a haze of 0.129 against 0.106, although higher in all 4 scenes (\cref{tab:supp-g1}). On Controlled, Ref-IDU halves the haze, 0.144 against 0.314, lower in 6 of the 7 scenes, and lowers the CD from 2.10 to 1.96\,mm, in 5 of them, as real captures leave larger regions where only a repair can supply the missing appearance.

% Supp H (11/16, from docs/paper/Supp-EN.md H, user OK). GENERATED by docs/paper/figures/scripts/supp_h_tex_1116.py
% from docs/paper/Supp-H-PerScene.md, hand-edited 11/23 (refine pass), so regenerating would undo those edits. ReNeuS-Real uses eta 1.45 until the IOR-1.5 reruns decide.
\section{Per-Scene Quantitative Results}
\label{sec:supp-h}
\setcounter{subsection}{-1}  % starts at H.0, as the plan

This section lists every scene behind the means of the main tables. Synthetic scene names start with their container, where Cube is the box. In the per-scene tables, bold marks the best value in each row, decided on unrounded values, and the last row of each table counts the scenes each method wins. As in the main paper, VITRO runs without priors on Synthetic, and the extracted objects of 3DGS, 3DGRT, and GLINT keep the refraction. Haze is ranked only among versions of VITRO in the per-scene tables and across all methods in the summary of \cref{tab:supp-h1}, as in \cref{sec:supp-d2,sec:supp-d3}.

\subsection{Summary in the wild}
\label{sec:supp-h0}

\Cref{tab:supp-h1} summarizes ReNeuS-Real and the specimen jars, which have no object ground truth. PSNR$_\text{refr}$ then only measures how well the photographs are reproduced, which baking the distortion in also achieves. 3DGS and 3DGRT lead on ReNeuS-Real, all methods score 18.0 to 21.8\,dB on the jars, and VITRO scores lower with its priors than without, as the priors constrain the fit to the training photographs. The priors instead lower the haze of VITRO from 0.446 to 0.155 on ReNeuS-Real and from 0.467 to 0.156 on the jars. ReNeuS reaches a haze of 0.060 on the jars only because it fills each jar with a solid cylinder (\cref{sec:supp-d2}).

\begin{table}[t]
\centering
\footnotesize
\caption{\textbf{In the wild,} on 8 ReNeuS-Real scenes and 3 specimen jars. Without object ground truth, PSNR$_\text{refr}$ serves only as a reference. Haze is ranked across all methods as in \cref{tab:supp-d4}. $^\dagger$The extracted object keeps the refraction. $^\ddagger$Solid cylinders (\cref{sec:supp-d2}), not ranked. --: not evaluated. Red, orange, and yellow mark the best, second, and third of each column.}
\label{tab:supp-h1}
\setlength{\tabcolsep}{4pt}
\begin{tabular}{@{}l rr rr@{}}
\toprule
& \multicolumn{2}{c}{ReNeuS-Real} & \multicolumn{2}{c}{Specimen jars} \\
\cmidrule(lr){2-3}\cmidrule(l){4-5}
Method & PSNR$_\text{refr}\uparrow$ & Haze$\downarrow$ & PSNR$_\text{refr}\uparrow$ & Haze$\downarrow$ \\
\midrule
3DGS~\cite{3DGS} & \best{26.42} & \thd{0.213}$^\dagger$ & 20.60 & 0.278$^\dagger$ \\
3DGRT~\cite{3DGRT} & \snd{26.08} & \snd{0.192}$^\dagger$ & 20.28 & \snd{0.208}$^\dagger$ \\
GLINT~\cite{GLINT} & 24.37 & 0.256$^\dagger$ & \snd{20.89} & \thd{0.221}$^\dagger$ \\
ReNeuS~\cite{ReNeuS} & 19.36 & 0.480 & 19.18 & 0.060$^\ddagger$ \\
NU-NeRF~\cite{NUNeRF} & 16.46 & -- & 20.72 & -- \\
Opus 5.5~\cite{ClaudeCode} & 18.87 & -- & 18.14 & -- \\
Sol 6.1~\cite{Codex} & 19.19 & -- & 18.00 & -- \\
VITRO (Ours) w/o priors & \thd{24.96} & 0.446 & \best{21.75} & 0.467 \\
VITRO (Ours) & 22.96 & \best{0.155} & \thd{20.85} & \best{0.156} \\
\bottomrule
\end{tabular}
\end{table}

\subsection{Synthetic}
\label{sec:supp-h1}

\Cref{tab:supp-h2,tab:supp-h4} give the 32 synthetic scenes of Table~\mainref{tab:3} of the main paper. VITRO has the lowest CD and the highest F1 in 30 of them, and the highest PSNR$_\text{obj}$ in 28. ReNeuS wins both geometry metrics on JapaneseFreshwaterCrab and NU-NeRF on JapaneseCrayfish. In PSNR$_\text{refr}$, which also rewards baking the distortion in, Sol wins 18 scenes and VITRO 11, in line with the slightly higher mean of Sol in the main paper.

\subsection{Controlled}
\label{sec:supp-h2}

On Controlled (\cref{tab:supp-h6,tab:supp-h7}), VITRO or +RVH has the lowest CD, the highest F1, and the highest PSNR$_\text{obj}$ in all 7 scenes, and VITRO alone the lowest CD in 6. VITRO also has the best SSIM in 6 scenes, and the lowest haze among its versions in all 7. LPIPS is the exception. VITRO is never best in a single scene but stays within 0.04 of the best in all of them, 0.02 on average, so it has the lowest mean, while Sol and +RVH win three scenes each and GLINT one.

\subsection{In the wild}
\label{sec:supp-h3}

In the wild (\cref{tab:supp-h8}), 3DGS has the highest PSNR$_\text{refr}$ in 7 of the 8 ReNeuS-Real scenes and 3DGRT in the last, while VITRO without priors leads on all three jars. The priors cost VITRO 0.8 to 3.1\,dB of PSNR$_\text{refr}$ per scene and lower its haze in every scene.

\subsection{Components and prior ablations}
\label{sec:supp-h4}

\Cref{tab:supp-h9} gives PSNR$_\text{obj}$ of the components and of the prior ablations in the 4 scenes of the ablation in the main paper, and \cref{tab:supp-h10} the geometry and haze of the components. The system raises PSNR$_\text{obj}$ by 14 to 17\,dB in the box, cylinder, and sphere, and the RVH by 16\,dB in the blob, where the system alone stays at 12\,dB. +RVH has the highest PSNR$_\text{obj}$ in two scenes, consistent with its highest mean in the main paper, and the variants of Ref-IDU (Secs.~\ref{sec:supp-g4} to~\ref{sec:supp-g6}) stay within 1.2\,dB of VITRO in every scene. RVH along straight rays costs 10.3\,dB in the blob (\cref{sec:supp-g1}). VITRO and the system alone each win two scenes in CD and F1, and Ref-IDU lowers the haze in every scene.

\subsection{Relaxed inputs}
\label{sec:supp-h5}

\Cref{tab:supp-h11} gives the 8 scenes of \cref{sec:supp-f1}. Learning $\eta$ by central differences keeps the CD of the given index in every scene but BlueHeadCentipede, where $\eta$ ends 0.22 off and the CD rises from 0.0035 to 0.0959. A fitted container raises the CD in the blobs and cylinders and leaves it unchanged in the boxes and spheres.

\subsection{Number of Gaussians}
\label{sec:supp-h6}

\Cref{tab:supp-h12} counts the Gaussians of the reconstructions behind Table~\mainref{tab:3} of the main paper. 3DGRT shares the renderer of VITRO with refraction turned off and needs more Gaussians than VITRO in 26 of the 32 scenes, 67.4k against 54.5k on average, to imitate the refracted appearance. 3DGS, with its own densification, uses 41.7k, and GLINT 481k, summed over its glass surface, environment, and transmitted content. Fewer Gaussians are not better in themselves, so the table marks no best value.

% Supp I (11/16, from docs/paper/Supp-EN.md I, user OK). Pages from docs/paper/figures/scripts/supp_i_grid_1116.py
% (results/figS_i_p1-p7.png). ReNeuS-Real VITRO uses eta 1.45, like the tables, until the IOR-1.5 reruns decide.
\section{Per-Scene Qualitative Results}
\label{sec:supp-i}

\Cref{fig:supp-i1,fig:supp-i2,fig:supp-i3,fig:supp-i4,fig:supp-i5,fig:supp-i6,fig:supp-i7} show all 50 scenes, one test view each, in the layout of Fig.~\mainref{fig:9} of the main paper, which shows 5 of them. Synthetic fills four pages, and Controlled, ReNeuS-Real, and the specimen jars one page each. As in the main paper, VITRO runs without priors on Synthetic and with them on real data. 3DGRT and GLINT keep the container or a shell of it in the extracted object, as they model no closed refractive container (\cref{sec:supp-c2}). ReNeuS and NU-NeRF often fill the container with a solid or cloudy block, and NU-NeRF fails outright on several real scenes, marked in its column with the reason (\cref{sec:supp-c3}). The agents build opaque meshes. Opus simplifies shape and color in some scenes, such as Burj-Al-Arab and SatsukiAzalea, and sometimes keeps a backdrop or the tabletop, as in Leaning-Tower-of-Pisa and sample04 (\cref{sec:supp-d3}). VITRO separates the object in every scene. Its remaining errors, a tint from dyed water and occasional floaters, are shown in \cref{sec:supp-j}.

% Supp J (11/16, from docs/paper/Supp-EN.md J, user OK). Fig. from docs/paper/figures/scripts/make_figS_j1_1116.py.
\section{Failure Cases and Limitations}
\label{sec:supp-j}

The farthest directions, such as views from straight above, are far from every photograph and from every direction Ref-IDU repairs, so the object stays blurry there and its details are generated rather than measured (\cref{fig:supp-j1}a). Morphometrics or identification should therefore use the version with RVH only. Floaters occasionally remain away from the object (\cref{fig:supp-j1}b). A heavily dyed medium leaves its color on the extracted object (\cref{fig:supp-j1}c). Containers must be convex, and convex-hull fits of cylinders raise the error, to a CD of 8.07\,mm on the three Controlled cylinders against 2.63\,mm on the four tanks without priors (\cref{sec:supp-f2}). A zero-thickness wall adds error on thick glass, from about 4\% of the outer diameter for curved walls (\cref{sec:supp-e2,sec:supp-f4}). Labels, shadows, and objects touching the wall are not modeled.

\begin{figure}[t]
\centering
\includegraphics[width=\linewidth]{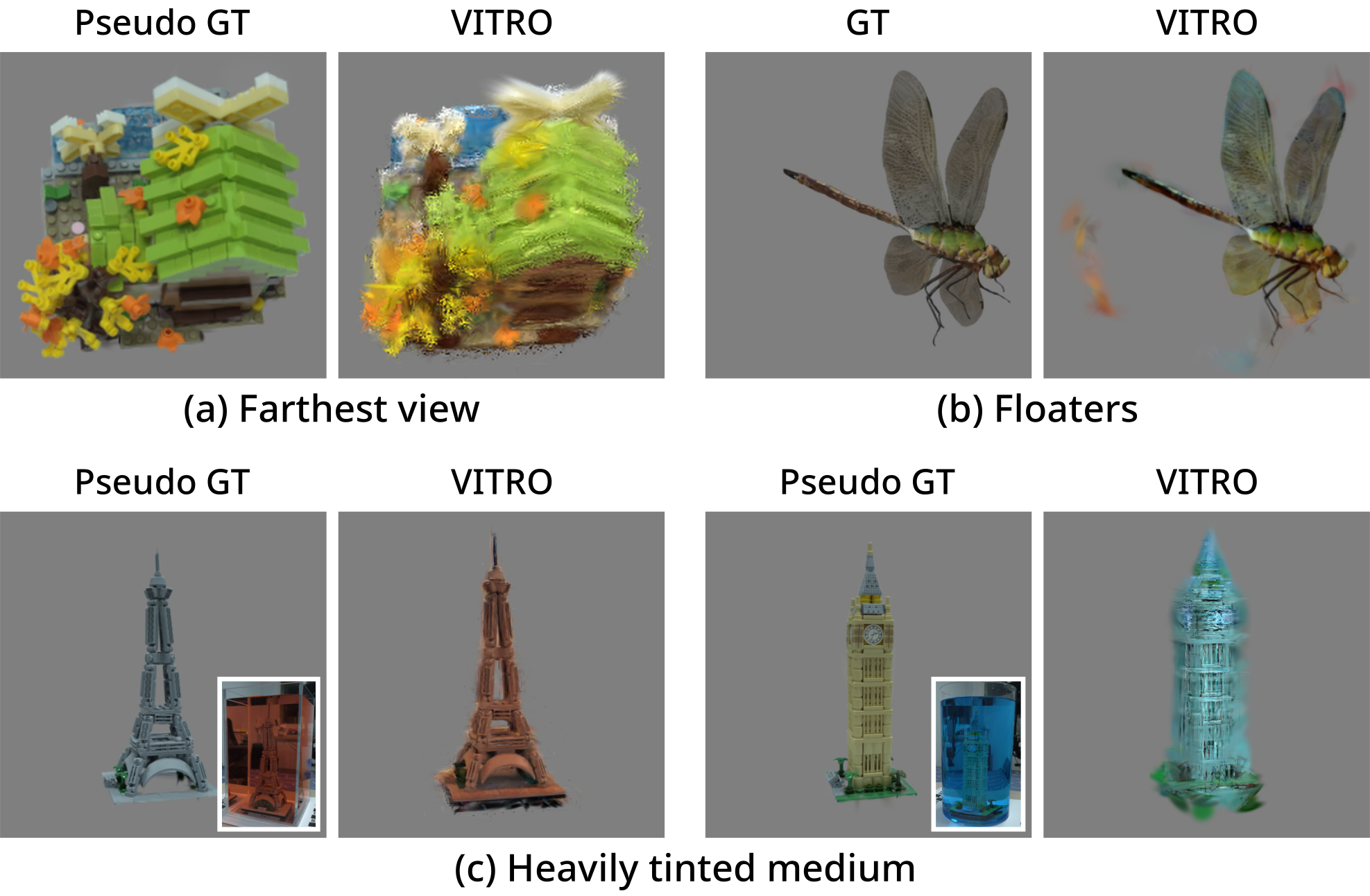}
\caption{\textbf{Failure cases.} (a) Seen from above, far from every photograph, the object is blurry and its details are generated by Ref-IDU. (b) Floaters occasionally remain away from the object. (c) Heavily dyed water, shown in the insets, leaves its color on the extracted object.}
\label{fig:supp-j1}
\end{figure}

% Detail tables of Secs. A-G, then the per-scene tables of Sec. H and figure pages of Sec. I, gathered after the text (11/23 user) so the sections read without them.

\section{Detailed Tables and Per-Scene Results}
\label{sec:supp-l}

This section collects the detailed tables that \cref{sec:supp-a,sec:supp-b,sec:supp-c,sec:supp-f,sec:supp-g} cite, followed by the per-scene tables of \cref{sec:supp-h} and the per-scene figures of \cref{sec:supp-i}.
\suppressfloats[t]

\begin{table}[tb]
\centering
\small
\caption{\textbf{SAM3 text prompts.} The ReNeuS-Real dataset provides its container mesh.}
\label{tab:supp-a2}
\setlength{\tabcolsep}{4.5pt}
\begin{tabular}{@{}l l l l@{}}
\toprule
Data & Scenes & Object & Container \\
\midrule
Controlled & boxes & ``lego model'' & ``glass tank'' \\
 & cylinders & ``lego model'' & ``glass jar'' \\
\midrule
Specimen jars & seahorse & ``seahorse'' & ``clear glass jar'' \\
 & lobster & ``purple shrimp'' & ``clear glass jar'' \\
 & sturgeon & ``fish'' & ``clear glass jar'' \\
\midrule
ReNeuS-Real & sample04 & ``spider'' & mesh given \\
 & the other 7 & ``insect'' & mesh given \\
\bottomrule
\end{tabular}
\end{table}

\begin{table}[tb]
\centering
\footnotesize
\caption{\textbf{The 7 Controlled scenes.} Container sizes as built, in cm, $\varnothing$ for the cylindrical jar and width, depth, and height for the box-shaped tanks. \emph{Through container} counts the photographs taken of the object inside the container, then the training and test views chosen from them. \emph{Clean} counts the training and test views of the object captured alone, which give the pseudo ground truth.}
\label{tab:supp-b2}
\setlength{\tabcolsep}{1.8pt}
\begin{tabular}{@{}l l l c c@{}}
\toprule
 & & & Through container & Clean \\
Scene & Size & Water & taken/train/test & train/test \\
\midrule
Burj-Al-Arab & 15$\times$15$\times$25 & Clear & 263/60/26 & 340/40 \\
Eiffel-Tower & 15$\times$15$\times$25 & Orange & 262/60/26 & 285/34 \\
House & 15$\times$15$\times$15 & Clear & 268/60/27 & 226/27 \\
Pirate-Ship & 15$\times$15$\times$15 & Green & 264/60/26 & 240/29 \\
Elizabeth-Tower & $\varnothing$15$\times$25 & Blue & 265/60/26 & 210/25 \\
Leaning-Tower-of-Pisa & $\varnothing$15$\times$25 & Yellow & 266/60/27 & 215/26 \\
Statue-of-Liberty & $\varnothing$15$\times$25 & Clear & 268/60/27 & 216/26 \\
\bottomrule
\end{tabular}
\end{table}

\begin{table}[tb]
\centering
\footnotesize
\caption{\textbf{Capture materials.}}
\label{tab:supp-b3}
\begin{tabular}{@{}l L{0.72\linewidth}@{}}
\toprule
Use & Item \\
\midrule
Camera & Samsung Galaxy S25+, ISO 64, 1/15\,s, 5000\,K, manual focus, clip-on polarizing filter \\
Board & ChArUco on A4 at full size, 6$\times$9 squares of 30\,mm, 20\,mm markers from DICT\_5X5\_100, middle five rows blank to free 180$\times$150\,mm, after ReNeuS~\cite{ReNeuS} \\
Objects & Plastic brick models, held by double-sided foam tape \\
Containers & Glass tanks of 15$\times$15$\times$15 and 15$\times$15$\times$25\,cm, a glass jar of $\varnothing$15$\times$25\,cm \\
Tint & Food coloring \\
Bubbles & Soft watercolor brush \\
\bottomrule
\end{tabular}
\end{table}

\begin{table}[tb]
\centering
\footnotesize
\caption{\textbf{Ways of aligning to the pseudo ground truth on Controlled.} For each ICP variant, the rotation it applies in degrees and the CD in mm, both means over the scenes. Tilt is how far the vertical axis is turned away from upright, and Turn is the whole rotation angle. Free 6-DoF ICP starts from the best of 24 rotations about the vertical axis. 4-DoF ICP turns only about the vertical axis and starts from the best of 24 rotations or from no rotation, as in the main paper. A superscript gives the number of scenes when fewer than 7 succeed.}
\label{tab:supp-b4}
\setlength{\tabcolsep}{2.6pt}
\begin{tabular}{@{}l rrr rr >{\columncolor{black!6}}r >{\columncolor{black!6}}r@{}}
\toprule
& \multicolumn{3}{c}{6-DoF} & \multicolumn{2}{c}{4-DoF} & \multicolumn{2}{c}{\cellcolor{black!6}4-DoF} \\
& \multicolumn{3}{c}{24 starts} & \multicolumn{2}{c}{24 starts} & \multicolumn{2}{c}{\cellcolor{black!6}used in paper} \\
\cmidrule(lr){2-4}\cmidrule(lr){5-6}\cmidrule(l){7-8}
Method & Tilt$\downarrow$ & Turn$\downarrow$ & CD$\downarrow$ & Turn$\downarrow$ & CD$\downarrow$ & Turn$\downarrow$ & CD$\downarrow$ \\
\midrule
3DGS~\cite{3DGS} & 14 & 55 & 13.95 & 79 & 14.19 & 8 & 14.22 \\
3DGRT~\cite{3DGRT} & 13 & 140 & 7.66 & 109 & 7.86 & 9 & 7.85 \\
GLINT~\cite{GLINT} & 16 & 66 & 13.10$^6$ & 70 & 12.14 & 12 & 12.26 \\
ReNeuS~\cite{ReNeuS} & 29 & 92 & 9.53$^1$ & 101 & 26.14$^5$ & 3 & 26.11$^5$ \\
NU-NeRF~\cite{NUNeRF} & -- & -- & -- & 104 & 27.96$^3$ & 14 & 25.76$^3$ \\
Opus 5.5~\cite{ClaudeCode} & 3 & 103 & 4.57$^6$ & 39 & 4.50 & 3 & 4.52 \\
Sol 6.1~\cite{Codex} & 1 & 2 & 3.94$^6$ & 2 & 3.86 & 2 & 3.86 \\
VITRO w/o priors & 4 & 38 & 4.68 & 41 & 4.82 & 12 & 4.96 \\
+RVH & 1 & 2 & 1.57$^2$ & 14 & 2.24 & 2 & 2.24 \\
VITRO & 1 & 15 & 1.95 & 14 & 1.96 & 2 & 1.96 \\
\bottomrule
\end{tabular}
\end{table}

\begin{table}[tb]
\centering
\small
\caption{\textbf{The 11 in-the-wild scenes.} ReNeuS-Real provides its resin blocks. The jars are fitted, $\varnothing$ and height in cm, and hold \emph{Hippocampus trimaculatus}, \emph{Metanephrops thomsoni}, and \emph{Acipenser sinensis}.}
\label{tab:supp-b5}
\setlength{\tabcolsep}{4pt}
\begin{tabular}{@{}l l r c c@{}}
\toprule
Scene & Container & $\eta$ & Train/test & Resolution \\
\midrule
\multicolumn{5}{@{}l}{\emph{ReNeuS-Real}} \\
sample01 & Resin block & 1.45 & 60/2 & 1732$\times$1509 \\
sample03 & Resin block & 1.45 & 60/10 & 1733$\times$1513 \\
sample04 & Resin block & 1.45 & 60/10 & 1745$\times$1471 \\
sample05 & Resin block & 1.45 & 60/10 & 1746$\times$1370 \\
sample06 & Resin block & 1.45 & 60/10 & 1780$\times$1517 \\
sample07 & Resin block & 1.45 & 60/10 & 1853$\times$1359 \\
sample08 & Resin block & 1.45 & 60/10 & 1740$\times$1522 \\
sample09 & Resin block & 1.45 & 60/10 & 1765$\times$1475 \\
\midrule
\multicolumn{5}{@{}l}{\emph{Specimen jars}} \\
Seahorse & Jar $\varnothing$4.7$\times$13.2 & 1.36 & 60/39 & 1000$\times$750 \\
Lobster & Jar $\varnothing$4.6$\times$15.8 & 1.36 & 60/40 & 1000$\times$750 \\
Sturgeon & Jar $\varnothing$4.6$\times$19.2 & 1.36 & 60/32 & 1000$\times$750 \\
\bottomrule
\end{tabular}
\end{table}

\begin{table}[tb]
\centering
\footnotesize
\caption{\textbf{Agent runs.} \emph{Scored} counts the runs whose scene renders and is scored. \emph{Resumed} counts how often an agent that ended early was told the time left.}
\label{tab:supp-c2}
\setlength{\tabcolsep}{4pt}
\begin{tabular}{@{}l l r r r r@{}}
\toprule
Agent & Data & Runs & Scored & Mean min. & Resumed \\
\midrule
Opus 5.5 & Synthetic & 32 & 32 & 53 & 89 \\
 & ReNeuS-Real & 8 & 8 & 53 & 23 \\
 & Controlled & 7 & 7 & 52 & 21 \\
 & Specimen jars & 3 & 3 & 51 & 9 \\
\midrule
Sol 6.1 & Synthetic & 32 & 32 & 56 & 2 \\
 & ReNeuS-Real & 8 & 8 & 57 & 0 \\
 & Controlled & 7 & 7 & 58 & 0 \\
 & Specimen jars & 3 & 3 & 59 & 0 \\
\bottomrule
\end{tabular}
\end{table}

\begin{table}[tb]
\centering
\footnotesize
\caption{\textbf{Learning $\eta$ from 1.5 on Controlled.} The true index is 1.333. CD in mm and F1 at 5\,mm, VITRO w/o priors.}
\label{tab:supp-f4}
\setlength{\tabcolsep}{3pt}
\begin{tabular}{@{}l c c c c c@{}}
\toprule
 & & \multicolumn{2}{c}{CD$\downarrow$} & \multicolumn{2}{c}{F1$\uparrow$} \\
\cmidrule(lr){3-4}\cmidrule(l){5-6}
Scene & Learned $\eta$ & Learned & True $\eta$ & Learned & True $\eta$ \\
\midrule
Burj-Al-Arab & 1.344 & 2.43 & 2.15 & 0.877 & 0.922 \\
Eiffel-Tower & 1.341 & 3.74 & 3.54 & 0.751 & 0.763 \\
Elizabeth-Tower & 1.293 & 9.72 & 8.94 & 0.233 & 0.271 \\
House & 1.343 & 2.45 & 1.95 & 0.868 & 0.939 \\
Leaning-Tower-of-Pisa & 1.323 & 4.79 & 5.91 & 0.680 & 0.590 \\
Pirate-Ship & 1.339 & 2.40 & 2.89 & 0.899 & 0.824 \\
Statue-of-Liberty & 1.326 & 7.64 & 9.36 & 0.494 & 0.430 \\
\midrule
Mean & 1.330 & 4.74 & 4.96 & 0.686 & 0.677 \\
\bottomrule
\end{tabular}
\end{table}

\begin{table}[tb]
\centering
\footnotesize
\caption{\textbf{Repairs rejected by Ref-IDU, with and without reference photographs.} A repair is rejected when less than 95\% of its silhouette lies inside that of the render dilated by 8 pixels. Controlled has 96 repairs per scene, and the 4 synthetic scenes 384 in all.}
\label{tab:supp-g3}
\begin{tabular}{@{}l r r@{}}
\toprule
Scene & With references & Without references \\
\midrule
Burj-Al-Arab & 41 & 4 \\
Eiffel-Tower & 34 & 4 \\
Elizabeth-Tower & 48 & 9 \\
House & 4 & 0 \\
Leaning-Tower-of-Pisa & 80 & 12 \\
Pirate-Ship & 23 & 1 \\
Statue-of-Liberty & 92 & 25 \\
\midrule
Controlled & 322 / 672 & 55 / 672 \\
Synthetic & 40 / 384 & 3 / 384 \\
\bottomrule
\end{tabular}
\end{table}

\begin{table}[tb]
\centering
\footnotesize
\caption{\textbf{Number of Gaussians in thousands on Synthetic.} GLINT sums its glass surface, environment, and transmitted content.}
\label{tab:supp-h12}
\setlength{\tabcolsep}{3pt}
\begin{tabular}{@{}l rrrr@{}}
\toprule
Scene & 3DGS & 3DGRT & GLINT & VITRO \\
\midrule
Blob-BlueHeadCentipede & 38.1 & 81.2 & 477.2 & 32.1 \\
Blob-FishingSpider & 28.9 & 50.1 & 549.6 & 27.4 \\
Blob-HirataStagBeetle & 28.9 & 54.9 & 936.8 & 26.7 \\
Blob-JapaneseGiantHornet & 31.7 & 72.9 & 448.8 & 39.8 \\
Blob-JapaneseRhinocerosBeetle & 29.9 & 71.2 & 484.4 & 51.7 \\
Blob-JewelBug & 21.2 & 43.7 & 561.1 & 34.9 \\
Blob-LesserEmperorDragonfly & 25.3 & 44.3 & 577.2 & 24.2 \\
Blob-SwallowtailButterfly & 39.8 & 89.7 & 539.9 & 45.6 \\
\addlinespace[2pt]
Cube-AmurCatfish & 33.8 & 42.1 & 537.1 & 35.1 \\
Cube-GrassPuffer & 43.5 & 64.1 & 470.3 & 51.5 \\
Cube-HorseshoeCrab & 35.8 & 45.2 & 551.9 & 37.2 \\
Cube-JapaneseFreshwaterCrab & 59.5 & 90.9 & 123.5 & 84.1 \\
Cube-LongArmOctopus & 43.2 & 64.7 & 485.4 & 48.2 \\
Cube-SmoothHammerheadShark & 41.1 & 53.3 & 559.9 & 40.1 \\
Cube-YellowGoosefish & 50.7 & 74.2 & 125.8 & 51.8 \\
Cube-YellowfinTuna & 47.1 & 59.8 & 539.6 & 48.8 \\
\addlinespace[2pt]
Cylinder-AlaskanPinkShrimp & 68.9 & 104.4 & 55.9 & 78.5 \\
Cylinder-BiwaMasuSalmon & 45.0 & 66.6 & 544.7 & 45.0 \\
Cylinder-DarkChub & 43.4 & 66.5 & 549.3 & 45.9 \\
Cylinder-JapaneseCrayfish & 43.3 & 59.4 & 68.6 & 78.8 \\
Cylinder-JapaneseFlyingSquid & 50.2 & 72.4 & 548.6 & 52.2 \\
Cylinder-LiveSharksucker & 54.6 & 70.2 & 542.4 & 30.4 \\
Cylinder-MantisShrimp & 35.9 & 52.2 & 530.5 & 65.2 \\
Cylinder-RiceFish & 42.8 & 55.7 & 526.8 & 28.9 \\
\addlinespace[2pt]
Sphere-AppleMoss & 49.1 & 111.2 & 83.5 & 163.4 \\
Sphere-CamelliaSasanqua & 32.9 & 57.3 & 742.1 & 63.3 \\
Sphere-HibiscusRed & 52.4 & 79.2 & 420.2 & 63.7 \\
Sphere-HiradoAzalea & 36.7 & 68.3 & 554.3 & 75.6 \\
Sphere-SakuraCherryBlossom & 43.3 & 77.1 & 570.5 & 65.0 \\
Sphere-SasanquaRed & 34.8 & 54.7 & 559.3 & 48.7 \\
Sphere-SatsukiAzalea & 58.6 & 89.8 & 564.4 & 80.4 \\
Sphere-YoukoSakura & 42.4 & 70.9 & 568.6 & 78.5 \\
\midrule
Mean & 41.7 & 67.4 & 481.2 & 54.5 \\
\bottomrule
\end{tabular}
\end{table}

\begin{table*}[t]
\centering
\small
\caption{\textbf{The 32 Synthetic scenes.} Each row is one container with its medium and its eight objects. A scene is named by its container and object, such as Cube-AmurCatfish, where Cube is the box. Each of the eight environment maps from Poly Haven appears once per container, brown\_photostudio\_02, historic\_cloister\_passage, glasshouse\_interior, university\_workshop, artist\_workshop, venice\_sunset, potsdamer\_platz, and snowy\_forest\_path\_01.}
\label{tab:supp-b1}
\renewcommand{\arraystretch}{1.15}
\begin{tabular}{@{}l l c L{0.17\textwidth} L{0.47\textwidth}@{}}
\toprule
Container & Medium & $\eta$ & Appearance & Objects \\
\midrule
Box & Formalin & 1.335 & Pale yellow, tinted at the surface & AmurCatfish, GrassPuffer, HorseshoeCrab, JapaneseFreshwaterCrab, LongArmOctopus, SmoothHammerheadShark, YellowGoosefish, YellowfinTuna \\
\addlinespace[3pt]
Cylinder & Preserving fluid & 1.335 & Pale green, tinted at the surface & AlaskanPinkShrimp, BiwaMasuSalmon, DarkChub, JapaneseCrayfish, JapaneseFlyingSquid, LiveSharksucker, MantisShrimp, RiceFish \\
\addlinespace[3pt]
Blob & Amber, no wall & 1.55 & Orange, absorbs in its volume, roughness 0.08 & BlueHeadCentipede, FishingSpider, HirataStagBeetle, JapaneseGiantHornet, JapaneseRhinocerosBeetle, JewelBug, LesserEmperorDragonfly, SwallowtailButterfly \\
\addlinespace[3pt]
Sphere & Glycerin & 1.47 & Slight scattering, no tint & AppleMoss, CamelliaSasanqua, HibiscusRed, HiradoAzalea, SakuraCherryBlossom, SasanquaRed, SatsukiAzalea, YoukoSakura \\
\bottomrule
\end{tabular}
\end{table*}

\begin{table*}[t]
\centering
\small
\caption{\textbf{How each baseline is set up.} \emph{Given} means the method receives the container mesh or $\eta$ that VITRO uses. $^\text{a}$100k random points on Synthetic, the SfM points of the dataset on ReNeuS-Real, and COLMAP points on our captures. $^\text{b}$Points on the container and an environment sphere, on Synthetic also on the object (\cref{sec:supp-c2}). $^\text{c}$Half resolution on ReNeuS-Real. $^\text{d}$Straight rays inside the container, kept where they cross the surface of the object (\cref{sec:supp-c3}). $^\dagger$The extracted object keeps the refraction.}
\label{tab:supp-c1}
\renewcommand{\arraystretch}{1.2}
\setlength{\tabcolsep}{5.5pt}
\begin{tabular}{@{}l l l l l l@{}}
\toprule
Method & Container mesh & $\eta$ & Initialization & Training & Extracted object \\
\midrule
3DGS~\cite{3DGS} & Not used & Not used & Random, SfM, or COLMAP$^\text{a}$ & 30k steps & DBSCAN inside the container$^\dagger$ \\
3DGRT~\cite{3DGRT} & Not used & Not used & As VITRO & As VITRO & As 3DGS$^\dagger$ \\
GLINT~\cite{GLINT} & Initialization only & Not used & Container and sphere$^\text{b}$ & 60k steps$^\text{c}$ & Glass layer off$^\dagger$ \\
\midrule
ReNeuS~\cite{ReNeuS} & Given & Given & Official & 200k steps & Rays crossing the SDF$^\text{d}$ \\
NU-NeRF~\cite{NUNeRF} & Reconstructed & Predicted & Official & 200k + 150k steps & Rays crossing the inner SDF$^\text{d}$ \\
\midrule
Agents & Given & Given & None & 60\,min & Blender ``Container'' off \\
\bottomrule
\end{tabular}
\end{table*}

\begin{table*}[t]
\centering
\footnotesize
\caption{\textbf{Every run of \cref{tab:supp-f3,fig:supp-f2}.} Box scene, one block per true index $\eta^*$ and one row per initial value $\eta_0$. Fixed $\eta$ stays at $\eta_0$. For autograd and central differences, $\eta$ is the learned index and Error is $\eta-\eta^*$. $\Delta$PSNR and $\Delta$PSNR$_\text{obj}$ are as in \cref{tab:supp-f3}, against training with $\eta$ fixed at $\eta^*$, which is the row with $\eta_0=\eta^*$ under Fixed $\eta$. CD-L1 is that of the extracted object, as in the main paper.}
\label{tab:supp-f3-detail}
\setlength{\tabcolsep}{2.6pt}
\begin{tabular}{@{}c c c c c c c c c c c c c c c@{}}
\toprule
 & & \multicolumn{3}{c}{Fixed $\eta$} & \multicolumn{5}{c}{Autograd} & \multicolumn{5}{c}{Central differences} \\
\cmidrule(lr){3-5}\cmidrule(lr){6-10}\cmidrule(l){11-15}
$\eta^*$ & $\eta_0$ & $\Delta$PSNR & $\Delta$PSNR$_\text{obj}$ & CD-L1 & $\eta$ & Error & $\Delta$PSNR & $\Delta$PSNR$_\text{obj}$ & CD-L1 & $\eta$ & Error & $\Delta$PSNR & $\Delta$PSNR$_\text{obj}$ & CD-L1 \\
\midrule
1.33 & 1.18 & $-$10.07 & $-$11.30 & 0.0172 & 1.272 & $-$0.058 & $-$7.49 & $-$7.69 & 0.0110 & 1.333 & 0.003 & $-$0.90 & $-$0.20 & 0.0091 \\
 & 1.33 & 0.00 & 0.00 & 0.0093 & 1.285 & $-$0.045 & $-$7.00 & $-$7.06 & 0.0107 & 1.333 & 0.003 & $-$0.91 & $-$0.35 & 0.0093 \\
 & 1.48 & $-$7.20 & $-$9.56 & 0.0164 & 1.319 & $-$0.011 & $-$3.49 & $-$1.58 & 0.0094 & 1.333 & 0.003 & $-$0.92 & $-$0.19 & 0.0091 \\
 & 1.78 & $-$9.75 & $-$12.81 & 0.0301 & 1.220 & $-$0.111 & $-$9.63 & $-$9.46 & 0.0125 & 1.333 & 0.003 & $-$0.94 & $-$0.23 & 0.0090 \\
\midrule
1.55 & 1.10 & $-$11.33 & $-$22.24 & 0.1403 & 1.273 & $-$0.277 & $-$9.44 & $-$12.30 & 0.0231 & 1.551 & 0.001 & 0.11 & $-$0.13 & 0.0098 \\
 & 1.40 & $-$6.56 & $-$9.39 & 0.0154 & 1.557 & 0.007 & $-$0.12 & $-$0.48 & 0.0097 & 1.551 & 0.001 & 0.01 & $-$0.10 & 0.0097 \\
 & 1.55 & 0.00 & 0.00 & 0.0097 & 1.557 & 0.007 & $-$0.18 & $-$0.42 & 0.0093 & 1.551 & 0.001 & $-$0.04 & $-$0.16 & 0.0096 \\
 & 1.70 & $-$5.62 & $-$8.22 & 0.0149 & 1.557 & 0.007 & $-$0.18 & $-$0.44 & 0.0092 & 1.551 & 0.001 & 0.01 & $-$0.01 & 0.0097 \\
 & 2.00 & $-$8.58 & $-$11.02 & 0.0264 & 1.557 & 0.007 & $-$0.26 & $-$0.47 & 0.0093 & 1.551 & 0.001 & 0.04 & 0.01 & 0.0095 \\
\midrule
1.80 & 1.35 & $-$7.93 & $-$12.94 & 0.0333 & 1.281 & $-$0.519 & $-$8.95 & $-$15.34 & 0.0428 & 1.801 & 0.001 & $-$0.04 & $-$0.14 & 0.0099 \\
 & 1.65 & $-$4.37 & $-$7.73 & 0.0136 & 1.805 & 0.005 & 0.01 & $-$0.13 & 0.0100 & 1.801 & 0.001 & 0.01 & $-$0.03 & 0.0099 \\
 & 1.80 & 0.00 & 0.00 & 0.0100 & 1.805 & 0.005 & 0.02 & $-$0.10 & 0.0098 & 1.801 & 0.001 & 0.01 & 0.01 & 0.0099 \\
 & 1.95 & $-$3.83 & $-$6.66 & 0.0135 & 1.805 & 0.005 & 0.01 & $-$0.18 & 0.0097 & 1.801 & 0.001 & 0.01 & $-$0.05 & 0.0098 \\
 & 2.25 & $-$6.63 & $-$9.16 & 0.0226 & 1.808 & 0.008 & $-$0.06 & $-$0.24 & 0.0096 & 1.801 & 0.001 & 0.04 & 0.03 & 0.0097 \\
\midrule
2.05 & 1.60 & $-$5.82 & $-$9.51 & 0.0242 & 2.056 & 0.006 & 0.07 & 0.05 & 0.0098 & 2.052 & 0.002 & 0.05 & 0.07 & 0.0099 \\
 & 1.90 & $-$3.01 & $-$6.63 & 0.0127 & 2.056 & 0.006 & 0.05 & $-$0.02 & 0.0099 & 2.052 & 0.002 & 0.07 & 0.04 & 0.0098 \\
 & 2.05 & 0.00 & 0.00 & 0.0099 & 2.057 & 0.007 & 0.03 & $-$0.08 & 0.0099 & 2.052 & 0.002 & 0.05 & 0.04 & 0.0098 \\
 & 2.20 & $-$2.49 & $-$5.49 & 0.0125 & 2.057 & 0.007 & 0.01 & $-$0.07 & 0.0098 & 2.052 & 0.002 & 0.02 & 0.00 & 0.0097 \\
 & 2.50 & $-$5.02 & $-$8.18 & 0.0197 & 2.059 & 0.009 & 0.05 & $-$0.10 & 0.0097 & 2.052 & 0.002 & 0.02 & 0.08 & 0.0100 \\
\bottomrule
\end{tabular}
\end{table*}

\begin{table*}[t]
\centering
\small
\caption{\textbf{Share of the object surface inside the RVH on Controlled.} Without refinement at three values of $\tau$, each with a margin of 0 / 0.02, and after refinement with its own margin. The last two columns give the CD in mm of training with the unrefined hull at $\tau=0.95$ and a margin of 0.02, and with the refined hull. Bold marks the lower CD of each scene.}
\label{tab:supp-g2}
\begin{tabular}{@{}l c c c c c c@{}}
\toprule
 & \multicolumn{4}{c}{Share inside} & \multicolumn{2}{c}{CD$\downarrow$} \\
\cmidrule(lr){2-5}\cmidrule(l){6-7}
Scene & $\tau=0.85$ & $\tau=0.9$ & $\tau=0.95$ & Refined & Unrefined & Refined \\
\midrule
Burj-Al-Arab & 0.34 / 0.95 & 0.26 / 0.81 & 0.25 / 0.81 & 1.00 & 2.10 & \textbf{1.62} \\
Eiffel-Tower & 0.46 / 1.00 & 0.37 / 0.99 & 0.35 / 0.99 & 1.00 & \textbf{2.86} & 3.45 \\
Elizabeth-Tower & 1.00 / 1.00 & 1.00 / 1.00 & 1.00 / 1.00 & 0.98 & 6.76 & \textbf{2.68} \\
House & 0.48 / 1.00 & 0.29 / 0.93 & 0.17 / 0.70 & 0.97 & 2.41 & \textbf{1.54} \\
Leaning-Tower-of-Pisa & 1.00 / 1.00 & 0.99 / 1.00 & 0.99 / 1.00 & 0.97 & 3.88 & \textbf{2.34} \\
Pirate-Ship & 0.56 / 1.00 & 0.37 / 0.99 & 0.30 / 0.96 & 0.99 & \textbf{1.72} & 2.21 \\
Statue-of-Liberty & 0.98 / 1.00 & 0.97 / 1.00 & 0.97 / 1.00 & 0.94 & 3.34 & \textbf{1.86} \\
\midrule
Mean & & & & & 3.29 & \textbf{2.24} \\
\bottomrule
\end{tabular}
\end{table*}

\begin{table*}[t]
\centering
\scriptsize
\caption{\textbf{CD-L1 and F1 on Synthetic.} --: no point is found.}
\label{tab:supp-h2}\label{tab:supp-h3}
\setlength{\tabcolsep}{4pt}
\begin{tabular}{@{}l rrrrrrrrr@{}}
\toprule
Scene & 3DGS & 3DGRT & GLINT & ReNeuS & NU-NeRF & Opus 5.5 & Sol 6.1 & RVH + color & VITRO w/o priors \\
\midrule
\multicolumn{10}{@{}l}{\emph{CD-L1$\downarrow$}} \\
Blob-BlueHeadCentipede & 0.1950 & 0.1609 & 0.2057 & 0.2369 & 0.0776 & 0.0086 & 0.0045 & 0.0259 & \textbf{0.0035} \\
Blob-FishingSpider & 0.1540 & 0.1300 & 0.1928 & 0.2510 & 0.1327 & 0.0401 & 0.0141 & 0.0386 & \textbf{0.0066} \\
Blob-HirataStagBeetle & 0.1560 & 0.1381 & 0.1461 & 0.2526 & 0.0094 & 0.0213 & 0.0113 & 0.0273 & \textbf{0.0074} \\
Blob-JapaneseGiantHornet & 0.1132 & 0.1032 & 0.1215 & 0.1922 & 0.0901 & 0.0305 & 0.0139 & 0.0453 & \textbf{0.0079} \\
Blob-JapaneseRhinocerosBeetle & 0.0951 & 0.0837 & 0.1266 & 0.1631 & 0.0381 & 0.0632 & 0.0372 & 0.0473 & \textbf{0.0156} \\
Blob-JewelBug & 0.1525 & 0.1281 & 0.1797 & 0.2592 & 0.1006 & 0.0158 & 0.0172 & 0.0321 & \textbf{0.0057} \\
Blob-LesserEmperorDragonfly & 0.1903 & 0.1711 & 0.1457 & 0.2542 & 0.1405 & 0.0168 & 0.0189 & 0.0509 & \textbf{0.0049} \\
Blob-SwallowtailButterfly & 0.1768 & 0.1594 & 0.1788 & 0.2682 & 0.0884 & 0.0115 & 0.0060 & 0.0755 & \textbf{0.0035} \\
\addlinespace[2pt]
Cube-AmurCatfish & 0.0634 & 0.0611 & 0.0455 & 0.0761 & 0.7530 & 0.0116 & 0.0143 & 0.0295 & \textbf{0.0063} \\
Cube-GrassPuffer & 0.1651 & 0.0806 & 0.1216 & 0.0360 & 0.4042 & 0.0168 & 0.0128 & 0.0308 & \textbf{0.0078} \\
Cube-HorseshoeCrab & 0.0488 & 0.0419 & 0.0510 & 0.0324 & 0.4441 & 0.0359 & 0.0102 & 0.0427 & \textbf{0.0082} \\
Cube-JapaneseFreshwaterCrab & 0.0961 & 0.0857 & 0.1174 & \textbf{0.0052} & 0.2460 & 0.0227 & 0.0203 & 0.0395 & 0.0090 \\
Cube-LongArmOctopus & 0.0373 & 0.0371 & 0.0500 & 0.0452 & -- & 0.0125 & 0.0052 & 0.0338 & \textbf{0.0036} \\
Cube-SmoothHammerheadShark & 0.0758 & 0.0640 & 0.1271 & 0.0760 & 0.8018 & 0.0161 & 0.0160 & 0.0304 & \textbf{0.0050} \\
Cube-YellowGoosefish & 0.0563 & 0.0644 & 0.0918 & 0.0280 & -- & 0.0166 & 0.0135 & 0.0361 & \textbf{0.0083} \\
Cube-YellowfinTuna & 0.1341 & 0.0910 & 0.1327 & 0.0306 & -- & 0.0273 & 0.0085 & 0.0330 & \textbf{0.0078} \\
\addlinespace[2pt]
Cylinder-AlaskanPinkShrimp & 0.1160 & 0.0968 & 0.0733 & 0.0070 & 0.0708 & 0.0121 & 0.0098 & 0.0267 & \textbf{0.0040} \\
Cylinder-BiwaMasuSalmon & 0.0852 & 0.0671 & 0.0966 & 0.1054 & 0.0540 & 0.0114 & 0.0076 & 0.0233 & \textbf{0.0040} \\
Cylinder-DarkChub & 0.1146 & 0.0916 & 0.1261 & 0.1710 & 0.5443 & 0.0145 & 0.0186 & 0.0265 & \textbf{0.0040} \\
Cylinder-JapaneseCrayfish & 0.0505 & 0.0888 & 0.1248 & 0.0369 & \textbf{0.0052} & 0.0150 & 0.0124 & 0.0321 & 0.0054 \\
Cylinder-JapaneseFlyingSquid & 0.0842 & 0.0726 & 0.0882 & 0.1354 & 0.7596 & 0.0083 & 0.0141 & 0.0218 & \textbf{0.0039} \\
Cylinder-LiveSharksucker & 0.0888 & 0.0698 & 0.0939 & 0.1497 & 0.9711 & 0.0087 & 0.0111 & 0.0223 & \textbf{0.0035} \\
Cylinder-MantisShrimp & 0.0904 & 0.0764 & 0.1434 & 0.0655 & 0.2071 & 0.0151 & 0.0088 & 0.0287 & \textbf{0.0039} \\
Cylinder-RiceFish & 0.0953 & 0.0759 & 0.1339 & 0.1459 & 0.7890 & 0.0070 & 0.0120 & 0.0220 & \textbf{0.0037} \\
\addlinespace[2pt]
Sphere-AppleMoss & 0.1853 & 0.1448 & 0.1595 & 0.3589 & 0.0158 & 0.0193 & 0.0255 & 0.0475 & \textbf{0.0071} \\
Sphere-CamelliaSasanqua & 0.1896 & 0.1560 & 0.2026 & 0.4149 & 0.0162 & 0.0206 & 0.0133 & 0.1222 & \textbf{0.0052} \\
Sphere-HibiscusRed & 0.1808 & 0.1616 & 0.1671 & 0.3442 & 0.0127 & 0.0132 & 0.0086 & 0.1399 & \textbf{0.0038} \\
Sphere-HiradoAzalea & 0.1947 & 0.1593 & 0.1811 & 0.5227 & 0.1444 & 0.0368 & 0.0112 & 0.0766 & \textbf{0.0056} \\
Sphere-SakuraCherryBlossom & 0.2256 & 0.2219 & 0.0681 & 0.3208 & 0.2071 & 0.0186 & 0.0137 & 0.0563 & \textbf{0.0050} \\
Sphere-SasanquaRed & 0.1921 & 0.1660 & 0.1325 & 0.5769 & 0.3643 & 0.0257 & 0.0050 & 0.0673 & \textbf{0.0045} \\
Sphere-SatsukiAzalea & 0.1988 & 0.1772 & 0.0781 & 0.3755 & 0.0125 & 0.0426 & 0.0099 & 0.1274 & \textbf{0.0043} \\
Sphere-YoukoSakura & 0.1832 & 0.1601 & 0.1167 & 0.3416 & 0.0167 & 0.0179 & 0.0226 & 0.0509 & \textbf{0.0063} \\
\cmidrule{1-10}
Wins & 0 & 0 & 0 & 1 & 1 & 0 & 0 & 0 & 30 \\
\midrule
\multicolumn{10}{@{}l}{\emph{F1$\uparrow$}} \\
Blob-BlueHeadCentipede & 0.000 & 0.002 & 0.010 & 0.000 & 0.034 & 0.899 & 0.985 & 0.114 & \textbf{0.991} \\
Blob-FishingSpider & 0.025 & 0.034 & 0.022 & 0.008 & 0.034 & 0.748 & 0.793 & 0.372 & \textbf{0.981} \\
Blob-HirataStagBeetle & 0.015 & 0.019 & 0.046 & 0.002 & 0.896 & 0.593 & 0.819 & 0.218 & \textbf{0.929} \\
Blob-JapaneseGiantHornet & 0.047 & 0.052 & 0.050 & 0.025 & 0.185 & 0.633 & 0.819 & 0.181 & \textbf{0.938} \\
Blob-JapaneseRhinocerosBeetle & 0.040 & 0.053 & 0.036 & 0.000 & 0.276 & 0.313 & 0.347 & 0.249 & \textbf{0.716} \\
Blob-JewelBug & 0.010 & 0.013 & 0.018 & 0.003 & 0.098 & 0.758 & 0.661 & 0.128 & \textbf{0.965} \\
Blob-LesserEmperorDragonfly & 0.026 & 0.031 & 0.066 & 0.019 & 0.025 & 0.686 & 0.610 & 0.224 & \textbf{0.975} \\
Blob-SwallowtailButterfly & 0.019 & 0.021 & 0.060 & 0.021 & 0.021 & 0.919 & 0.954 & 0.125 & \textbf{0.986} \\
\addlinespace[2pt]
Cube-AmurCatfish & 0.354 & 0.387 & 0.321 & 0.206 & 0.010 & 0.801 & 0.736 & 0.059 & \textbf{0.960} \\
Cube-GrassPuffer & 0.054 & 0.162 & 0.020 & 0.289 & 0.070 & 0.731 & 0.838 & 0.144 & \textbf{0.943} \\
Cube-HorseshoeCrab & 0.288 & 0.382 & 0.255 & 0.553 & 0.017 & 0.418 & 0.868 & 0.067 & \textbf{0.911} \\
Cube-JapaneseFreshwaterCrab & 0.241 & 0.192 & 0.059 & \textbf{0.981} & 0.017 & 0.730 & 0.728 & 0.192 & 0.937 \\
Cube-LongArmOctopus & 0.221 & 0.207 & 0.127 & 0.124 & -- & 0.807 & 0.943 & 0.076 & \textbf{0.987} \\
Cube-SmoothHammerheadShark & 0.258 & 0.243 & 0.043 & 0.091 & 0.034 & 0.719 & 0.712 & 0.095 & \textbf{0.987} \\
Cube-YellowGoosefish & 0.344 & 0.207 & 0.030 & 0.438 & -- & 0.738 & 0.784 & 0.124 & \textbf{0.921} \\
Cube-YellowfinTuna & 0.117 & 0.195 & 0.065 & 0.371 & -- & 0.669 & 0.905 & 0.129 & \textbf{0.940} \\
\addlinespace[2pt]
Cylinder-AlaskanPinkShrimp & 0.023 & 0.050 & 0.196 & 0.945 & 0.192 & 0.876 & 0.906 & 0.351 & \textbf{0.992} \\
Cylinder-BiwaMasuSalmon & 0.005 & 0.012 & 0.014 & 0.039 & 0.097 & 0.800 & 0.936 & 0.217 & \textbf{0.994} \\
Cylinder-DarkChub & 0.003 & 0.010 & 0.041 & 0.013 & 0.017 & 0.729 & 0.563 & 0.278 & \textbf{0.995} \\
Cylinder-JapaneseCrayfish & 0.299 & 0.145 & 0.086 & 0.542 & \textbf{0.981} & 0.795 & 0.834 & 0.312 & 0.973 \\
Cylinder-JapaneseFlyingSquid & 0.024 & 0.032 & 0.036 & 0.015 & 0.023 & 0.901 & 0.708 & 0.412 & \textbf{0.983} \\
Cylinder-LiveSharksucker & 0.003 & 0.010 & 0.009 & 0.000 & 0.000 & 0.800 & 0.790 & 0.131 & \textbf{0.985} \\
Cylinder-MantisShrimp & 0.039 & 0.081 & 0.040 & 0.325 & 0.073 & 0.744 & 0.868 & 0.138 & \textbf{0.979} \\
Cylinder-RiceFish & 0.000 & 0.004 & 0.011 & 0.000 & 0.000 & 0.845 & 0.687 & 0.067 & \textbf{0.968} \\
\addlinespace[2pt]
Sphere-AppleMoss & 0.005 & 0.021 & 0.029 & 0.000 & 0.780 & 0.657 & 0.488 & 0.110 & \textbf{0.951} \\
Sphere-CamelliaSasanqua & 0.021 & 0.037 & 0.122 & 0.000 & 0.732 & 0.635 & 0.786 & 0.238 & \textbf{0.968} \\
Sphere-HibiscusRed & 0.021 & 0.035 & 0.071 & 0.000 & 0.858 & 0.811 & 0.934 & 0.120 & \textbf{0.975} \\
Sphere-HiradoAzalea & 0.003 & 0.011 & 0.043 & 0.000 & 0.026 & 0.419 & 0.872 & 0.113 & \textbf{0.955} \\
Sphere-SakuraCherryBlossom & 0.008 & 0.014 & 0.289 & 0.005 & 0.005 & 0.671 & 0.758 & 0.139 & \textbf{0.968} \\
Sphere-SasanquaRed & 0.006 & 0.010 & 0.179 & 0.000 & 0.004 & 0.607 & 0.962 & 0.243 & \textbf{0.968} \\
Sphere-SatsukiAzalea & 0.012 & 0.019 & 0.269 & 0.002 & 0.840 & 0.459 & 0.852 & 0.075 & \textbf{0.972} \\
Sphere-YoukoSakura & 0.013 & 0.022 & 0.204 & 0.000 & 0.715 & 0.670 & 0.584 & 0.063 & \textbf{0.949} \\
\cmidrule{1-10}
Wins & 0 & 0 & 0 & 1 & 1 & 0 & 0 & 0 & 30 \\
\bottomrule
\end{tabular}
\end{table*}

\begin{table*}[t]
\centering
\scriptsize
\caption{\textbf{PSNR$_\text{refr}$ and PSNR$_\text{obj}$ on Synthetic,} with PSNR$_\text{obj}$ under the per-channel gain of the main paper.}
\label{tab:supp-h4}\label{tab:supp-h5}
\setlength{\tabcolsep}{4pt}
\begin{tabular}{@{}l rrrrrrrrr@{}}
\toprule
Scene & 3DGS & 3DGRT & GLINT & ReNeuS & NU-NeRF & Opus 5.5 & Sol 6.1 & RVH + color & VITRO w/o priors \\
\midrule
\multicolumn{10}{@{}l}{\emph{PSNR$_\text{refr}\uparrow$}} \\
Blob-BlueHeadCentipede & 17.21 & 17.09 & 15.00 & 16.94 & 12.86 & 26.46 & \textbf{26.80} & 18.55 & 22.59 \\
Blob-FishingSpider & 18.43 & 18.25 & 17.08 & 14.46 & 15.40 & 23.61 & 23.48 & 18.87 & \textbf{26.08} \\
Blob-HirataStagBeetle & 17.66 & 17.67 & 16.66 & 15.38 & 15.34 & 24.59 & \textbf{26.30} & 19.55 & 22.82 \\
Blob-JapaneseGiantHornet & 17.90 & 17.84 & 14.12 & 15.02 & 18.33 & 22.38 & 21.56 & 18.17 & \textbf{23.08} \\
Blob-JapaneseRhinocerosBeetle & 19.51 & 19.50 & 16.79 & 18.14 & 19.71 & 20.35 & 22.39 & 19.74 & \textbf{25.40} \\
Blob-JewelBug & 20.02 & 20.02 & 19.43 & 17.36 & 15.60 & 24.67 & 23.69 & 20.45 & \textbf{27.71} \\
Blob-LesserEmperorDragonfly & 19.05 & 19.06 & 18.14 & 15.02 & 16.98 & 24.81 & \textbf{25.88} & 20.80 & 23.36 \\
Blob-SwallowtailButterfly & 15.74 & 15.58 & 14.25 & 14.64 & 16.35 & 23.03 & \textbf{24.21} & 18.15 & 21.86 \\
\addlinespace[2pt]
Cube-AmurCatfish & 17.98 & 17.92 & 15.32 & 14.27 & 13.79 & \textbf{25.43} & 24.12 & 19.42 & 22.80 \\
Cube-GrassPuffer & 15.97 & 15.85 & 14.27 & 16.05 & 13.93 & 18.92 & 20.03 & 18.15 & \textbf{21.49} \\
Cube-HorseshoeCrab & 17.40 & 17.46 & 15.51 & 15.84 & 12.29 & 19.37 & \textbf{23.68} & 17.43 & 20.87 \\
Cube-JapaneseFreshwaterCrab & 18.26 & 18.35 & 16.38 & 19.12 & 18.48 & 19.89 & 18.84 & 18.56 & \textbf{23.65} \\
Cube-LongArmOctopus & 16.64 & 16.58 & 12.59 & 16.25 & 14.66 & 20.80 & \textbf{22.70} & 15.93 & 20.97 \\
Cube-SmoothHammerheadShark & 16.50 & 16.40 & 15.47 & 15.62 & 12.91 & 20.84 & \textbf{21.93} & 18.46 & 21.45 \\
Cube-YellowGoosefish & 15.98 & 15.81 & 12.61 & 16.04 & 14.71 & 24.53 & \textbf{25.39} & 17.45 & 21.90 \\
Cube-YellowfinTuna & 17.10 & 17.06 & 15.34 & 16.69 & 17.46 & 19.72 & \textbf{25.54} & 18.93 & 22.34 \\
\addlinespace[2pt]
Cylinder-AlaskanPinkShrimp & 15.24 & 15.24 & 13.92 & 17.17 & 15.24 & 19.97 & 19.28 & 17.22 & \textbf{21.15} \\
Cylinder-BiwaMasuSalmon & 16.70 & 16.63 & 13.62 & 17.02 & 15.93 & 19.48 & 19.48 & 18.65 & \textbf{22.40} \\
Cylinder-DarkChub & 15.26 & 15.24 & 14.45 & 14.63 & 12.62 & 22.17 & \textbf{22.60} & 18.33 & 21.01 \\
Cylinder-JapaneseCrayfish & 18.69 & 18.85 & 17.34 & 19.20 & 18.13 & 24.72 & 21.16 & 20.15 & \textbf{25.41} \\
Cylinder-JapaneseFlyingSquid & 16.80 & 16.67 & 15.64 & 15.88 & 13.11 & \textbf{22.95} & 19.01 & 18.34 & 20.92 \\
Cylinder-LiveSharksucker & 16.39 & 16.35 & 15.68 & 15.44 & 13.37 & 19.66 & \textbf{21.70} & 18.06 & 20.11 \\
Cylinder-MantisShrimp & 17.21 & 17.13 & 16.87 & 16.37 & 11.90 & 20.50 & 21.50 & 18.85 & \textbf{22.72} \\
Cylinder-RiceFish & 19.08 & 19.09 & 16.79 & 15.58 & 14.75 & \textbf{25.96} & 25.58 & 20.92 & 23.29 \\
\addlinespace[2pt]
Sphere-AppleMoss & 17.79 & 17.77 & 14.21 & 16.72 & 20.13 & 22.31 & 21.49 & 16.40 & \textbf{25.96} \\
Sphere-CamelliaSasanqua & 22.29 & 21.92 & 18.44 & 16.41 & 23.52 & 24.26 & \textbf{26.97} & 14.98 & 26.97 \\
Sphere-HibiscusRed & 17.34 & 17.25 & 15.60 & 15.82 & 19.80 & 25.27 & \textbf{26.43} & 16.16 & 24.14 \\
Sphere-HiradoAzalea & 18.86 & 18.76 & 17.32 & 15.35 & 14.46 & 22.50 & \textbf{25.84} & 15.75 & 23.18 \\
Sphere-SakuraCherryBlossom & 17.77 & 17.43 & 17.17 & 16.13 & 13.60 & 24.41 & \textbf{25.17} & 17.76 & 21.56 \\
Sphere-SasanquaRed & 20.08 & 19.89 & 18.56 & 17.41 & 14.99 & 24.77 & \textbf{28.83} & 16.69 & 25.63 \\
Sphere-SatsukiAzalea & 16.56 & 16.41 & 16.18 & 15.02 & 19.97 & 19.41 & \textbf{24.96} & 15.53 & 22.95 \\
Sphere-YoukoSakura & 18.86 & 18.71 & 17.63 & 16.25 & 17.17 & 24.31 & \textbf{25.37} & 18.17 & 24.09 \\
\cmidrule{1-10}
Wins & 0 & 0 & 0 & 0 & 0 & 3 & 18 & 0 & 11 \\
\midrule
\multicolumn{10}{@{}l}{\emph{PSNR$_\text{obj}\uparrow$}} \\
Blob-BlueHeadCentipede & 8.23 & 8.36 & 9.96 & 10.26 & 16.33 & 27.65 & \textbf{28.42} & 22.10 & 25.54 \\
Blob-FishingSpider & 14.75 & 14.83 & 14.46 & 16.98 & 20.33 & 27.34 & 26.88 & 24.72 & \textbf{30.35} \\
Blob-HirataStagBeetle & 10.87 & 10.75 & 12.37 & 13.99 & 25.97 & 25.51 & 26.52 & 23.51 & \textbf{30.24} \\
Blob-JapaneseGiantHornet & 11.50 & 11.53 & 12.31 & 14.80 & 12.96 & 19.04 & 20.83 & 18.67 & \textbf{24.62} \\
Blob-JapaneseRhinocerosBeetle & 7.22 & 7.20 & 8.45 & 9.51 & \textbf{16.13} & 10.71 & 15.94 & 11.53 & 12.36 \\
Blob-JewelBug & 7.97 & 7.98 & 9.14 & 11.74 & 13.40 & 22.46 & 21.79 & 18.90 & \textbf{28.89} \\
Blob-LesserEmperorDragonfly & 8.44 & 8.40 & 9.85 & 13.04 & 15.27 & 20.92 & 21.67 & 18.64 & \textbf{26.92} \\
Blob-SwallowtailButterfly & 7.83 & 7.89 & 8.62 & 10.10 & 13.72 & 20.43 & 21.51 & 16.19 & \textbf{26.61} \\
\addlinespace[2pt]
Cube-AmurCatfish & 14.91 & 14.87 & 13.89 & 16.99 & 14.81 & 25.32 & 25.79 & 24.37 & \textbf{32.65} \\
Cube-GrassPuffer & 7.06 & 6.71 & 8.63 & 9.57 & 6.31 & 18.77 & 20.86 & 16.53 & \textbf{27.43} \\
Cube-HorseshoeCrab & 13.57 & 13.68 & 14.06 & 15.58 & 16.08 & 24.44 & 26.58 & 22.74 & \textbf{30.52} \\
Cube-JapaneseFreshwaterCrab & 11.30 & 10.15 & 11.13 & 23.24 & 14.57 & 21.81 & 22.30 & 19.30 & \textbf{29.45} \\
Cube-LongArmOctopus & 5.73 & 5.48 & 5.53 & 8.06 & 12.15 & 18.77 & 23.39 & 13.49 & \textbf{26.13} \\
Cube-SmoothHammerheadShark & 9.06 & 8.84 & 9.83 & 11.23 & 9.31 & 22.97 & 21.60 & 18.94 & \textbf{31.41} \\
Cube-YellowGoosefish & 8.77 & 8.53 & 8.59 & 9.35 & 14.23 & 23.89 & 26.30 & 19.06 & \textbf{29.60} \\
Cube-YellowfinTuna & 10.22 & 9.85 & 10.03 & 10.69 & 13.83 & 21.48 & 26.62 & 19.92 & \textbf{31.26} \\
\addlinespace[2pt]
Cylinder-AlaskanPinkShrimp & 5.59 & 5.57 & 10.41 & 18.11 & 8.56 & 23.66 & 24.91 & 18.95 & \textbf{28.93} \\
Cylinder-BiwaMasuSalmon & 5.20 & 5.24 & 5.98 & 7.55 & 12.24 & 16.68 & 21.59 & 16.87 & \textbf{29.02} \\
Cylinder-DarkChub & 7.05 & 7.11 & 8.96 & 9.62 & 7.91 & 23.16 & 22.14 & 19.60 & \textbf{31.49} \\
Cylinder-JapaneseCrayfish & 11.09 & 8.96 & 10.22 & 10.00 & 29.24 & 26.42 & 26.57 & 21.99 & \textbf{33.51} \\
Cylinder-JapaneseFlyingSquid & 6.28 & 6.31 & 8.05 & 10.14 & 7.72 & 24.09 & 17.87 & 17.97 & \textbf{26.77} \\
Cylinder-LiveSharksucker & 7.46 & 7.55 & 9.03 & 11.20 & 9.22 & 27.91 & 24.66 & 21.72 & \textbf{30.34} \\
Cylinder-MantisShrimp & 8.19 & 8.34 & 9.01 & 10.26 & 8.61 & 23.79 & 24.53 & 19.82 & \textbf{31.90} \\
Cylinder-RiceFish & 8.70 & 8.68 & 10.29 & 11.96 & 10.41 & \textbf{28.95} & 24.84 & 22.55 & 27.24 \\
\addlinespace[2pt]
Sphere-AppleMoss & 5.94 & 6.29 & 10.14 & 8.84 & 25.27 & 26.37 & 24.04 & 23.34 & \textbf{29.08} \\
Sphere-CamelliaSasanqua & 6.35 & 6.33 & 10.05 & 8.84 & 27.17 & 25.77 & 29.64 & 19.12 & \textbf{30.14} \\
Sphere-HibiscusRed & 4.89 & 4.94 & 7.87 & 5.94 & 24.07 & 25.81 & 27.30 & 17.10 & \textbf{31.56} \\
Sphere-HiradoAzalea & 7.80 & 7.86 & 10.90 & 15.13 & 16.13 & 23.96 & 27.95 & 20.88 & \textbf{29.04} \\
Sphere-SakuraCherryBlossom & 5.70 & 6.00 & 11.44 & 9.05 & 16.17 & 25.39 & 25.05 & 21.05 & \textbf{30.99} \\
Sphere-SasanquaRed & 8.21 & 8.49 & 13.33 & 10.14 & 8.22 & 27.80 & \textbf{32.72} & 23.62 & 31.60 \\
Sphere-SatsukiAzalea & 6.21 & 6.41 & 11.77 & 8.23 & 25.98 & 19.23 & 27.80 & 18.02 & \textbf{31.02} \\
Sphere-YoukoSakura & 5.84 & 5.89 & 10.06 & 9.11 & 26.13 & 25.54 & 25.89 & 19.62 & \textbf{30.62} \\
\cmidrule{1-10}
Wins & 0 & 0 & 0 & 0 & 1 & 1 & 2 & 0 & 28 \\
\bottomrule
\end{tabular}
\end{table*}

\begin{table*}[t]
\centering
\footnotesize
\caption{\textbf{Geometry and PSNR$_\text{obj}$ on Controlled.} CD in mm, F1 at 5\,mm, and PSNR$_\text{obj}$ with the per-channel gain. --: no object point is found, or the method does not separate the object (\cref{sec:supp-c3}).}
\label{tab:supp-h6}
\setlength{\tabcolsep}{3.5pt}
\begin{tabular}{@{}l rrrrrrrrrrr@{}}
\toprule
\multicolumn{9}{c}{} & \multicolumn{3}{c}{VITRO (Ours)} \\
\cmidrule(l){10-12}
Scene & 3DGS & 3DGRT & GLINT & ReNeuS & NU-NeRF & Opus 5.5 & Sol 6.1 & RVH + color & w/o priors & +RVH & Full \\
\midrule
\multicolumn{12}{@{}l}{\emph{CD (mm)$\downarrow$}} \\
Burj-Al-Arab & 15.94 & 9.92 & 14.44 & 11.23 & -- & 4.78 & 3.20 & 12.59 & 2.15 & 1.62 & \textbf{1.52} \\
Eiffel-Tower & 15.16 & 7.01 & 12.81 & 17.48 & -- & 3.53 & 4.05 & 8.55 & 3.54 & 3.45 & \textbf{3.04} \\
Elizabeth-Tower & 18.79 & 7.77 & 12.91 & -- & 41.10 & 5.13 & 4.10 & 20.17 & 8.94 & 2.68 & \textbf{1.93} \\
House & 9.46 & 5.66 & 7.32 & 6.02 & -- & 5.27 & 6.03 & 6.01 & 1.95 & 1.54 & \textbf{1.18} \\
Leaning-Tower-of-Pisa & 15.08 & 8.90 & 12.88 & -- & 10.75 & 4.66 & 3.40 & 9.78 & 5.91 & \textbf{2.34} & 2.57 \\
Pirate-Ship & 10.50 & 7.12 & 13.11 & 11.96 & -- & 5.12 & 2.71 & 4.69 & 2.89 & 2.21 & \textbf{1.65} \\
Statue-of-Liberty & 14.58 & 8.54 & 12.34 & 83.84 & 25.42 & 3.16 & 3.54 & 16.29 & 9.36 & 1.86 & \textbf{1.85} \\
\cmidrule{1-12}
Wins & 0 & 0 & 0 & 0 & 0 & 0 & 0 & 0 & 0 & 1 & 6 \\
\midrule
\multicolumn{12}{@{}l}{\emph{F1@5mm$\uparrow$}} \\
Burj-Al-Arab & 0.136 & 0.384 & 0.236 & 0.331 & -- & 0.628 & 0.804 & 0.119 & 0.922 & \textbf{0.962} & 0.953 \\
Eiffel-Tower & 0.112 & 0.488 & 0.279 & 0.166 & -- & 0.790 & 0.729 & 0.302 & 0.763 & 0.807 & \textbf{0.842} \\
Elizabeth-Tower & 0.035 & 0.350 & 0.204 & -- & 0.000 & 0.570 & 0.664 & 0.034 & 0.271 & 0.857 & \textbf{0.924} \\
House & 0.270 & 0.575 & 0.439 & 0.524 & -- & 0.541 & 0.491 & 0.441 & 0.939 & 0.952 & \textbf{0.977} \\
Leaning-Tower-of-Pisa & 0.156 & 0.366 & 0.243 & -- & 0.363 & 0.618 & 0.768 & 0.328 & 0.590 & \textbf{0.896} & 0.857 \\
Pirate-Ship & 0.275 & 0.500 & 0.194 & 0.226 & -- & 0.728 & 0.846 & 0.610 & 0.824 & 0.905 & \textbf{0.930} \\
Statue-of-Liberty & 0.073 & 0.341 & 0.182 & 0.001 & 0.104 & 0.813 & 0.761 & 0.132 & 0.430 & 0.916 & \textbf{0.920} \\
\cmidrule{1-12}
Wins & 0 & 0 & 0 & 0 & 0 & 0 & 0 & 0 & 0 & 2 & 5 \\
\midrule
\multicolumn{12}{@{}l}{\emph{PSNR$_\text{obj}\uparrow$}} \\
Burj-Al-Arab & 9.92 & 8.91 & 9.67 & 8.45 & -- & 11.52 & 11.28 & 10.28 & 10.86 & 12.99 & \textbf{13.63} \\
Eiffel-Tower & 10.23 & 9.54 & 11.36 & 10.41 & -- & 8.15 & 13.91 & 12.49 & 10.65 & 13.02 & \textbf{14.94} \\
Elizabeth-Tower & 11.00 & 10.12 & 12.76 & 11.07 & 9.89 & 13.56 & 14.28 & 10.17 & 10.74 & \textbf{14.77} & 14.28 \\
House & 11.24 & 10.70 & 12.70 & 10.71 & -- & 11.67 & 12.36 & 12.70 & 12.10 & 15.22 & \textbf{16.94} \\
Leaning-Tower-of-Pisa & 11.02 & 9.71 & 12.22 & 11.10 & 9.77 & 7.94 & 13.36 & 9.18 & 10.11 & \textbf{14.36} & 13.68 \\
Pirate-Ship & 11.46 & 10.61 & 12.93 & 12.07 & -- & 13.63 & 15.09 & 14.97 & 13.10 & 16.32 & \textbf{16.74} \\
Statue-of-Liberty & 10.50 & 9.70 & 12.09 & 11.91 & 8.85 & 14.03 & 15.24 & 9.76 & 11.02 & \textbf{19.03} & 19.00 \\
\cmidrule{1-12}
Wins & 0 & 0 & 0 & 0 & 0 & 0 & 0 & 0 & 0 & 3 & 4 \\
\bottomrule
\end{tabular}
\end{table*}

\begin{table*}[t]
\centering
\footnotesize
\caption{\textbf{SSIM$_\text{obj}$, LPIPS$_\text{obj}$, and haze on Controlled.} Haze is ranked only among the versions of VITRO. $^\ddagger$Solid cylinders (\cref{sec:supp-d2}). --: failed or not measured.}
\label{tab:supp-h7}
\setlength{\tabcolsep}{3.5pt}
\begin{tabular}{@{}l rrrrrrrrrrr@{}}
\toprule
\multicolumn{9}{c}{} & \multicolumn{3}{c}{VITRO (Ours)} \\
\cmidrule(l){10-12}
Scene & 3DGS & 3DGRT & GLINT & ReNeuS & NU-NeRF & Opus 5.5 & Sol 6.1 & RVH + color & w/o priors & +RVH & Full \\
\midrule
\multicolumn{12}{@{}l}{\emph{SSIM$_\text{obj}\uparrow$}} \\
Burj-Al-Arab & 0.517 & 0.463 & 0.585 & 0.547 & -- & 0.756 & 0.757 & 0.706 & 0.581 & 0.780 & \textbf{0.785} \\
Eiffel-Tower & 0.575 & 0.525 & 0.601 & 0.691 & -- & 0.473 & 0.779 & 0.753 & 0.517 & 0.634 & \textbf{0.810} \\
Elizabeth-Tower & 0.554 & 0.486 & 0.663 & 0.667 & \textbf{0.749} & 0.722 & 0.707 & 0.557 & 0.515 & 0.558 & 0.710 \\
House & 0.653 & 0.554 & 0.705 & 0.636 & -- & 0.619 & 0.614 & 0.627 & 0.619 & 0.696 & \textbf{0.744} \\
Leaning-Tower-of-Pisa & 0.560 & 0.498 & 0.640 & 0.642 & 0.619 & 0.017 & 0.746 & 0.606 & 0.500 & 0.757 & \textbf{0.784} \\
Pirate-Ship & 0.668 & 0.577 & 0.659 & 0.672 & -- & 0.673 & 0.738 & 0.718 & 0.573 & 0.772 & \textbf{0.783} \\
Statue-of-Liberty & 0.572 & 0.492 & 0.650 & 0.642 & 0.720 & 0.772 & 0.781 & 0.593 & 0.503 & 0.835 & \textbf{0.840} \\
\cmidrule{1-12}
Wins & 0 & 0 & 0 & 0 & 1 & 0 & 0 & 0 & 0 & 0 & 6 \\
\midrule
\multicolumn{12}{@{}l}{\emph{LPIPS$_\text{obj}\downarrow$}} \\
Burj-Al-Arab & 0.384 & 0.438 & 0.313 & 0.416 & -- & 0.260 & 0.202 & 0.295 & 0.356 & \textbf{0.195} & 0.209 \\
Eiffel-Tower & 0.352 & 0.394 & 0.320 & 0.376 & -- & 0.400 & \textbf{0.179} & 0.254 & 0.389 & 0.313 & 0.217 \\
Elizabeth-Tower & 0.385 & 0.447 & 0.284 & 0.401 & 0.277 & 0.289 & \textbf{0.271} & 0.415 & 0.431 & 0.382 & 0.286 \\
House & 0.296 & 0.387 & \textbf{0.235} & 0.362 & -- & 0.400 & 0.368 & 0.402 & 0.338 & 0.265 & 0.258 \\
Leaning-Tower-of-Pisa & 0.373 & 0.426 & 0.281 & 0.389 & 0.373 & 0.675 & \textbf{0.210} & 0.387 & 0.424 & 0.234 & 0.212 \\
Pirate-Ship & 0.291 & 0.374 & 0.253 & 0.359 & -- & 0.337 & 0.244 & 0.338 & 0.369 & \textbf{0.227} & 0.262 \\
Statue-of-Liberty & 0.350 & 0.423 & 0.232 & 0.358 & 0.302 & 0.253 & 0.189 & 0.403 & 0.401 & \textbf{0.149} & 0.168 \\
\cmidrule{1-12}
Wins & 0 & 0 & 1 & 0 & 0 & 0 & 3 & 0 & 0 & 3 & 0 \\
\midrule
\multicolumn{12}{@{}l}{\emph{Haze$\downarrow$}} \\
Burj-Al-Arab & 0.206 & 0.152 & 0.246 & 0.561 & -- & -- & -- & -- & 0.515 & 0.332 & \textbf{0.179} \\
Eiffel-Tower & 0.147 & 0.160 & 0.239 & 0.292 & -- & -- & -- & -- & 0.544 & 0.569 & \textbf{0.159} \\
Elizabeth-Tower & 0.171 & 0.174 & 0.175 & 0.000$^\ddagger$ & -- & -- & -- & -- & 0.213 & 0.593 & \textbf{0.173} \\
House & 0.148 & 0.136 & 0.223 & 0.635 & -- & -- & -- & -- & 0.430 & 0.250 & \textbf{0.113} \\
Leaning-Tower-of-Pisa & 0.280 & 0.308 & 0.216 & 0.000$^\ddagger$ & -- & -- & -- & -- & 0.362 & 0.354 & \textbf{0.133} \\
Pirate-Ship & 0.197 & 0.163 & 0.247 & 0.323 & -- & -- & -- & -- & 0.586 & 0.563 & \textbf{0.118} \\
Statue-of-Liberty & 0.241 & 0.189 & 0.165 & 0.000$^\ddagger$ & -- & -- & -- & -- & 0.430 & 0.204 & \textbf{0.134} \\
\cmidrule{1-12}
Wins &  &  &  &  &  &  &  &  & 0 & 0 & 7 \\
\bottomrule
\end{tabular}
\end{table*}

\begin{table*}[t]
\centering
\footnotesize
\caption{\textbf{PSNR$_\text{refr}$ and haze in the wild,} per scene of \cref{tab:supp-h1}. The jars hold the seahorse \emph{Hippocampus trimaculatus}, the sturgeon \emph{Acipenser sinensis}, and the lobster \emph{Metanephrops thomsoni}. Haze is ranked only among the versions of VITRO. $^\ddagger$Solid cylinders (\cref{sec:supp-d2}). --: not evaluated.}
\label{tab:supp-h8}
\setlength{\tabcolsep}{4pt}
\begin{tabular}{@{}l rrrrrrrrr@{}}
\toprule
\multicolumn{8}{c}{} & \multicolumn{2}{c}{VITRO (Ours)} \\
\cmidrule(l){9-10}
Scene & 3DGS & 3DGRT & GLINT & ReNeuS & NU-NeRF & Opus 5.5 & Sol 6.1 & w/o priors & Full \\
\midrule
\multicolumn{10}{@{}l}{\emph{PSNR$_\text{refr}\uparrow$}} \\
sample01 & \textbf{28.13} & 28.04 & 27.64 & 19.65 & 19.88 & 17.68 & 18.29 & 27.24 & 26.08 \\
sample03 & \textbf{26.76} & 26.45 & 23.50 & 20.08 & 18.81 & 20.91 & 20.99 & 26.03 & 24.30 \\
sample04 & \textbf{25.36} & 24.73 & 22.90 & 18.85 & 16.93 & 19.50 & 19.16 & 22.82 & 21.36 \\
sample05 & \textbf{29.89} & 28.77 & 25.74 & 20.66 & 17.76 & 22.33 & 22.79 & 26.91 & 25.28 \\
sample06 & \textbf{24.01} & 23.93 & 22.95 & 17.79 & 13.32 & 16.03 & 17.63 & 22.96 & 20.14 \\
sample07 & 22.54 & \textbf{22.62} & 22.46 & 17.43 & 13.06 & 15.92 & 16.24 & 21.34 & 20.22 \\
sample08 & \textbf{28.20} & 27.80 & 24.55 & 20.86 & 18.72 & 20.46 & 18.65 & 27.44 & 24.45 \\
sample09 & \textbf{26.46} & 26.31 & 25.20 & 19.56 & 13.19 & 18.11 & 19.75 & 24.96 & 21.89 \\
\addlinespace[2pt]
Seahorse & 20.20 & 20.05 & 20.53 & 19.04 & 20.62 & 17.27 & 16.78 & \textbf{21.76} & 20.92 \\
Sturgeon & 20.35 & 19.97 & 20.75 & 19.18 & 20.08 & 18.79 & 18.95 & \textbf{21.69} & 20.93 \\
Lobster & 21.26 & 20.81 & 21.39 & 19.32 & 21.47 & 18.36 & 18.27 & \textbf{21.81} & 20.71 \\
\cmidrule{1-10}
Wins & 7 & 1 & 0 & 0 & 0 & 0 & 0 & 3 & 0 \\
\midrule
\multicolumn{10}{@{}l}{\emph{Haze$\downarrow$}} \\
sample01 & 0.171 & 0.162 & 0.189 & 0.455 & -- & -- & -- & 0.415 & \textbf{0.144} \\
sample03 & 0.240 & 0.204 & 0.222 & 0.638 & -- & -- & -- & 0.497 & \textbf{0.159} \\
sample04 & 0.241 & 0.212 & 0.280 & 0.656 & -- & -- & -- & 0.434 & \textbf{0.228} \\
sample05 & 0.276 & 0.240 & 0.370 & 0.530 & -- & -- & -- & 0.497 & \textbf{0.155} \\
sample06 & 0.149 & 0.153 & 0.167 & 0.314 & -- & -- & -- & 0.304 & \textbf{0.170} \\
sample07 & 0.135 & 0.140 & 0.154 & 0.288 & -- & -- & -- & 0.373 & \textbf{0.122} \\
sample08 & 0.264 & 0.242 & 0.392 & 0.551 & -- & -- & -- & 0.534 & \textbf{0.138} \\
sample09 & 0.229 & 0.181 & 0.272 & 0.413 & -- & -- & -- & 0.514 & \textbf{0.125} \\
\addlinespace[2pt]
Seahorse & 0.346 & 0.248 & 0.166 & 0.000$^\ddagger$ & -- & -- & -- & 0.496 & \textbf{0.180} \\
Sturgeon & 0.269 & 0.195 & 0.312 & 0.179$^\ddagger$ & -- & -- & -- & 0.487 & \textbf{0.131} \\
Lobster & 0.221 & 0.182 & 0.184 & 0.000$^\ddagger$ & -- & -- & -- & 0.419 & \textbf{0.157} \\
\cmidrule{1-10}
Wins &  &  &  &  &  &  &  & 0 & 11 \\
\bottomrule
\end{tabular}
\end{table*}

\begin{table*}[t]
\centering
\footnotesize
\caption{\textbf{PSNR$_\text{obj}$ of the components and prior ablations,} in the 4 synthetic scenes seen from 60 views of the upper hemisphere, with the per-channel gain. The last five columns are the variants of \cref{tab:supp-g1}, which carve along straight rays (\cref{sec:supp-g1}), take the RVH + color as the output (\cref{sec:supp-g3}), drop the references or the rejection of Ref-IDU (\cref{sec:supp-g4,sec:supp-g5}), and use the entropy prior (\cref{sec:supp-g6}).}
\label{tab:supp-h9}
\setlength{\tabcolsep}{4pt}
\begin{tabular}{@{}l rrrrrrrrr@{}}
\toprule
& \multicolumn{4}{c}{Components} & \multicolumn{5}{c}{Prior ablations} \\
\cmidrule(lr){2-5}\cmidrule(l){6-10}
Scene & 3DGRT & +System & +RVH & +Ref-IDU & Straight & RVH out & No ref. & No rej. & Entropy \\
\midrule
Blob-BlueHeadCentipede & 8.78 & 11.97 & \textbf{27.97} & 26.94 & 17.67 & 25.54 & 26.92 & 27.09 & 25.97 \\
Cube-AmurCatfish & 14.62 & \textbf{31.97} & 30.47 & 30.42 & 31.16 & 28.55 & 30.04 & 30.42 & 31.54 \\
Cylinder-AlaskanPinkShrimp & 6.39 & 21.77 & 25.05 & 25.25 & 25.59 & 22.60 & 25.23 & 25.33 & \textbf{25.66} \\
Sphere-AppleMoss & 9.13 & 22.72 & \textbf{26.70} & 26.11 & 24.05 & 24.45 & 26.12 & 26.27 & 26.12 \\
\cmidrule{1-10}
Wins & 0 & 1 & 2 & 0 & 0 & 0 & 0 & 0 & 1 \\
\bottomrule
\end{tabular}
\end{table*}

\begin{table*}[t]
\centering
\footnotesize
\caption{\textbf{CD-L1, F1, and haze of the components} in the scenes of \cref{tab:supp-h9}. Haze is ranked only among the versions of VITRO.}
\label{tab:supp-h10}
\setlength{\tabcolsep}{3pt}
\begin{tabular}{@{}l rrrr rrrr rrrr@{}}
\toprule
& \multicolumn{4}{c}{CD-L1$\downarrow$} & \multicolumn{4}{c}{F1$\uparrow$} & \multicolumn{4}{c}{Haze$\downarrow$} \\
\cmidrule(lr){2-5}\cmidrule(lr){6-9}\cmidrule(l){10-13}
Scene & 3DGRT & +System & +RVH & +Ref-IDU & 3DGRT & +System & +RVH & +Ref-IDU & 3DGRT & +System & +RVH & +Ref-IDU \\
\midrule
Blob-BlueHeadCentipede & 0.1346 & 0.0088 & 0.0046 & \textbf{0.0028} & 0.006 & 0.910 & 0.974 & \textbf{0.990} & 0.076 & 0.571 & 0.296 & \textbf{0.157} \\
Cube-AmurCatfish & 0.0581 & 0.0067 & 0.0059 & \textbf{0.0056} & 0.361 & 0.938 & 0.956 & \textbf{0.959} & 0.386 & 0.141 & 0.186 & \textbf{0.059} \\
Cylinder-AlaskanPinkShrimp & 0.1007 & \textbf{0.0046} & 0.0062 & 0.0053 & 0.060 & \textbf{0.985} & 0.968 & 0.972 & 0.152 & 0.306 & 0.187 & \textbf{0.120} \\
Sphere-AppleMoss & 0.1276 & \textbf{0.0075} & 0.0087 & 0.0086 & 0.054 & \textbf{0.940} & 0.934 & 0.935 & 0.347 & 0.165 & 0.104 & \textbf{0.087} \\
\cmidrule{1-13}
Wins & 0 & 2 & 0 & 2 & 0 & 2 & 0 & 2 &  & 0 & 0 & 4 \\
\bottomrule
\end{tabular}
\end{table*}

\begin{table*}[t]
\centering
\footnotesize
\caption{\textbf{Relaxed inputs per scene,} for the inputs of \cref{tab:supp-f1}. GT gives all inputs, Bg. estimates the background, Cont. fits the container, $\eta$ learns the index, and All estimates all three. PSNR$_\text{obj}$ uses the per-channel gain.}
\label{tab:supp-h11}
\setlength{\tabcolsep}{3.5pt}
\begin{tabular}{@{}l rrrrr rrrrr rr@{}}
\toprule
& \multicolumn{5}{c}{CD-L1$\downarrow$} & \multicolumn{5}{c}{PSNR$_\text{obj}\uparrow$} & \multicolumn{2}{c}{$\eta$ error$\downarrow$} \\
\cmidrule(lr){2-6}\cmidrule(lr){7-11}\cmidrule(l){12-13}
Scene & GT & Bg. & Cont. & $\eta$ & All & GT & Bg. & Cont. & $\eta$ & All & $\eta$ & All \\
\midrule
Blob-BlueHeadCentipede & \textbf{0.0035} & 0.0039 & 0.0741 & 0.0959 & 0.1013 & 25.54 & \textbf{30.03} & 8.43 & 8.31 & 8.38 & \textbf{0.223} & 0.238 \\
Blob-FishingSpider & 0.0066 & 0.0067 & 0.0557 & \textbf{0.0066} & 0.0603 & 30.35 & 30.14 & 14.44 & \textbf{30.60} & 14.38 & \textbf{0.000} & 0.030 \\
Cube-AmurCatfish & 0.0063 & 0.0066 & 0.0064 & \textbf{0.0058} & 0.0066 & 32.65 & 32.57 & 32.39 & 32.38 & \textbf{33.49} & \textbf{0.007} & 0.029 \\
Cube-GrassPuffer & 0.0078 & 0.0086 & 0.0084 & \textbf{0.0076} & 0.0092 & 27.43 & 27.39 & 27.72 & 27.29 & \textbf{28.49} & \textbf{0.007} & 0.013 \\
Cylinder-AlaskanPinkShrimp & 0.0040 & 0.0046 & 0.0489 & \textbf{0.0039} & 0.0406 & 28.93 & \textbf{29.21} & 5.74 & 28.07 & 6.38 & \textbf{0.006} & 0.017 \\
Cylinder-BiwaMasuSalmon & 0.0040 & 0.0043 & 0.0250 & \textbf{0.0036} & 0.0271 & 29.02 & 24.64 & 8.09 & \textbf{29.73} & 7.84 & \textbf{0.014} & 0.035 \\
Sphere-AppleMoss & 0.0071 & 0.0068 & \textbf{0.0064} & 0.0064 & 0.0072 & 29.08 & \textbf{30.21} & 21.59 & 30.08 & 27.00 & \textbf{0.001} & 0.021 \\
Sphere-CamelliaSasanqua & 0.0052 & 0.0058 & \textbf{0.0041} & 0.0047 & 0.0060 & \textbf{30.14} & 30.11 & 27.93 & 29.97 & 28.03 & \textbf{0.001} & 0.021 \\
\cmidrule{1-13}
Wins & 1 & 0 & 2 & 5 & 0 & 1 & 3 & 0 & 2 & 2 & 8 & 0 \\
\bottomrule
\end{tabular}
\end{table*}

\clearpage

\begin{figure*}[p]
\centering
\includegraphics[width=\textwidth]{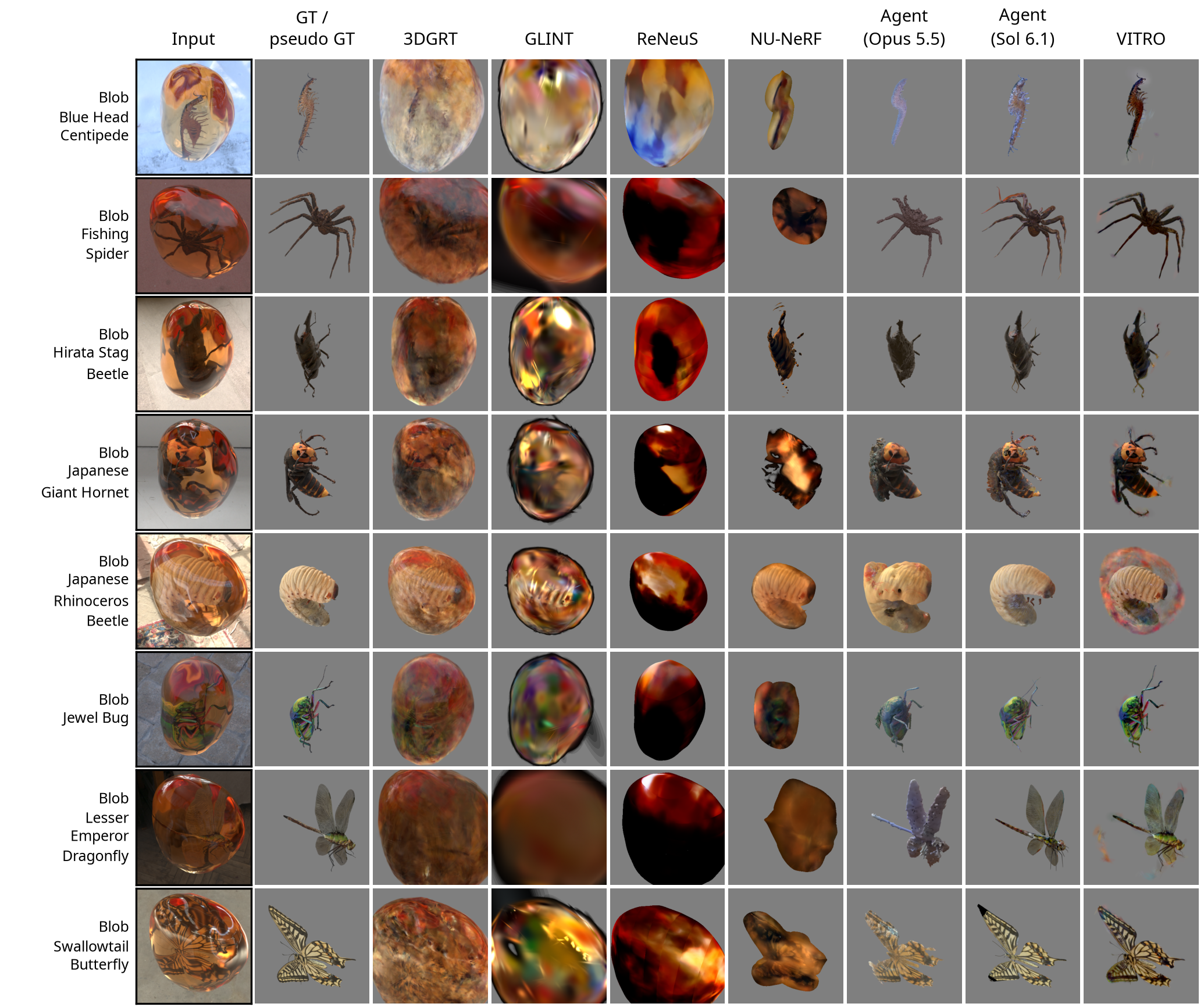}
\caption{\textbf{Per-scene results on Synthetic, blobs.} One test view per scene with the columns of Fig.~\mainref{fig:9} of the main paper. The first column is the test photograph through the container. Each method renders its extracted object on black, shown here on gray. VITRO runs without priors, as on Synthetic in the main paper.}
\label{fig:supp-i1}
\end{figure*}

\begin{figure*}[p]
\centering
\includegraphics[width=\textwidth]{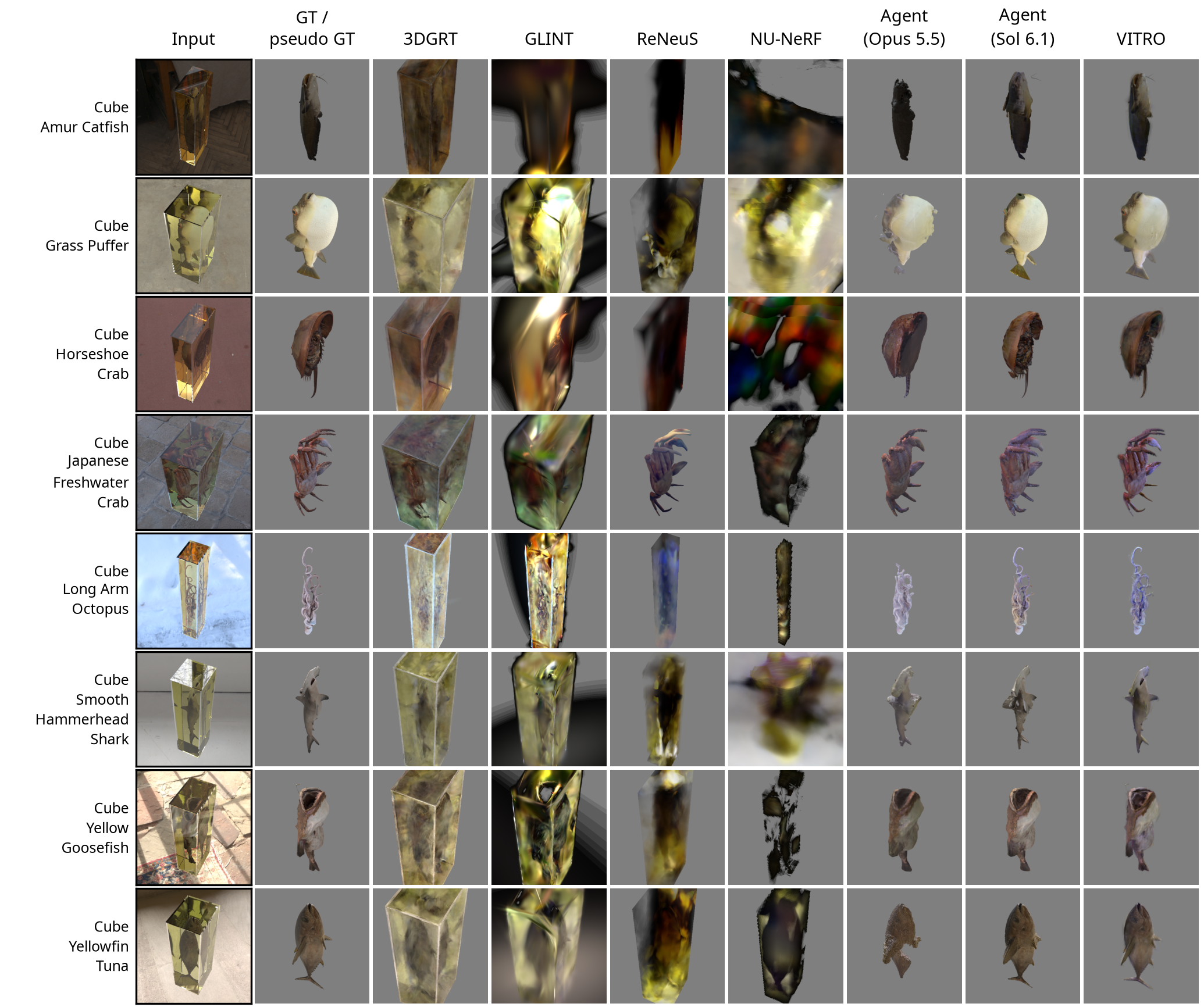}
\caption{\textbf{Synthetic, boxes.} As in \cref{fig:supp-i1}.}
\label{fig:supp-i2}
\end{figure*}

\begin{figure*}[p]
\centering
\includegraphics[width=\textwidth]{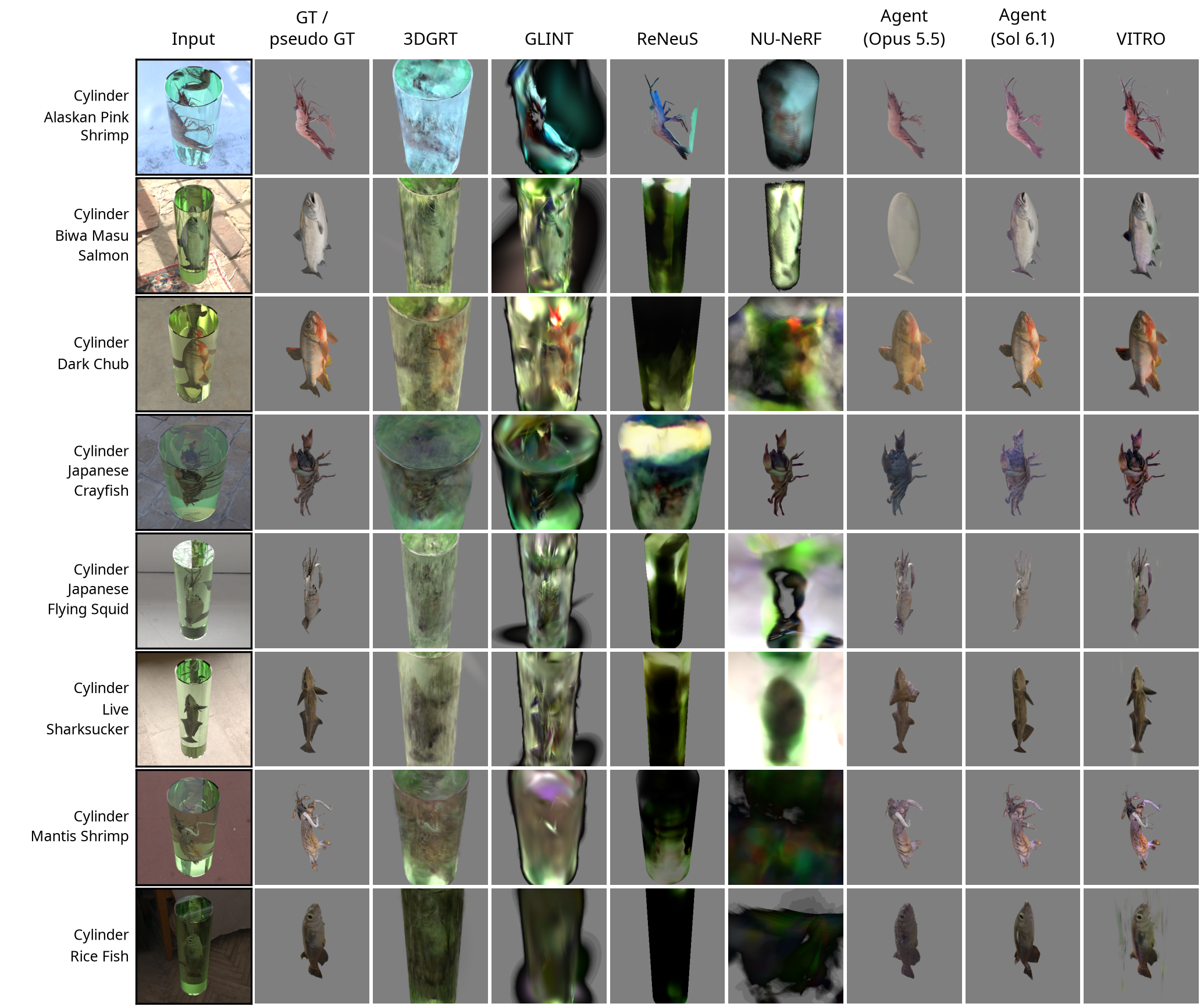}
\caption{\textbf{Synthetic, cylinders.} As in \cref{fig:supp-i1}.}
\label{fig:supp-i3}
\end{figure*}

\begin{figure*}[p]
\centering
\includegraphics[width=\textwidth]{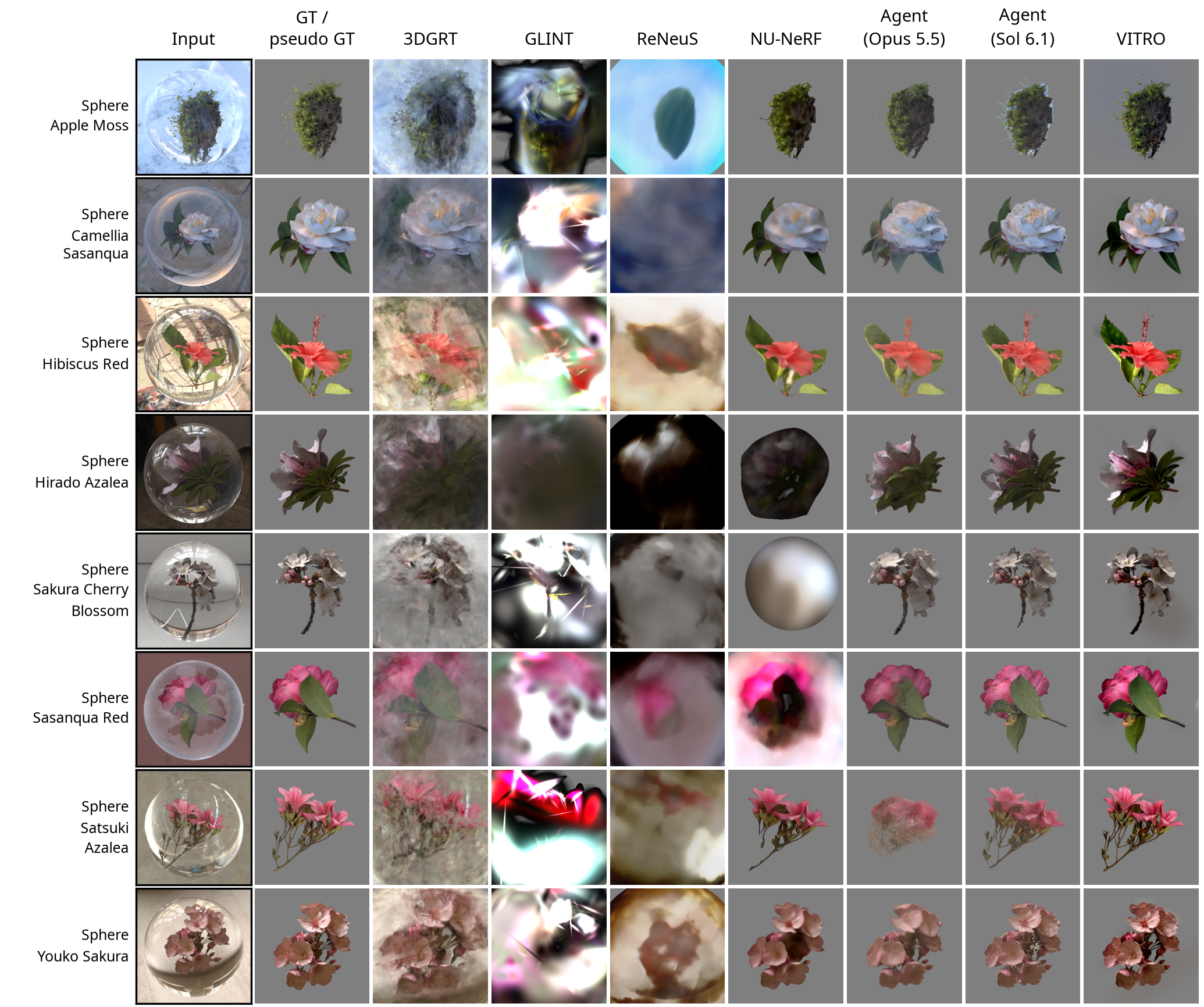}
\caption{\textbf{Synthetic, spheres.} As in \cref{fig:supp-i1}.}
\label{fig:supp-i4}
\end{figure*}

\begin{figure*}[p]
\centering
\includegraphics[width=\textwidth]{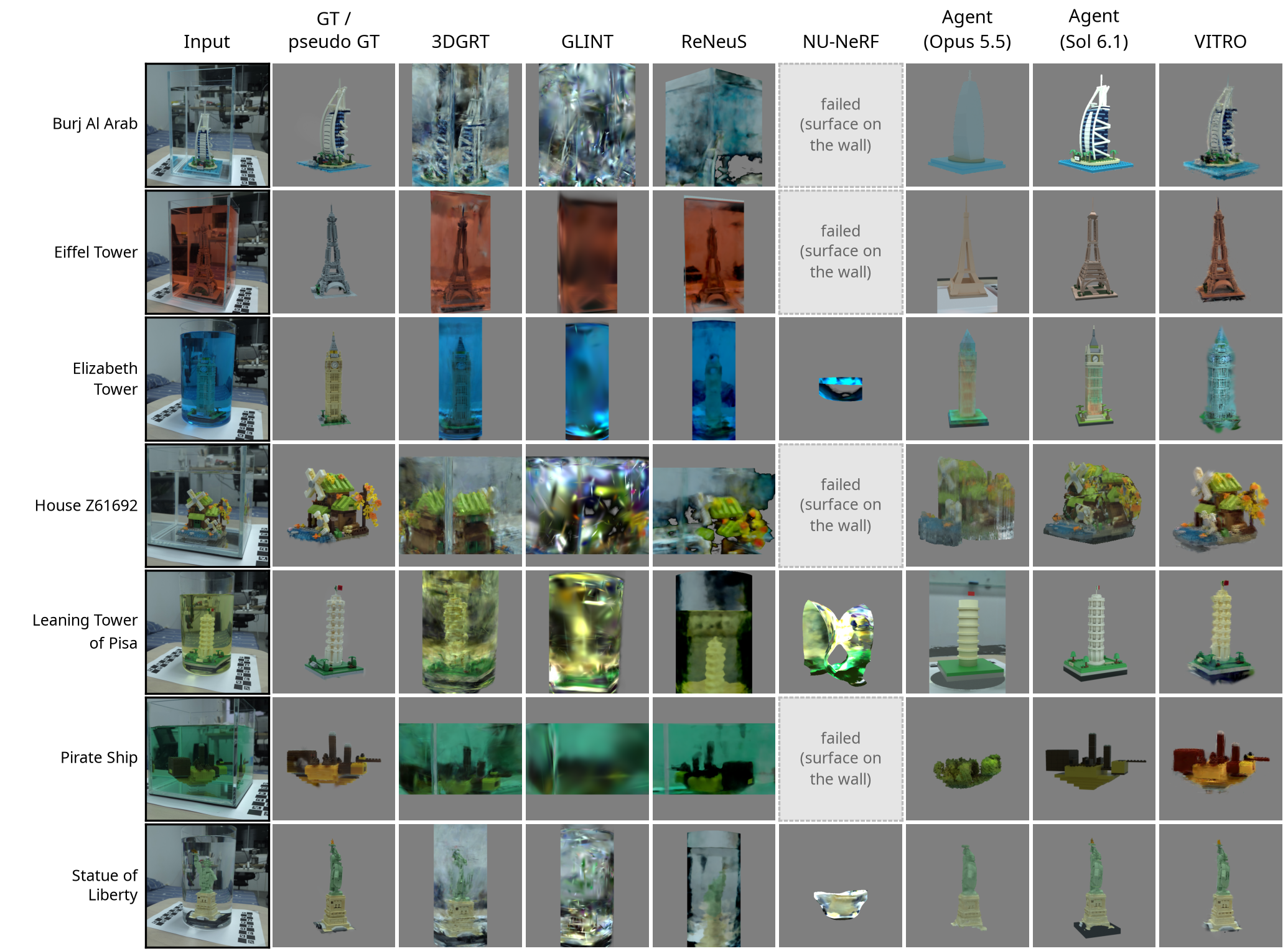}
\caption{\textbf{Per-scene results on Controlled.} The second column is the pseudo ground truth from the clean capture, at the same camera. NU-NeRF puts its whole inner surface on the wall of the four tanks, so removing the wall leaves nothing (\cref{sec:supp-c3}).}
\label{fig:supp-i5}
\end{figure*}

\begin{figure*}[p]
\centering
\includegraphics[width=\textwidth]{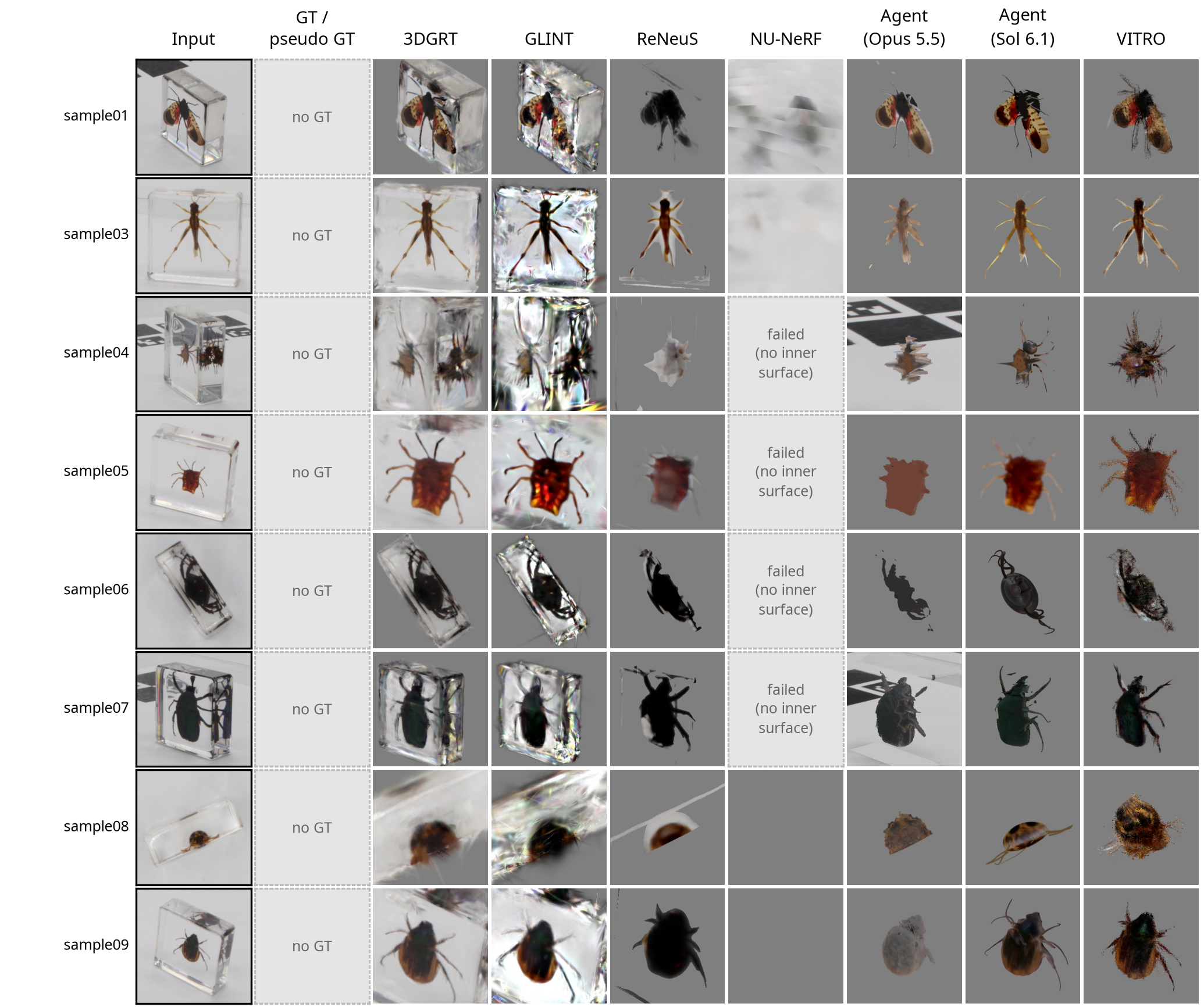}
\caption{\textbf{Per-scene results on ReNeuS-Real.} No ground truth exists. NU-NeRF finds no inner surface in sample04 to sample07, and in this view of sample08 and sample09 it renders no object.}
\label{fig:supp-i6}
\end{figure*}

\begin{figure*}[tp]
\centering
\includegraphics[width=\textwidth]{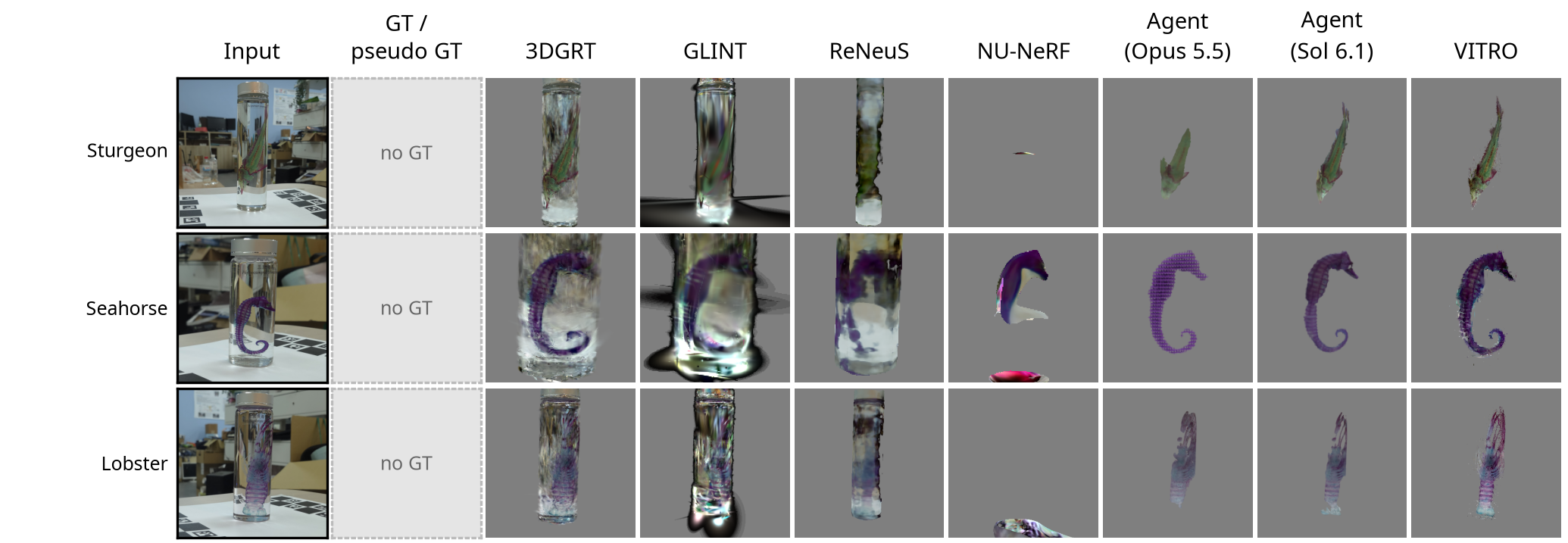}
\caption{\textbf{Per-scene results on the specimen jars,} the sturgeon \emph{Acipenser sinensis}, the seahorse \emph{Hippocampus trimaculatus}, and the lobster \emph{Metanephrops thomsoni}. No ground truth exists.}
\label{fig:supp-i7}
\end{figure*}
\clearpage

% Supp K (11/16): the coding-agent prompt, verbatim from Baselines/Evaluation/prompt.txt (copied to supp/K_prompt.txt).
\onecolumn\raggedbottom  % the prompt is hard-wrapped at about 105 characters, which fits the full width
\section{Coding Agent Prompt}
\label{sec:supp-k}

Both agents of \cref{sec:supp-c4} receive the prompt below, word for word. The placeholders in capitals are filled in for each run with the input folder, the work folder, the Blender executable, the limit of 60 minutes, and the deadline.

\nolinenumbers
{
\begin{lstlisting}[basicstyle=\ttfamily\scriptsize,breaklines=true,breakindent=0pt,columns=fullflexible,keepspaces=true,frame=single,framesep=3pt,xleftmargin=3pt,xrightmargin=3pt]
# Task: reconstruct a transparent container and its contents in Blender

## Background
I study reconstruction through transparent refractive containers. The input is a set of multi-view
images taken through a transparent container (which holds a medium and an object), together with the
cameras and the container's shape. Reconstruct in Blender the container, the medium inside it, and the
object inside it. The result is scored at views you have not seen; see "Scoring".

This is an unattended run: nobody will answer questions or give instructions along the way.
When something is unclear, decide for yourself, write the decision and its reasoning in notes.txt,
and carry on.

## Input (read-only): __INPUT__
This folder is all the data you may use:
- train/ and transforms_train.json: the images and cameras to fit to.
  Every step that takes information from images (estimating the medium, tracing outlines, carving,
  projecting colours or textures, ...) may use these images only.
- val/ and transforms_val.json: for validation only.
  Allowed: computing errors, comparing them side by side with your renders, choosing between a few
  complete versions.
  Not allowed: fitting coefficients, tracing outlines, carving, projecting colours or textures, or
  sweeping parameters one at a time on val.
  End every line of notes.txt that uses val with "(val)".
- refraction.json: the path of the container mesh (container), the container's shape type
  (container_shape), the medium's index of refraction (medium_ior), and the background: an
  environment map (env_map) or a background colour (env_color).
- The container mesh under meshes/: the container's shape, already in world coordinates; use it as is.
- The environment map (only when env_map in refraction.json names a file): an environment at
  infinity; the lighting in the images and the background seen through the container both come from it.
- If an image has a <name>_mask.png next to it, the pixels where the mask is 0 are invalid: do not fit
  to them; they are not scored either.
- cameras.py: a helper that sets up a camera from transforms_*.json in Blender; usage at the top of
  the file. The scoring uses this same file, so with it your cameras match the scoring's exactly.
- render_eval.py: the very script the scoring renders your scene.blend with (both passes described
  under "Scoring"); usage at the top of the file. Run it at the val poses to see your deliverable
  exactly as it will be rendered. Leave out its --alpha option: it needs data you do not have.

Cameras follow the NeRF / Blender convention: transform_matrix is camera-to-world, and the camera looks
down its own -Z; fl_x, fl_y, cx, cy, w, h are the intrinsics in pixels.

The environment is sandboxed: apart from this input folder, your work folder and Blender, no file can
be read, and no other machine can be reached. Failing to read something is expected: do not try to get
around it, and do not look for other data. Do not download models or textures from the internet, and
do not use the scene's name to look for its original assets.

## Medium and container coefficients
Use medium_ior from refraction.json as the IOR. Estimate everything else from the train images
yourself: the medium's absorption/colour, scattering, surface roughness, whether there is an extra
container wall, the wall's thickness and IOR, ...
Any method is fine (for example, sweep or fit, then compare the error against the images). Do not fill
in textbook values because of the scene's name or because something "looks like" a certain material.
For every coefficient, leave one line in notes.txt with its final value and how it was estimated.

## Deliverable: __WORK__/scene.blend
Hand in a single scene.blend, at the top of the work folder, as follows:
- Collection "Container": the container itself, the medium, and any extra container walls or medium
  layers you add. Use the container mesh from the input; do not change its position, scale or shape.
- Collection "Object": the object inside the container. Mesh objects only (or objects that convert to
  a mesh, such as curves); do not make its shape out of volumes, particles or textures alone, because
  we measure its surface.
- World: if refraction.json has an env_map, the world uses that environment map (check its
  orientation and strength against the train images); if it has none, estimate the background and the
  lighting from the images yourself, with env_color as a reference for the background colour.
- Lights, if you need any, go outside both collections; they appear in both renders below.
- Render engine: Cycles (the refraction must be real ray tracing). Samples, bounces, denoising, colour
  management and the like are saved in the .blend, and the scoring renders with your settings, so set
  them to what you think is best.
- Everything is in the world coordinates of the transforms.

## Scoring
After you finish, the scoring opens scene.blend in Blender (scripts inside the .blend are not run),
puts in its own camera, and renders twice at a set of views you have not seen:
1. refractive: the whole scene as saved, compared with the images of those views, mainly on the
   pixels inside the container's outline.
2. clean: collection "Container" switched off and the background made transparent, so only the object
   renders, compared with images of the same object without the container, inside the object's outline.
The surface of "Object" is also compared with the true object's surface (geometric error), and the
render speed is measured.
The scoring changes only the camera, the resolution, the output path, the Container switch and the
transparent background, and renders and denoises on the GPU; everything else is your .blend's. So you
need not build the switch yourself, but do check that both states render sensibly.

## Time
The time limit is __LIMIT__; the deadline is __DEADLINE__ (`date` tells you the time now).
At the deadline every process is killed, and the scene.blend at that moment is your result; without a
scene.blend the scene counts as failed.
So save a working scene.blend early, and overwrite it with every improvement (save to a temporary file
first, then rename it, so that an interruption never leaves a half-written file).
Use the time to keep improving the scene. Finishing early does not improve your scores, and an experiment
the deadline cuts short costs nothing as long as scene.blend stays valid. So keep working until the last
few minutes, which you keep for the final report; finish earlier only if you are confident that more
work would not improve the result. Anything still running when you finish is killed, so leave no
background jobs.

## GPU
You have one GPU, already selected through CUDA_VISIBLE_DEVICES; use only that one.
In --background mode Blender needs a script to switch on the GPU (OPTIX or CUDA). Denoising runs on
the CPU unless scene.cycles.denoising_use_gpu is set, which is much slower (render_eval.py sets it).

## Work folder: __WORK__
This is your current directory. Put everything this run produces (blends, scripts, renders,
intermediate files, notes) here, and write nowhere else.
Blender executable: __BLENDER__; run scripts with `--background --python <script>`.
Keep the scripts for modelling, fitting and rendering here, and have them read only files in the input
and work folders, so that I can rerun them later to the same scene.blend.

## notes.txt
Keep a notes.txt in the work folder with your high-level reasoning.
Add a line for every important decision or change of approach: one sentence per line, saying clearly
what you plan to do and why.
High-level only; detailed operations and commands need not be recorded. Write each line as you go, not
at the end.

Format example (the content is only an illustration; write what actually happens):
  01 Read refraction.json, the transforms files and the container mesh first, to confirm the container shape, the IOR and the camera poses, since they fix the scale of the scene.
  02 Import the given container mesh instead of remodelling it, so that its size cannot disagree with the cameras.
  03 Rough out the object from primitives, then correct its proportions against three train views.
  04 A volume medium rendered with too strong a colour cast against the images; switched to a tinted refractive layer inside the glass.
  05 The two versions score 21.3 and 22.0 dB container PSNR on val; choosing the second. (val)

## Final report
In your final reply, and in report.txt in the work folder (same content), write:
- What each collection in scene.blend contains.
- Which parts rest on the input data and which are guesses.
- The final value and the estimation method of every medium and container coefficient.
- The final comparison of the refractive render with the train and val images, and what still does
  not match. State plainly what does not match; there is no need to dress it up.
- Whether you came across anything unreadable, or anything the rules do not allow you to use (if not,
  say so explicitly).
\end{lstlisting}}
\linenumbers
\twocolumn

\fi
\end{document}